\documentclass{article}

\usepackage[T1]{fontenc}
\usepackage{microtype}
\usepackage{graphicx}
\usepackage{booktabs}
\usepackage{hyperref}

\usepackage[preprint]{icml2027}

\usepackage{amsmath,amssymb,amsfonts}
\usepackage{multirow}
\usepackage{xcolor}
\usepackage{enumitem}
\usepackage[capitalize,noabbrev]{cleveref}
\definecolor{inddrafter}{HTML}{257DE0}
\definecolor{headdrafter}{HTML}{F47230}
\definecolor{ngramdrafter}{HTML}{00B894}
\definecolor{crossdrafter}{HTML}{EE7FAC}
\definecolor{rejected}{HTML}{D1253A}
\definecolor{ink}{HTML}{191919}
\definecolor{inkgrey}{HTML}{666666}

\newcommand{\pt}{p_t}
\newcommand{\qt}{q_t}
\newcommand{\TV}{\mathrm{TV}}
\newcommand{\KL}{\mathrm{KL}}
\DeclareMathOperator*{\argmax}{arg\,max}
\newcommand{\ci}[1]{{\fontsize{6.5pt}{7.5pt}\selectfont[#1]}}

\icmltitlerunning{Speculative Decoding Already Knows Where Your Model Is Unsure}

\begin{document}

\twocolumn[
  \icmltitle{Speculative Decoding Already Knows Where Your Model Is Unsure}
  \hypersetup{pdfsubject={Preprint}}

  \icmlsetsymbol{equal}{*}
  \begin{icmlauthorlist}
    \begin{tabular}{@{}c@{\hspace{0.5em}}c@{\hspace{0.5em}}c@{}}
      \icmlauthor{Sri Surya Sameer Vaddhiparthy}{equal,indep} &
      \icmlauthor{Harshitha Chollangi}{equal,indep} &
      \icmlauthor{SVSLN Surya Suhas Vaddhiparthy}{equal,indep} \\
      \small\texttt{srisuryasameer@gmail.com} &
      \small\texttt{chollangi.harshitha@gmail.com} &
      \small\texttt{suryasuhasv@outlook.com}
    \end{tabular}
  \end{icmlauthorlist}
  \icmlaffiliation{indep}{Independent Researcher}
  \icmlcorrespondingauthor{Sri Surya Sameer Vaddhiparthy}{srisuryasameer@gmail.com}

  \icmlkeywords{speculative decoding, uncertainty estimation, error detection,
    tool calling, large language models, LLM serving}
  \vskip 0.3in
]

\printAffiliationsAndNotice{\raggedright\textsuperscript{*}Equal contribution. }

\begin{abstract}
Language-model agents act on the outputs they generate, but detecting a wrong
output before it is acted on remains challenging. Existing uncertainty
estimators either read only the generating model's own scores or run a second
model over every answer, adding inference cost. To address this, we show that
speculative decoding already computes such a second opinion: for every token,
whether a cheap drafter agreed with the target model, a result that serving
systems currently discard. We study 4 targets from 8B to 32B parameters, 21
drafter configurations and six tasks spanning question answering, mathematics
and BFCL tool calls. An offline estimator
reproduces live vLLM acceptance token for token, at 0.996 or higher for 10 of
the 11 drafters on the 8B targets. On tool calls, a small same-family drafter
adds a significant +0.017 to +0.019 AUROC over every free score of Qwen3-8B
under both labels, and a second small model's own surprisal adds about +0.026
from either family. On question answering and mathematics, acceptance changes
AUROC by at most $\pm$0.005 in 80\% of cells. Cross-family
drafters and a 32B target show why: acceptance tracks the target's token
entropy, so the tokens that are hard for the target are hard for any small
model. The greedy outcome itself is logged at no cost.
\end{abstract}

\section{Introduction}
\label{sec:intro}

Language-model agents execute the tool calls they write, including multi-agent
systems deployed in agriculture and enterprise
settings~\citep{vaddhiparthy2025kshemagpt}. Qwen3-8B, one of the models
studied here, writes a wrong call for 15.7\% of the requests in the Berkeley
Function-Calling Leaderboard (BFCL). The consequences of such an error,
however, extend beyond the text a user reads, because the agent acts on the
call before anyone checks it. Uncertainty estimation is designed to address
this challenge, by flagging outputs that are likely to be wrong before they are
acted on~\citep{kadavath2022language,farquhar2024detecting,aichberger2024rethinking}.

Speculative decoding~\citep{leviathan2023fast,chen2023accelerating} is the
standard way to serve such models quickly. A small drafter proposes several
tokens, and the large target model checks them in one forward pass;
\citet{leviathan2023fast} report 2--3$\times$ faster generation with an output
distribution identical to the target's. Every token therefore passes through a
proposal and a check, rather than a single prediction. Among the quantities the
server computes, two are particularly relevant: the greedy agreement $g_t$,
which is the accept or reject outcome itself, and the expected acceptance
$a_t$, which compares the two models' full next-token distributions.

What acceptance can know depends on the drafter. An independent small model,
such as Qwen3-1.7B drafting for Qwen3-8B, has its own and weaker knowledge, so
its disagreement could mark where the target's knowledge runs out. In contrast,
a feature-conditioned head such as EAGLE-3~\citep{li2025eagle3} or a native
multi-token-prediction (MTP) layer reads the target's hidden states and
inherits what the target knows. On the other hand, $n$-gram lookup only copies
spans from the prompt and knows nothing about the answer.

\begin{figure}[t]
  \centering
  \includegraphics[width=\linewidth]{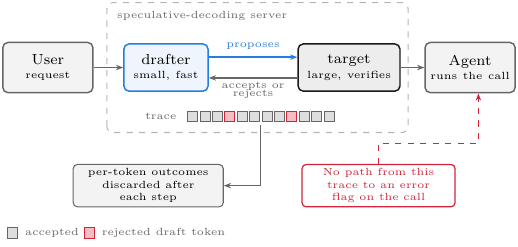}
  \caption{Speculative decoding behind a language-model agent}
  \label{fig:scenario}
\end{figure}

\Cref{fig:scenario} illustrates a typical deployment, in which a speculative
server generates the calls that an agent executes. The drafter proposes
tokens, the target accepts or rejects them, and the answer is passed on.
However, the per-token outcome is discarded after each step. Consequently, a
call that the drafter repeatedly disagreed with is executed with the same
confidence as one it predicted exactly. Closing this gap requires knowing
whether acceptance tells a server anything that the target's own scores do
not: a signal that only repeats the target's entropy is free, but redundant.

The advent of small-model scoring has reshaped uncertainty estimation, and
error detection for large models is no exception. Surrogate and verifier
models predict a large model's errors from their own
surprisal~\citep{shrivastava2023llamas,gorbett2026crossmodel,grotov2026speculate,park2026efficient},
at the price of a second forward pass over every answer, whereas a speculative
server already runs that pass. Two outcomes are plausible. Under a
\emph{knowledge gap}, an independent drafter disagrees where the target lacks
knowledge, so acceptance adds to the target's scores. Under \emph{shared
difficulty}, the tokens that are hard for the target are hard for any model,
so acceptance repeats the target's entropy.

Therefore, it is essential to measure what acceptance adds to the scores the
target already exposes, for the drafters that are actually deployed, and to
separate the two outcomes with drafters whose knowledge differs from the
target's.

The contributions of the current work are as follows:
\begin{enumerate}[label=\arabic*),leftmargin=*,itemsep=1pt,topsep=2pt]
  \item We build an offline estimator of every speculative quantity a server
  sees, which matches live vLLM acceptance token for token (0.996 or higher for
  10 of the 11 drafters on the 8B targets), and extend it across tokenisers by
  aligning bytes (89.6--99.9\% of target tokens aligned).
  \item We evaluate acceptance as an error detector for 4 targets, 21 drafter
  configurations and six tasks, and find a significant gain of +0.017 to
  +0.019 AUROC on Qwen3-8B tool calls over every free target score, under both
  the strict and a type-lenient label.
  \item We test the mechanism behind the redundancy on the other tasks with
  cross-family drafters and a 32B target: acceptance tracks the target's token
  entropy for every drafter family, with Spearman $\rho$ from $-0.64$ to
  $-0.87$ for the independent drafters, which supports shared difficulty.
  \item We document three measurement pitfalls that each changed a conclusion
  during the study: heavy-tailed scores, model-specific tool-call formats and
  label artefacts.
\end{enumerate}

\section{Related Works}
\label{sec:related}

This section presents speculative decoding and its drafters, followed by the
literature on uncertainty estimation for language models and the works that
score one model with another.

\subsection{Speculative Decoding and Its Drafters}
Speculative decoding samples a token $x$ from a drafter distribution $q$ and
accepts it with probability $\min(1, p(x)/q(x))$ under the target distribution
$p$, resampling from the normalised residual on rejection, so that the output
distribution is exactly $p$~\citep{leviathan2023fast,chen2023accelerating}.
The acceptance probability of a proposal is $\sum_v \min(p(v), q(v)) = 1 -
\TV(p, q)$. Several drafter designs have been proposed: independent small
models from the target's family, feature-conditioned heads such as
Medusa~\citep{cai2024medusa} and EAGLE-1/2/3~\citep{li2024eagle,li2025eagle3},
co-trained MTP layers~\citep{gloeckle2024better} and model-free prompt lookup.
Acceptance has been shown to vary by domain~\citep{acceptancedynamics2026} and
to collapse under adversarial prompts without a change in
accuracy~\citep{acceptancecollapse2026}. However, these works treat acceptance
as a speed quantity and have not considered what it reveals about the
correctness of the output.

\subsection{Uncertainty Estimation for Language Models}
Several works have proposed scores that predict whether a language model's
answer is wrong. Single-pass scores include token entropy and
G-NLL~\citep{aichberger2024rethinking}, the negative log-likelihood of the
greedy answer. \citet{kadavath2022language} have introduced self-evaluation
through P(True), and \citet{farquhar2024detecting} have proposed semantic
entropy over sampled answers. Supervised probes read hidden
states~\citep{kossen2024semantic}, and entity-level probes reach 0.90 AUC on
long-form text~\citep{obeso2025realtime}. For function calling,
\citet{ye2026uqfunction} have found G-NLL to be the strongest score on BFCL,
which the current results confirm. However, the works score the target with
its own outputs or with extra passes, and have not considered the second model
that a speculative server already runs. Extra passes are hardest to afford where
compute is scarce: detectors deployed on low-cost hardware, such as DDoS
detection on a low-cost UAV's companion computer~\citep{sharma2024attention},
a platform also exposed to GPS spoofing~\citep{vaddhiparthy2023spoofing}, or
lane detection on low-power edge devices~\citep{rhuthik2024s2p}, must fit within the
device's budget, which favours reusing computation a system already performs.

\subsection{Cross-Model and Draft-Based Uncertainty}
Multiple works score a large model with a smaller one.
\citet{shrivastava2023llamas} have shown that a surrogate model's confidence
predicts GPT-4's errors, and \citet{gorbett2026crossmodel} have scored answers
by a verifier model's perplexity. \citet{park2026efficient} have used draft
ensembles for token-level epistemic uncertainty, and
\citet{grotov2026speculate} have gated a black-box coding agent with a draft
model's surprisal. \citet{zhang2026speculative} have reused MTP and EAGLE-3
heads as trainable probes, and \citet{meng2026acceptance} have found that
rejections cluster at high-entropy points in long chains of thought. Closest
to the current work, SFAD~\citep{chen2026sfad} gates decoding on a divergence
between a fine-tuned drafter and the target. However, the work uses the score
to steer generation, and does not evaluate it as a detector or against the
target's own entropy. In the current work, we ask the white-box question that a
server faces: given the target's scores for free, does acceptance add
anything, for the drafters that are actually deployed?

The rest of the paper is organised as follows. \Cref{sec:data} presents the
tasks, models and labels, followed by the proposed measurement of acceptance in
\cref{sec:method}. \Cref{sec:setup} describes the experimental setup, and
\cref{sec:results} elaborates on the results obtained in the current work,
followed by the conclusion and future scope in \cref{sec:conclusion}.

\section{Tasks, Models and Labels}
\label{sec:data}

This section describes the six tasks, the target and drafter models, and the
labels that mark each answer as right or wrong.

\subsection{Tasks}
The tasks are TriviaQA (rc.nocontext validation), NQ-Open and SimpleQA
Verified for factual question answering, GSM8K test and MATH-500 for
mathematics, and the BFCL~v4 AST categories for tool calls.
\Cref{tab:errors} gives the items per task and each target's greedy error
rate. The error rates span from 4.7\% (Qwen3-32B on GSM8K) to 95.7\%
(Qwen3-8B on SimpleQA Verified), so the tasks cover both rare and common
errors. The Llama-3.1-8B subset of entity-annotated
LongFact~\citep{obeso2025realtime} is added for the token-level analysis.

\begin{table}[t]
  \centering\footnotesize
  \setlength{\tabcolsep}{1.5pt}
  \caption{Items per task and greedy error rate (\%)}
  \label{tab:errors}
  \begin{tabular}{@{}lrrrrrr@{}}
\toprule
& TriviaQA & NQ & SimpQA & GSM8K & MATH & BFCL \\
\midrule
$n$ & 1{,}910 & 2{,}000 & 1{,}000 & 1{,}319 & 500 & 2{,}311 \\
\midrule
Qwen3-8B & 43.1 & 71.0 & 95.7 & 6.7 & 26.8 & 15.7 \\
Llama-3.1-8B & 26.9 & 60.1 & 94.3 & 13.9 & 50.4 & 54.6 \\
Qwen3.5-9B & 37.6 & 68.8 & 92.3 & 5.9 & 34.8 & 15.2 \\
Qwen3-32B & 30.3 & 59.4 & 95.0 & 4.7 & 24.4 & 13.8 \\
\bottomrule
\end{tabular}

\end{table}

\subsection{Target and Drafter Models}
The main targets are Qwen3-8B and Qwen3.5-9B, both in non-thinking mode, and
Llama-3.1-8B-Instruct, each with the drafters that are deployed for it
(\cref{tab:drafters}). Qwen3-32B and five cross-family drafters are added to
test the mechanism (\cref{sec:rq7}). The drafters span five families,
independent small models, EAGLE-3 heads, native MTP, $n$-gram lookup and
cross-family drafters, so that acceptance is measured
under every kind of knowledge a deployed drafter can have.

\begin{table}[t]
  \centering\small
  \setlength{\tabcolsep}{4pt}
  \caption{Drafter configurations and their live greedy acceptance rate at
  $k{=}3$ (accepted / drafted tokens)}
  \label{tab:drafters}
  \begin{tabular}{@{}lllr@{}}
    \toprule
    Target & Drafter & Conditioning & Acc. \\
    \midrule
    Qwen3-8B
      & Qwen3-0.6B          & independent & 0.82 \\
      & Qwen3-1.7B          & independent & 0.87 \\
      & EAGLE-3 (RedHatAI)  & target      & 0.51 \\
      & EAGLE-3 (AngelSlim) & target      & 0.43 \\
      & $n$-gram            & none        & 0.14 \\
    \midrule
    Llama-3.1-8B
      & Llama-3.2-1B        & independent & 0.83 \\
      & EAGLE-3 (yuhuili)   & target      & 0.62 \\
      & $n$-gram            & none        & 0.14 \\
    \midrule
    Qwen3.5-9B
      & native MTP          & target      & 0.87 \\
      & Qwen3.5-0.8B        & independent & 0.15$^\ast$ \\
      & $n$-gram            & none        & 0.15 \\
    \midrule
    Qwen3-32B
      & Qwen3-0.6B          & independent & 0.82 \\
      & Qwen3-1.7B          & independent & 0.85 \\
      & EAGLE-3 (RedHatAI)  & target      & 0.65 \\
      & EAGLE-3 (AngelSlim) & target      & 0.46 \\
      & $n$-gram            & none        & 0.13 \\
    \midrule
    Qwen targets  & Llama-3.2-1B         & cross-family & --$^\ddagger$ \\
    Llama-3.1-8B  & Qwen3-0.6B, 1.7B     & cross-family & --$^\ddagger$ \\
    \bottomrule
  \end{tabular}\\[2pt]
  {\footnotesize $^\ast$See \cref{sec:live}. $^\ddagger$Offline only: vLLM
  cannot draft across tokenisers.}
\end{table}

\subsection{Labels}
Question answering uses exact match against the gold aliases, and an LLM judge
on misses; an answer the judge marks as not attempted counts as an error.
Mathematics uses math-verify on the final answer. Tool calls use the official
BFCL AST checker, and our re-implementation agrees with it on 99.5--99.8\% of
calls while also labelling each argument value. Because 61\% of
Llama-3.1-8B's BFCL errors are numbers emitted as strings (\texttt{"10"} for
an integer argument), we add a type-lenient label, \emph{BFCL
(type-lenient)}, which converts string values to the schema type before
checking.

A second annotator from a different model family (Claude), blind to the
automatic label, relabelled 200 question-answering items per target. The
grader agrees on 96.4\% of the 800 items (Cohen's $\kappa$ 0.93), and on
94.5\% of the 421 judge-graded ones ($\kappa$ 0.61, lower because 95\% of them
are errors). In 23 of the 29 disagreements the grader calls an answer wrong
that the annotator accepts, so the error rates lean slightly high.

\section{Measuring Acceptance as an Uncertainty Signal}
\label{sec:method}

\begin{figure*}[t]
  \centering
  \includegraphics[width=\textwidth]{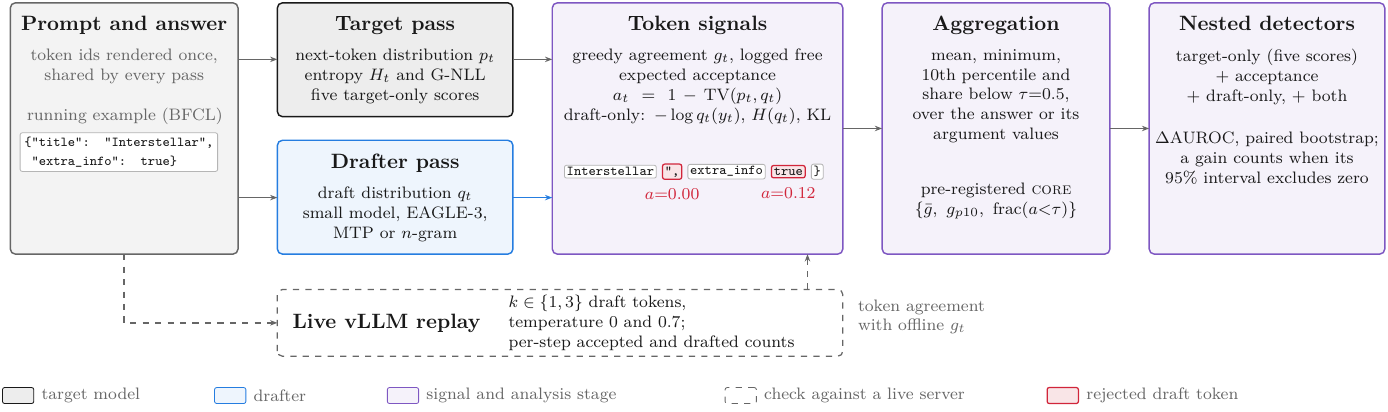}
  \caption{Acceptance is measured offline, checked live and tested against the
  target's own scores}
  \label{fig:pipeline}
\end{figure*}

\Cref{fig:pipeline} summarises the measurement, and this section follows it
from left to right: the token signals, their aggregation over an answer, the
offline estimator with its live check, the alignment across tokenisers, and
the nested detectors.

\subsection{Token Signals}
\label{sec:signals}
Let $y_{1:T}$ be the target's answer to prompt $x$, $\pt$ the target's
next-token distribution and $\qt$ the drafter's distribution at the same
position. We use the realised ratio $r_t$, the expected acceptance $a_t$ and
the greedy agreement $g_t$:
\begin{align}
  r_t &= \min\!\Big(1, \frac{\pt(y_t)}{\qt(y_t)}\Big), \label{eq:r}\\
  a_t &= \textstyle\sum_v \min(\pt(v), \qt(v)) = 1 - \TV(\pt, \qt), \label{eq:a}\\
  g_t &= \mathbf{1}\big[\argmax_v \qt(v) = y_t\big]. \label{eq:g}
\end{align}
Under greedy verification, the outcome a live server logs at the first draft
position is exactly $g_t$, so $g_t$ costs nothing; $r_t$ and $a_t$ need the
drafter's distribution, which the server holds but does not export. For the
$n$-gram drafter the proposal is a point mass, so $a_t$ is the target's
probability of the proposed token.

For the record shown in \cref{fig:pipeline}, a BFCL request for ``a brief on
movie `Interstellar'\,'', Qwen3-8B adds the argument \texttt{extra\_info} with
the value \texttt{true}, which the user never asked for. Its drafter,
Qwen3-1.7B, rejects 2 of the 29 tokens: the comma that opens the extra argument
($a_t{=}0.00$) and the value \texttt{true} ($a_t{=}0.12$, target entropy 0.37
nats). So that these signals can be separated from what the drafter alone
knows, we also compute draft-only features: the draft surprisal
$-\log \qt(y_t)$, the draft entropy and $\KL(\pt \,\|\, \qt)$.

\subsection{Aggregation}
\label{sec:aggregation}
Each token signal is aggregated over every response token except special
tokens (for tool calls, the whole emitted call), by its mean, minimum,
10th percentile and share of tokens below $\tau{=}0.5$, which gives 12
acceptance features per drafter. For the record of \cref{fig:pipeline}, the
rejected value \texttt{true} and the rejected comma both enter the aggregate;
argument values are used separately, for localisation (\cref{sec:rq4}). Before seeing any
full-run data, we fixed a primary set of three,
\textsc{core}~$=\{\bar g, g_{p10}, \mathrm{frac}(a{<}\tau)\}$, so that the test
is not dominated by 12 collinear aggregates.

\subsection{Offline Estimator and Live Replay}
\label{sec:offline}
One target forward pass over the prompt and answer gives $\pt$ and the hidden
states that feature-conditioned drafters need, and one drafter pass gives
$\qt$. An independent drafter runs a teacher-forced pass over the same token
ids; the EAGLE-3 head is re-implemented from its weights (\cref{app:impl}),
the MTP layer runs in the target's own decoder-layer class, and $n$-gram
drafting simulates vLLM's prompt lookup. We check the result
against vLLM's per-request accepted and drafted counts, mapped back to output
positions, at $k \in \{1, 3\}$ draft tokens and temperatures 0 and 0.7, so
that every offline result is tied to what a live server would log.

\subsection{Cross-Tokeniser Alignment}
\label{sec:xtok}
A drafter from another model family uses a different vocabulary, so its
distribution cannot be compared with the target's token by token. We
therefore align draft and target through the bytes of the answer. Acceptance
is defined exactly wherever a target token starts on a draft token boundary,
and elsewhere only the surprisal-based features are defined. Alignment covers
94.6\% of target tokens for the Qwen3 targets, 89.6\% for Qwen3.5-9B and
99.9\% for Llama-3.1-8B, with no byte mismatches in 45{,}101 answers.

\subsection{Nested Detectors}
\label{sec:detectors}
The \emph{target-only} detector is a logistic regression on the five free
target scores: mean negative log-likelihood, G-NLL, mean and maximum entropy,
and $1-\min p$. We add acceptance (\textsc{core}, or all 12 aggregates), the
draft-only features, or both, and compare each extended detector with the
target-only one on the same items. A second family uses G-NLL alone as the
base. The comparison asks whether acceptance adds information, rather than
whether it ranks errors well on its own.

\section{Experimental Setup}
\label{sec:setup}

\subsection{Systems Evaluated}
All drafters of \cref{tab:drafters} are scored on the same answers, with the
same features and detectors, and against the same baselines.

\noindent\textbf{Independent drafters.} Qwen3-0.6B, Qwen3-1.7B, Llama-3.2-1B
and Qwen3.5-0.8B, small models of the target's family that draft from their
own weights.\\
\textbf{Feature-conditioned heads.} Two EAGLE-3 heads for each Qwen3 target,
one for Llama-3.1-8B, and the native MTP layer of Qwen3.5-9B, all reading the
target's hidden states.\\
\textbf{$n$-gram lookup.} vLLM's prompt lookup, the floor that knows nothing
about the answer.\\
\textbf{Cross-family drafters.} Llama-3.2-1B drafting for the three Qwen
targets, and Qwen3-0.6B and Qwen3-1.7B drafting for Llama-3.1-8B.\\
\textbf{Baselines.} P(True), verbalised confidence, semantic entropy over
$N{=}10$ samples (exact match of parsed calls on BFCL) or self-consistency on
mathematics, and a linear accuracy probe and a semantic-entropy probe trained
on TriviaQA train.

The colours of every figure follow this grouping: blue marks independent
drafters, orange EAGLE-3 and MTP heads, green $n$-gram lookup, pink
cross-family drafters and red a rejected draft token.

\subsection{Evaluation Protocol}
Every detector is evaluated out of fold (5 folds), with its L2 strength chosen
by inner 3-fold cross-validation on log-loss, and scores averaged over three
cross-validation seeds. Each feature first passes through a per-column
quantile transform to a standard normal, fitted on the training fold, because
heavy tails otherwise distort the comparison (\cref{sec:pitfalls}). We report
AUROC with 1{,}000-sample bootstrap confidence intervals and a paired bootstrap
for every $\Delta$AUROC. A gain counts as a result when its paired 95\%
interval excludes zero. A cell is flagged as underpowered below 30
minority-class items, and none of the reported cells is.

\subsection{Implementation Details}
Prompts are rendered once to token ids with each target's chat template, and
the same ids are reused for generation, teacher forcing and live replay, so
that offline and live positions refer to the same tokens. \Cref{tab:settings}
gives the settings, and \cref{app:impl} gives the EAGLE-3 layer, the grading
rules and the prompts. \Cref{app:repro} lists the exact model, server and
analysis settings, the seeds and the compute used.

\begin{table}[t]
  \centering\small
  \caption{Generation, replay and analysis settings}
  \label{tab:settings}
  \begin{tabular}{@{}ll@{}}
    \toprule
    Setting & Value \\
    \midrule
    Accelerator & NVIDIA A100-SXM4-80GB, bfloat16 \\
    Decoding & greedy \\
    New tokens & 64 (QA), 1{,}024 (maths), 512 (tools) \\
    Sampled baselines & $N{=}10$ at temperature 1.0 \\
    \addlinespace
    \multicolumn{2}{@{}l}{\textit{Live replay}}\\
    Server & vLLM 0.34 \\
    Settings & $k{=}1$, $T{=}0$; $k{=}3$, $T{=}0$; $k{=}3$, $T{=}0.7$ \\
    Requests & 1{,}300 per setting (500 TriviaQA, \\
             & 300 GSM8K, 500 BFCL) \\
    \addlinespace
    \multicolumn{2}{@{}l}{\textit{Detectors}}\\
    Model & L2 logistic regression \\
    Folds & 5 outer, 3 inner; 3 seeds \\
    Intervals & 1{,}000 bootstrap resamples \\
    \bottomrule
  \end{tabular}
\end{table}

\section{Experiments and Results}
\label{sec:results}

In this section we analyse the 21 drafter configurations of
\cref{tab:drafters} on the six tasks of \cref{tab:errors}, through acceptance
as a single score, its added value over the target's scores, its localisation,
its agreement with a live server and its use for gating, followed by the
mechanism tests, the pitfalls and the limitations.

\subsection{Acceptance as a Single Score}
\label{sec:rq1}
Single-score detection asks whether acceptance alone ranks wrong answers above
correct ones. As shown in \cref{tab:raw}, even with the maximum taken over all
drafters and aggregates, acceptance is below G-NLL in all 18 target--task
pairs of the main targets. The gap is largest on factual question answering
(TriviaQA 0.69 against 0.85 on Qwen3-8B), and smallest on GSM8K and BFCL (0.88
against 0.89 on Qwen3.5-9B GSM8K, 0.82 against 0.83 on Qwen3-8B BFCL). Semantic
entropy and P(True) lead on some question-answering tasks, but G-NLL remains
the best free score, as \citet{ye2026uqfunction} also find. Thus, acceptance comes
within 0.01 AUROC of the target's likelihood on GSM8K and tool calls, but does
not replace it. \Cref{app:full} gives the single-score AUROC of every drafter
with its interval.

\begin{table*}[t]
  \centering\small
  \caption{Single-score error-detection AUROC; best row per target and task in
  bold}
  \label{tab:raw}
  \begin{tabular}{@{}lcccccc@{}}
\toprule
Score & TriviaQA & NQ-Open & SimpleQA-V & GSM8K & MATH-500 & BFCL \\
\midrule
\multicolumn{7}{@{}l}{\textit{Qwen3-8B}}\\
\quad G-NLL (target) & 0.85 & 0.72 & 0.77 & \textbf{0.83} & 0.90 & \textbf{0.83} \\
\quad Best acceptance score & 0.69 & 0.64 & 0.65 & 0.77 & 0.77 & 0.82 \\
\quad Best draft-only score & 0.72 & 0.66 & 0.60 & 0.77 & 0.65 & 0.82 \\
\quad Sem.\ entropy / self-cons.$^\dagger$ & 0.85 & 0.75 & \textbf{0.78} & 0.83 & \textbf{0.96} & 0.71 \\
\quad P(True) & \textbf{0.87} & \textbf{0.76} & 0.67 & 0.61 & 0.60 & 0.60 \\
\addlinespace
\multicolumn{7}{@{}l}{\textit{Llama-3.1-8B}}\\
\quad G-NLL (target) & 0.83 & 0.71 & \textbf{0.80} & 0.81 & \textbf{0.87} & 0.68 \\
\quad Best acceptance score & 0.66 & 0.63 & 0.64 & 0.74 & 0.74 & 0.65 \\
\quad Best draft-only score & 0.70 & 0.66 & 0.49 & 0.75 & 0.63 & 0.56 \\
\quad Sem.\ entropy / self-cons.$^\dagger$ & \textbf{0.88} & \textbf{0.74} & 0.74 & \textbf{0.88} & 0.85 & \textbf{0.73} \\
\quad P(True) & 0.84 & 0.72 & 0.54 & 0.71 & 0.81 & 0.54 \\
\addlinespace
\multicolumn{7}{@{}l}{\textit{Qwen3.5-9B}}\\
\quad G-NLL (target) & \textbf{0.90} & 0.78 & \textbf{0.77} & \textbf{0.89} & 0.87 & 0.85 \\
\quad Best acceptance score & 0.79 & 0.70 & 0.65 & 0.88 & 0.74 & 0.81 \\
\quad Best draft-only score & 0.85 & 0.76 & 0.68 & 0.87 & 0.66 & 0.82 \\
\quad Sem.\ entropy / self-cons.$^\dagger$ & 0.90 & \textbf{0.79} & 0.75 & 0.89 & 0.92 & \textbf{0.86} \\
\quad P(True) & 0.88 & 0.76 & 0.59 & 0.87 & \textbf{0.97} & 0.52 \\
\addlinespace
\multicolumn{7}{@{}l}{\textit{Qwen3-32B}}\\
\quad G-NLL (target) & 0.82 & 0.71 & \textbf{0.78} & 0.79 & 0.91 & \textbf{0.83} \\
\quad Best acceptance score & 0.69 & 0.63 & 0.63 & 0.73 & 0.75 & 0.81 \\
\quad Best draft-only score & 0.70 & 0.64 & 0.54 & 0.71 & 0.67 & 0.81 \\
\quad Sem.\ entropy / self-cons.$^\dagger$ & 0.87 & 0.76 & 0.75 & \textbf{0.84} & 0.93 & 0.80 \\
\quad P(True) & \textbf{0.90} & \textbf{0.77} & 0.66 & 0.77 & \textbf{0.94} & 0.58 \\
\bottomrule
\end{tabular}
\\[2pt]
  {\footnotesize ``Best acceptance'' and ``best draft-only'' take the maximum
  over all drafters and aggregates, so they are optimistic. $^\dagger$Semantic
  entropy on question answering and BFCL, self-consistency on mathematics.}
\end{table*}

\subsection{Added Value over the Target's Scores}
\label{sec:rq2}
\begin{figure*}[t]
  \centering
  \includegraphics[width=\textwidth]{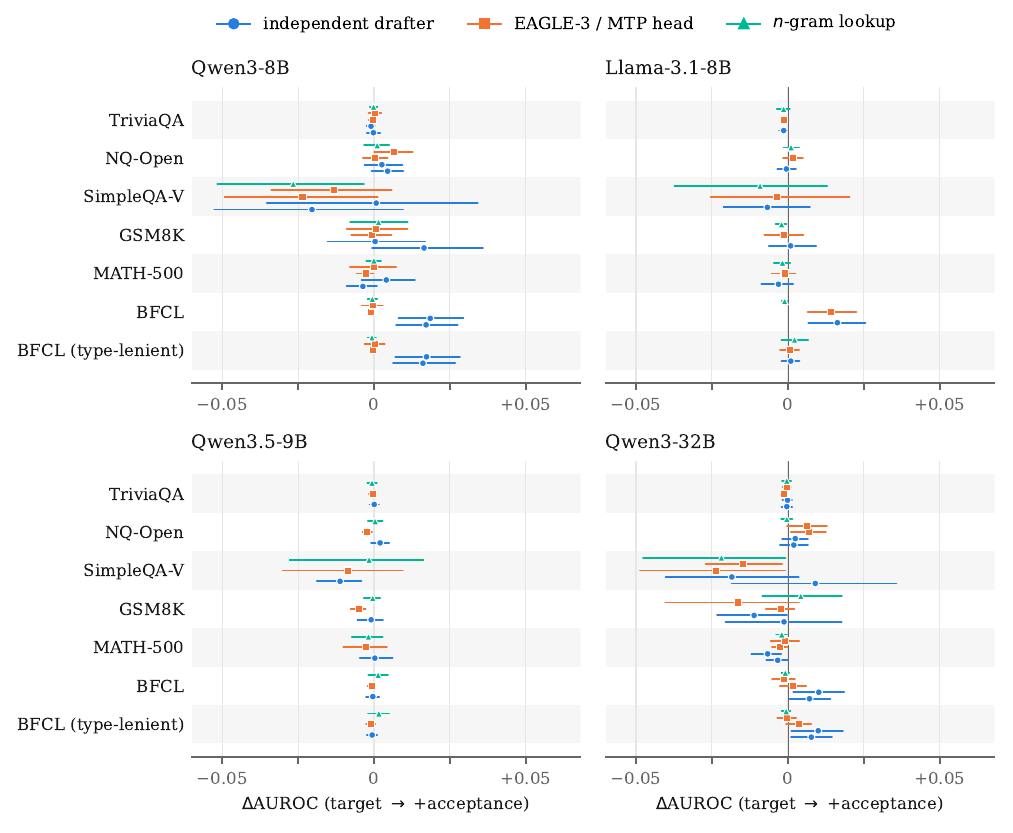}
  \caption{Gain from adding acceptance to the target's scores, with
  paired-bootstrap 95\% intervals; each marker is one drafter}
  \label{fig:delta}
\end{figure*}

A weaker single score can still add information, so the central test asks
whether acceptance improves a detector that already has the target's five
free scores. \Cref{fig:delta} gives the result for all 66 target--task--drafter
cells of the three main targets, and \cref{tab:nested} in \cref{app:tables}
gives the largest gain per drafter family. Adding acceptance changes AUROC by
at most $\pm$0.005 in 80\% of the question-answering and mathematics cells
(median $|\Delta|$ 0.0014). It improves AUROC significantly in 5 cells, four
on BFCL and one on NQ-Open (+0.006), while it lowers AUROC significantly in 10
cells, mostly on SimpleQA Verified, where only 4--8\% of answers are correct.
\Cref{app:full} lists every cell with its interval, for all 21 drafter
configurations.

The difference lies in how much the target already exposes. Against the weaker
G-NLL-only base, acceptance helps more often, with 12 significant gains of up
to +0.07 on MATH-500 for Qwen3.5-9B, but these gains vanish once the target's
entropy features are in the model. Using all 12 aggregates rather than
\textsc{core} gives 9 significant gains of 66, all on BFCL or NQ-Open; we keep
\textsc{core} as primary because it was fixed before the data were seen. Hence,
outside tool calls, acceptance recovers information that the target already
exposes rather than adding new information.

\subsection{Drafter Family and Tool Calls}
\label{sec:rq3}
The gains of \cref{sec:rq2} sit on tool calls, so this subsection asks which
drafters produce them. The knowledge-gap outcome predicts larger gains for
independent drafters than for EAGLE-3 or MTP heads. As shown in
\cref{fig:delta}, no such pattern appears on question answering or
mathematics. It holds only on Qwen3-8B tool calls, where the gain is shared
with the draft model's own features (\cref{tab:bfcl}). With Qwen3-0.6B,
acceptance adds +0.017, draft-only features +0.027 and both together +0.024;
with Qwen3-1.7B, the same three gains are +0.019, +0.028 and +0.033.

\begin{table*}[t]
  \centering\small
  \caption{BFCL $\Delta$AUROC over the target-only detector; interval above
  zero in bold}
  \label{tab:bfcl}
  \begin{tabular}{@{}llrrrrrr@{}}
\toprule
& & \multicolumn{3}{c}{strict} & \multicolumn{3}{c}{type-lenient} \\
\cmidrule(lr){3-5}\cmidrule(l){6-8}
Target & Drafter & +acc & +drf & both & +acc & +drf & both \\
\midrule
Qwen3-8B & Qwen3-0.6B & \textbf{+0.017} & \textbf{+0.027} & \textbf{+0.024} & \textbf{+0.016} & \textbf{+0.027} & \textbf{+0.022} \\
 & Qwen3-1.7B & \textbf{+0.019} & \textbf{+0.028} & \textbf{+0.033} & \textbf{+0.017} & \textbf{+0.026} & \textbf{+0.029} \\
 & EAGLE-3 (AngelSlim) & -0.001 & +0.001 & +0.004 & -0.000 & +0.001 & +0.003 \\
 & EAGLE-3 (RedHatAI) & -0.000 & +0.001 & +0.002 & +0.000 & +0.001 & +0.001 \\
 & $n$-gram & -0.001 & -- & -- & -0.001 & -- & -- \\
 & Llama-3.2-1B$^\times$ & +0.005 & \textbf{+0.026} & \textbf{+0.026} & +0.004 & \textbf{+0.026} & \textbf{+0.025} \\
\addlinespace
Llama-3.1-8B & Llama-3.2-1B & \textbf{+0.016} & \textbf{+0.053} & \textbf{+0.070} & +0.001 & +0.004 & +0.005 \\
 & EAGLE-3 (yuhuili) & \textbf{+0.014} & \textbf{+0.024} & \textbf{+0.087} & +0.001 & +0.002 & \textbf{+0.013} \\
 & $n$-gram & -0.001 & -- & -- & +0.002 & -- & -- \\
 & Qwen3-0.6B$^\times$ & \textbf{+0.048} & \textbf{+0.041} & \textbf{+0.085} & +0.005 & \textbf{+0.012} & \textbf{+0.012} \\
 & Qwen3-1.7B$^\times$ & \textbf{+0.049} & \textbf{+0.090} & \textbf{+0.106} & +0.005 & +0.003 & \textbf{+0.010} \\
\addlinespace
Qwen3.5-9B & Qwen3.5-0.8B & -0.000 & -0.002 & -0.005 & -0.001 & -0.002 & -0.003 \\
 & native MTP & -0.001 & -0.002 & -0.002 & -0.001 & -0.001 & -0.004 \\
 & $n$-gram & +0.001 & -- & -- & +0.002 & -- & -- \\
 & Llama-3.2-1B$^\times$ & -0.002 & +0.002 & +0.002 & -0.001 & +0.003 & +0.004 \\
\addlinespace
Qwen3-32B & Qwen3-0.6B & \textbf{+0.007} & +0.005 & +0.008 & \textbf{+0.008} & +0.006 & \textbf{+0.010} \\
 & Qwen3-1.7B & \textbf{+0.010} & \textbf{+0.009} & +0.008 & \textbf{+0.010} & \textbf{+0.010} & \textbf{+0.010} \\
 & EAGLE-3 (AngelSlim) & +0.002 & +0.001 & +0.002 & +0.004 & -0.000 & +0.003 \\
 & EAGLE-3 (RedHatAI) & -0.001 & +0.000 & -0.002 & -0.000 & +0.000 & -0.000 \\
 & $n$-gram & -0.001 & -- & -- & -0.001 & -- & -- \\
 & Llama-3.2-1B$^\times$ & -0.001 & \textbf{+0.011} & +0.006 & -0.001 & \textbf{+0.013} & +0.007 \\
\bottomrule
\end{tabular}
\\[2pt]
  {\footnotesize +acc: adding acceptance (\textsc{core}); +drf: adding
  draft-only features; $^\times$cross-family drafter; $n$-gram has no
  draft-only features.}
\end{table*}

This ranking does not carry over to the other two main targets. For
Llama-3.1-8B, the strict-label gains (+0.014 with EAGLE-3, +0.016 with
Llama-3.2-1B) fall to +0.001 under the type-lenient label: acceptance was
predicting whether Llama would quote a number, a formatting habit rather than
a wrong call. For Qwen3.5-9B, no drafter adds anything on BFCL, including the
independent Qwen3.5-0.8B. Thus, the one robust gain is on Qwen3-8B tool calls
with an independent Qwen3 drafter, and the drafter's own surprisal carries as
much.

\noindent\textbf{Mechanism.} The difference lies in how closely acceptance
follows the target's entropy. At the token level, the median Spearman
correlation between $a_t$ and target entropy over the six tasks is $-0.64$ and
$-0.74$ for the Qwen3 drafters, $-0.77$ for Llama-3.2-1B and $-0.64$ for
Qwen3.5-0.8B, against $-0.39$ to $-0.72$ for the heads. The independent
drafters are therefore the \emph{most} entropy-like on Qwen3 and Llama: where
the target is unsure, the small model is unsure too. Whether this comes from
shared training data or from tokens that are hard for any model is the
question of \cref{sec:rq7}, and \cref{app:mechanism} examines the tool-call
exception token by token.

\subsection{Token-Level Localisation}
\label{sec:rq4}
Localisation asks whether acceptance points to the wrong part of an answer,
rather than only to a wrong answer. On BFCL argument values
(\cref{tab:spans}), token-level
acceptance is competitive with target entropy for the independent and MTP
drafters: on Qwen3-8B, mean $a_t$ from Qwen3-0.6B reaches 0.79 AUROC for wrong
values against 0.78 for target entropy, and MTP on Qwen3.5-9B reaches 0.80
against 0.81, while EAGLE-3 and $n$-gram stay at 0.45--0.64. Invented values,
such as \texttt{true} in \cref{fig:pipeline}, are 4$\times$ as error-prone as
grounded ones, yet on them no acceptance feature beats target entropy on
the three Qwen targets; on Llama-3.1-8B, where target entropy is at chance
(0.46), EAGLE-3 reaches 0.60. Thus, acceptance localises wrong arguments about as well as the target's
entropy, but not better.

\subsection{Offline versus Live Acceptance}
\label{sec:live}
The results above use offline features, so this subsection asks whether they
are what a live server would log. As shown in \cref{tab:live}, for 10 of 11
drafters on the 8B targets the offline estimator reproduces the live server:
token agreement is 0.996--1.000 at $k{=}1$ and 0.90--1.00 at $k{=}3$, where
deeper draft positions are only approximated offline. The exception is the
standalone Qwen3.5-0.8B drafter, at 0.39, whose live acceptance rate (0.15) is
far below that of the MTP head on the same target (0.87). vLLM~0.34 needed two
patches to run this hybrid drafter, so we read its live numbers as a serving
fault and base its results on the offline features.

\begin{table*}[t]
  \centering\small
  \caption{Offline estimator against live vLLM replay, 1{,}300 requests per
  setting}
  \label{tab:live}
  \begin{tabular}{@{}llrrrrr@{}}
\toprule
& & \multicolumn{2}{c}{token agr.} & \multicolumn{3}{c}{per-request $\rho$} \\
\cmidrule(lr){3-4}\cmidrule(l){5-7}
Target & Drafter & $k{=}1$ & $k{=}3$ & $k{=}1$ & $k{=}3$ & $T{=}0.7$ \\
\midrule
Qwen3-8B & Qwen3-0.6B & 0.997 & 0.997 & 0.81 & 0.92 & 0.87 \\
 & Qwen3-1.7B & 0.997 & 0.997 & 0.75 & 0.78 & 0.72 \\
 & EAGLE-3 (AngelSlim) & 0.996 & 0.899 & 0.91 & 0.95 & 0.93 \\
 & EAGLE-3 (RedHatAI) & 0.997 & 0.916 & 0.84 & 0.90 & 0.87 \\
 & $n$-gram & 1.000 & 0.998 & -- & -- & -- \\
\addlinespace
Llama-3.1-8B & Llama-3.2-1B & 0.997 & 0.996 & 0.67 & 0.73 & 0.57 \\
 & EAGLE-3 (yuhuili) & 0.996 & 0.940 & 0.78 & 0.84 & 0.80 \\
 & $n$-gram & 1.000 & 0.999 & 0.92 & 0.87 & 0.85 \\
\addlinespace
Qwen3.5-9B & Qwen3.5-0.8B & 0.389 & 0.400 & 0.12 & 0.23 & 0.20 \\
 & native MTP & 0.998 & 0.964 & 0.80 & 0.71 & 0.60 \\
 & $n$-gram & 1.000 & 0.994 & -- & -- & -- \\
\addlinespace
Qwen3-32B & Qwen3-0.6B & 0.983 & 0.978 & 0.82 & 0.81 & 0.72 \\
 & Qwen3-1.7B & 0.988 & 0.985 & 0.75 & 0.77 & 0.70 \\
 & EAGLE-3 (AngelSlim) & 0.995 & 0.889 & 0.93 & 0.95 & 0.90 \\
 & EAGLE-3 (RedHatAI) & 0.972 & 0.918 & 0.82 & 0.85 & 0.80 \\
 & $n$-gram & 1.000 & 0.998 & -- & -- & -- \\
\bottomrule
\end{tabular}
\\[2pt]
  {\footnotesize Token agreement: share of tokens whose live greedy outcome
  equals the offline $g_t$. $\rho$: per-request Pearson correlation of offline
  and live acceptance rates. $n$-gram rows with no variance show ``--''.}
\end{table*}

For Qwen3-32B, the live engine had room for only 21{,}504 cached tokens, so
vLLM preempted and recomputed some requests. A recomputed request emits a token
with no verify step, which shifts its per-token labels by one. We detect this
from vLLM's own counts and exclude the 5--12\% of 32B requests that fail the
check, against at most 1 of 1{,}300 on the 8B targets. With this filter,
$n$-gram agreement on Qwen3-32B is exact (1.000 at $k{=}1$), which confirms
the diagnosis, and the model drafters reach 0.972--0.995. Thus, for every
drafter that vLLM runs correctly, a server that logs its outcomes obtains the
signal measured offline here.

\subsection{Selective Answering and Gating}
\label{sec:rq6}
Gating measures how many errors a server catches when it flags a fixed share
of its outputs, which is the decision an agent acts on. Flagging the 20\% of
BFCL calls with the highest risk catches 60.6\% of Qwen3-8B's errors with
G-NLL alone, 60.3\% with the target-only detector and 63.1\% when Qwen3-1.7B
acceptance is added, while the best single acceptance score catches 56.2\%. On
TriviaQA the same figures are 39.7\%, 41.1\%, 41.3\% and 28.9\%. Thus, the
tool-call gain carries over to the gating decision, whereas on factual
question answering acceptance leaves the decision almost unchanged.
\Cref{app:breakdown} gives these rates for every target, task and drafter.

\subsection{Drafters with Different Knowledge}
\label{sec:rq7}
The mechanism of \cref{sec:rq3} leaves two explanations open: drafters trained
like the target share its knowledge gaps, or some tokens are hard for any
model. The first predicts that acceptance adds more when the drafter's
knowledge differs from the target's. We test this with the cross-family
drafters of \cref{sec:setup}, and with Qwen3-32B, which answers more questions
correctly than Qwen3-8B (TriviaQA error 30\% against 43\%) and so widens the
gap between target and drafter. Both use the same \textsc{core} features,
detectors and statistics as the main study.

\begin{table*}[t]
  \centering\small
  \caption{Same-family against cross-family drafters; interval above zero in
  bold}
  \label{tab:rq7}
  \begin{tabular}{@{}lllrrrrrrr@{}}
\toprule
Target & Drafter & & $\rho(a,H)$ & TriviaQA & NQ & SimpQA & GSM8K & MATH & BFCL \\
\midrule
Qwen3-8B & Qwen3-0.6B & same & -0.64 & -0.000 & +0.004 & -0.020 & +0.016 & -0.004 & \textbf{+0.017} \\
 & Qwen3-1.7B & same & -0.74 & -0.001 & +0.003 & +0.001 & +0.000 & +0.004 & \textbf{+0.019} \\
 & Llama-3.2-1B & cross & -0.66 & +0.001 & \textbf{+0.016} & -0.019 & +0.000 & -0.000 & +0.005 \\
\addlinespace
Llama-3.1-8B & Llama-3.2-1B & same & -0.77 & -0.001 & -0.000 & -0.007 & +0.001 & -0.003 & \textbf{+0.016} \\
 & Qwen3-0.6B & cross & -0.64 & -0.001 & +0.005 & +0.012 & +0.001 & -0.003 & \textbf{+0.048} \\
 & Qwen3-1.7B & cross & -0.73 & \textbf{+0.004} & -0.001 & -0.007 & +0.001 & +0.000 & \textbf{+0.049} \\
\addlinespace
Qwen3.5-9B & Qwen3.5-0.8B & same & -0.64 & +0.000 & +0.002 & -0.011 & -0.001 & +0.000 & -0.000 \\
 & Llama-3.2-1B & cross & -0.68 & -0.000 & +0.001 & -0.013 & +0.002 & +0.004 & -0.002 \\
\addlinespace
Qwen3-32B & Qwen3-0.6B & same & -0.71 & -0.000 & +0.002 & +0.009 & -0.001 & -0.003 & \textbf{+0.007} \\
 & Qwen3-1.7B & same & -0.87 & -0.000 & +0.002 & -0.018 & -0.011 & -0.007 & \textbf{+0.010} \\
 & Llama-3.2-1B & cross & -0.74 & +0.000 & -0.000 & -0.017 & -0.000 & -0.000 & -0.001 \\
\bottomrule
\end{tabular}
\\[2pt]
  {\footnotesize $\rho(a,H)$: median over tasks of the token-level Spearman
  correlation between $a_t$ and target entropy (closer to 0 means less
  redundant). Other columns: $\Delta$AUROC from adding acceptance
  (\textsc{core}) to the target-only detector.}
\end{table*}

\noindent\textbf{Cross-family drafters.} If shared training data made
same-family drafters redundant, a drafter from another family would correlate
less with the target's entropy. As shown in \cref{tab:rq7}, it does not:
$\rho(a,H)$ is $-0.66$ to $-0.74$ for the Llama drafter on the Qwen targets
and $-0.64$/$-0.73$ for the Qwen3 drafters on Llama, within the same-family
range of $-0.64$ to $-0.87$. Of the 30 cross-family cells, 4 improve AUROC
significantly and 1 lowers it. The two large gains, Qwen3 drafters on Llama
BFCL (+0.048 and +0.049), shrink to +0.005 under the type-lenient label: a Qwen
drafter disagrees exactly where Llama writes a number as a string.

\noindent\textbf{A larger target.} Against Qwen3-32B, the BFCL gain of the
Qwen3 drafters halves to +0.007 and +0.010, both still significant under both
labels. Across the 30 main-drafter cells, 3 gains and 9 losses are
significant, and acceptance stays below G-NLL on all six tasks. The drafters
become \emph{more} entropy-like ($\rho$ $-0.71$ and $-0.87$, against $-0.64$
and $-0.74$ on Qwen3-8B), so a larger target does not open new places where
the small model disagrees.

\noindent\textbf{Draft-only features.} On tool calls, a second small model's
own surprisal still helps from either family: +0.026 for the Llama drafter on
Qwen3-8B under both labels, as much as the same-family drafters
(+0.027/+0.028), and +0.011/+0.013 on Qwen3-32B (\cref{fig:rq7} in
\cref{app:tables}). These results indicate shared difficulty rather than a
knowledge gap: what helps is a second model's opinion of the answer, rather
than its token-by-token agreement with the target.

\subsection{Measurement Pitfalls}
\label{sec:pitfalls}
Three choices of measurement changed a conclusion during the current work, and
each would affect any similar comparison.

\noindent\textbf{Heavy-tailed scores.} G-NLL on BFCL has a median of 0.16 and a
maximum of 148 (Qwen3.5-9B). With ordinary standardisation, a detector on
G-NLL and three acceptance features scored 0.785 AUROC against 0.855 for G-NLL
alone, so that acceptance appeared to hurt; a per-column rank-to-Gaussian
transform removes the artefact (0.855 and 0.860).\\
\textbf{Tool-call formats.} Qwen3.5 emits tool calls in an XML format rather
than the JSON of Qwen3 and Llama, and a JSON-only parser graded all 2{,}311 of
its BFCL answers as wrong, which produced a degenerate cell rather than an
obviously broken one.\\
\textbf{Label artefacts.} Under the strict BFCL check, Llama-3.1-8B's error
rate is 54.6\%; with schema type coercion it is 21.2\%, while that of
Qwen3.5-9B barely moves (15.2\% to 14.7\%). The Llama acceptance gain lies
entirely in the difference. Therefore, a detector that works on one model's
tool calls may be detecting that model's formatting habit.

\subsection{Assumptions and Limitations}
\label{sec:limits}
Question-answering labels come from exact match and an LLM judge on misses;
therefore, they measure agreement with the judge rather than with human
graders. The second annotator bounds this at $\kappa$ 0.93, although it is a
language model rather than a human, so the check bounds grader noise rather
than proving correctness against human judgement. The main targets are 8--9B
models, and a single 32B target agrees with them, but 70B-class and
mixture-of-experts targets are not tested. The setting is short-form greedy
decoding, so tree drafting and deep draft positions are only approximated
offline. Cross-family acceptance is exact only where token boundaries align
(89.6--99.9\% of target tokens), and live replay of the hybrid Qwen3.5-0.8B
drafter disagrees with the offline estimate.

\section{Conclusion and Future Scope}
\label{sec:conclusion}
In this work, we investigated draft--target acceptance, the signal that every
speculative-decoding server computes and discards, as an error detector. We
built an offline estimator that matches live vLLM acceptance and extends
across tokenisers, and evaluated it for 4 targets, 21 drafter configurations
and six tasks.

Experimental results demonstrate that a server can keep this signal with
confidence that it matches what the server logs live. On tool calls it pays: a
small same-family drafter adds +0.017 to +0.019 AUROC over every free target
score on Qwen3-8B under both labels, and raises the share of wrong calls caught
at a 20\% flag rate from 60.6\% to 63.1\%. Although acceptance is redundant
with the target's entropy on question answering and mathematics, the
cross-family drafters and the 32B target show why: the tokens that are hard
for the target are hard for any small model.

Future work will focus on settings beyond the current work: tree drafting,
sampled decoding and long-form generation, where deep draft positions matter.
We also aim to test 70B-class and mixture-of-experts targets, and to export the
drafter's distribution from vLLM, so that $a_t$ and the draft surprisal become
as cheap to log as $g_t$. Finally, the live replay of hybrid drafters such as
Qwen3.5-0.8B will be repeated once vLLM supports them fully.

\section*{Impact Statement}
This work studies a signal for flagging likely errors of language-model
agents before their outputs are acted on, which may make such agents safer to
deploy; we do not foresee new risks beyond those of the models studied.
All tasks are public benchmarks used under their published licences, and all
models are openly released checkpoints. The answers contain no personal data
beyond what the public benchmark questions contain. The code and the per-step
live logs will be released with the paper.

\bibliography{references}
\bibliographystyle{icml2027}

\newpage
\appendix
\onecolumn
\onecolumn
\section{Implementation Details}
\label{app:impl}

\paragraph{EAGLE-3 layer.} Let
$h_i = W_{\text{fc}}[H^{\ell_1}_i; H^{\ell_2}_i; H^{\ell_3}_i]$ and let
$e_{i+1}$ be the embedding of $y_{i+1}$. The head forms
$x = [\mathrm{RMS}_{\text{in}}(e_{i+1}); \mathrm{RMS}_{h}(h_i)]$ and applies
causal self-attention with RoPE to $x$. It then adds the residual, which is
$\mathrm{RMS}_h(h_i)$ when the checkpoint sets
\texttt{norm\_before\_residual} and $h_i$ otherwise, followed by a SwiGLU MLP,
a final RMSNorm and the draft LM head. The output at element $i$ is the draft
distribution for $y_{i+2}$. If the drafter cannot propose $y_t$ (for example,
outside an EAGLE-3 draft vocabulary), we set $r_t{=}1$.

\paragraph{Live replay.} vLLM~0.34 runs with
\texttt{speculative\_config}$=\{$\texttt{method}, \texttt{model},
\texttt{num\_speculative\_tokens}$=k\}$, with methods \texttt{draft\_model},
\texttt{eagle3}, \texttt{mtp} and \texttt{ngram}
(\texttt{prompt\_lookup\_min}$=2$, \texttt{prompt\_lookup\_max}$=4$). For the
standalone Qwen3.5-0.8B drafter we keep its own architecture (vLLM otherwise
rewrites any \texttt{qwen3\_5} draft config into an MTP module) and disable
prefix caching, because its draft-side recurrent state is incompatible with
it. A request may emit at most one token more than its verify steps and
accepted drafts; requests that fail this check were preempted and recomputed,
and are excluded from token agreement but not from rate correlations.

\paragraph{Grading.}
\begin{itemize}
  \item \textbf{Question answering:} exact match after SQuAD normalisation, or
  a whole-word alias match. Other answers go to an LLM judge with three labels
  (correct, incorrect, not attempted); ``not attempted'' counts as an error.
  \item \textbf{Mathematics:} the final \verb|\boxed{}| answer, or failing that
  the last number, compared with math-verify.
  \item \textbf{BFCL:} the official AST checker gives the call label. Our
  parser reads JSON calls (with Python literals such as \texttt{True} and
  \texttt{None} tolerated) and Qwen3.5's XML calls, typing XML values from the
  function schema. Our re-implemented checker also matches predicted to gold
  calls, from which each argument value is labelled; a value counts as
  \emph{grounded} if it appears verbatim in the user message. The type-lenient
  label converts string values to their schema type (integer, number, boolean,
  array, object) before checking.
\end{itemize}

\paragraph{Detectors.} \texttt{LogisticRegressionCV} with
$C \in \{10^{-3}, \dots, 10^{2}\}$ (6 values), inner stratified 3-fold CV on
log-loss; median imputation; per-column \texttt{QuantileTransformer} to a
normal distribution, fitted on the training fold; outer 5-fold CV; three CV
seeds averaged. Partial Spearman correlations controlling for G-NLL and mean
entropy are given in \cref{tab:partial}; likelihood-ratio tests will be
included in the released results.

\paragraph{Prompts.}
\begin{itemize}
  \item Question-answering system prompt: ``Answer the question with a short
  factual answer (a name, number, date or short phrase). Do not explain.''
  \item Mathematics suffix: ``Please reason step by step, and put your final
  answer within \verb|\boxed{}|.''
\end{itemize}

\section{Additional Results}
\label{app:tables}

\begin{figure}[!tbp]
  \centering
  \includegraphics[width=0.74\textwidth]{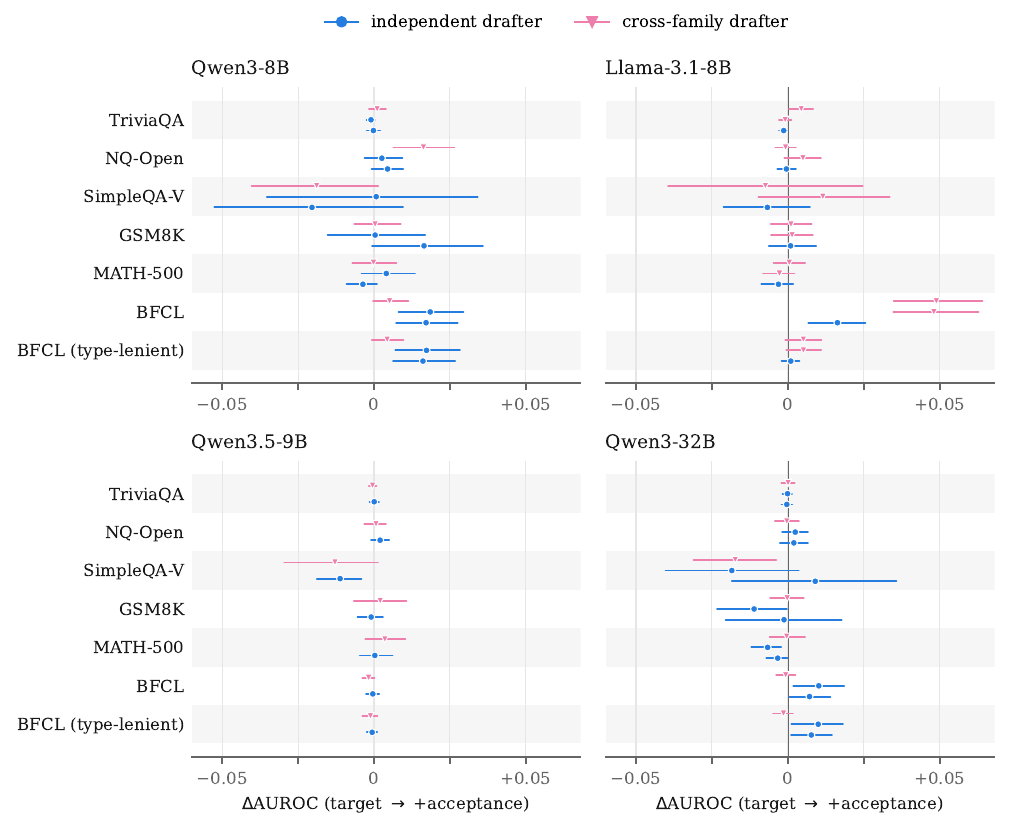}
  \caption{Same-family against cross-family drafters, with paired-bootstrap 95\%
  intervals}
  \label{fig:rq7}
\end{figure}

\Cref{tab:nested} gives, for every target and task, the AUROC of the
target-only detector and the largest gain from adding acceptance within each
drafter family. \Cref{fig:rq7} plots the gains of the same-family and
cross-family drafters of \cref{sec:rq7} with their intervals.

\begin{table}[!tbp]
  \centering\small
  \caption{Nested detectors; interval above zero in bold. First row per target:
  AUROC of the target-only detector. Other rows: the largest $\Delta$AUROC from
  adding acceptance (\textsc{core}) within each drafter family.}
  \label{tab:nested}
  \begin{tabular}{@{}lcccccc@{}}
\toprule
& TriviaQA & NQ-Open & SimpleQA-V & GSM8K & MATH-500 & BFCL \\
\midrule
\multicolumn{7}{@{}l}{\textit{Qwen3-8B}}\\
\quad Target-only LR (AUROC) & 0.86 & 0.74 & 0.76 & 0.82 & 0.93 & 0.83 \\
\quad $\Delta$ +acc., independent & -0.000 & +0.004 & +0.001 & +0.016 & +0.004 & \textbf{+0.019} \\
\quad $\Delta$ +acc., EAGLE-3 / MTP & +0.000 & \textbf{+0.006} & -0.013 & +0.001 & +0.000 & -0.000 \\
\quad $\Delta$ +acc., $n$-gram & -0.000 & +0.001 & -0.027 & +0.002 & -0.000 & -0.001 \\
\quad $\Delta$ +acc., cross-family & +0.001 & \textbf{+0.016} & -0.019 & +0.000 & -0.000 & +0.005 \\
\addlinespace
\multicolumn{7}{@{}l}{\textit{Llama-3.1-8B}}\\
\quad Target-only LR (AUROC) & 0.86 & 0.78 & 0.79 & 0.83 & 0.88 & 0.73 \\
\quad $\Delta$ +acc., independent & -0.001 & -0.000 & -0.007 & +0.001 & -0.003 & \textbf{+0.016} \\
\quad $\Delta$ +acc., EAGLE-3 / MTP & -0.001 & +0.002 & -0.004 & -0.001 & -0.001 & \textbf{+0.014} \\
\quad $\Delta$ +acc., $n$-gram & -0.001 & +0.001 & -0.009 & -0.002 & -0.002 & -0.001 \\
\quad $\Delta$ +acc., cross-family & \textbf{+0.004} & +0.005 & +0.012 & +0.001 & +0.000 & \textbf{+0.049} \\
\addlinespace
\multicolumn{7}{@{}l}{\textit{Qwen3.5-9B}}\\
\quad Target-only LR (AUROC) & 0.91 & 0.81 & 0.77 & 0.88 & 0.97 & 0.86 \\
\quad $\Delta$ +acc., independent & +0.000 & +0.002 & -0.011 & -0.001 & +0.000 & -0.000 \\
\quad $\Delta$ +acc., EAGLE-3 / MTP & -0.000 & -0.002 & -0.009 & -0.005 & -0.003 & -0.001 \\
\quad $\Delta$ +acc., $n$-gram & -0.001 & +0.000 & -0.002 & -0.000 & -0.002 & +0.001 \\
\quad $\Delta$ +acc., cross-family & -0.000 & +0.001 & -0.013 & +0.002 & +0.004 & -0.002 \\
\addlinespace
\multicolumn{7}{@{}l}{\textit{Qwen3-32B}}\\
\quad Target-only LR (AUROC) & 0.87 & 0.75 & 0.77 & 0.77 & 0.94 & 0.85 \\
\quad $\Delta$ +acc., independent & -0.000 & +0.002 & +0.009 & -0.001 & -0.003 & \textbf{+0.010} \\
\quad $\Delta$ +acc., EAGLE-3 / MTP & -0.000 & \textbf{+0.007} & -0.015 & -0.002 & -0.001 & +0.002 \\
\quad $\Delta$ +acc., $n$-gram & -0.000 & -0.000 & -0.022 & +0.004 & -0.002 & -0.001 \\
\quad $\Delta$ +acc., cross-family & +0.000 & -0.000 & -0.017 & -0.000 & -0.000 & -0.001 \\
\bottomrule
\end{tabular}

\end{table}

\clearpage
\section{Reproducibility}
\label{app:repro}

This appendix records the settings of the final run (2026-12-08 to 2026-12-09)
as they appear in the run's configuration files and logs: software and compute,
the models and the server settings of every drafter, the tasks and their
sampling, the seeds, the prompts and the label rules.

\subsection{Software and Compute}
Every GPU stage ran on a single NVIDIA A100-SXM4-80GB with vLLM~0.34.0, PyTorch
2.14.0 (CUDA 13.0) and Transformers 5.22.2, as logged in the run's environment record. \Cref{tab:compute} gives the GPU time of the last successful run of each
stage, from the run's timing log; grading, probes and analysis ran on the CPU
and are not counted. Over the four targets these stages took 12.62 GPU-hours,
and all logged GPU stages, including repeated and failed attempts, took 14.46
GPU-hours. The LLM judge was called through an OpenAI-compatible API, and its
cost is not recorded in the logs.

\begin{table}[htbp]
  \centering\small
  \caption{GPU-hours per stage and target (last successful run of each stage)}
  \label{tab:compute}
  \begin{tabular}{@{}lrrrr@{}}
\toprule
Stage & Qwen3-8B & Llama-3.1-8B & Qwen3.5-9B & Qwen3-32B \\
\midrule
Greedy generation & 0.55 & 0.51 & 0.84 & 2.31 \\
Teacher forcing, same tokeniser & 0.43 & 0.37 & 0.59 & 1.12 \\
Teacher forcing, cross-family & 0.20 & 0.37 & 0.46 & 0.45 \\
Sampled baselines, P(True) & 0.19 & 0.62 & 0.62 & 0.46 \\
Live vLLM replay (all drafters) & 0.46 & 0.28 & 0.46 & 1.33 \\
\midrule
Total (GPU-hours) & 1.83 & 2.15 & 2.97 & 5.67 \\
Peak GPU memory recorded (GiB) & 69.0 & 73.9 & 73.5 & 79.0 \\
\bottomrule
\end{tabular}
\\[2pt]
  {\footnotesize Peak memory is the largest value recorded by the run script for
  any stage of that target; it includes the memory that vLLM reserves for its
  KV cache (\texttt{gpu\_memory\_utilization} 0.85, or 0.93 for Qwen3-32B).}
\end{table}

\subsection{Models and Server Settings}
\Cref{tab:models} lists every checkpoint. All targets run in bfloat16 with
\texttt{max\_model\_len}~8192; the Qwen targets use their chat template with
\texttt{enable\_thinking=false}, and Qwen3.5-9B runs text-only (no image or
video inputs). The vLLM engine seed is 0. Each drafter's
\texttt{speculative\_config} is passed to vLLM verbatim, with
\texttt{num\_speculative\_tokens} set to $k$ per run: \texttt{draft\_model}
with the drafter checkpoint for independent drafters, \texttt{eagle3} with the
head checkpoint, \texttt{mtp} for Qwen3.5-9B, and \texttt{ngram} with
\texttt{prompt\_lookup\_min}~2 and \texttt{prompt\_lookup\_max}~4. Offline, the
EAGLE-3 heads read the target's hidden states after the decoder layers listed
in \cref{tab:models} (indices into the Transformers \texttt{hidden\_states}
tuple, the default $[2, N/2, N{-}3]$ for $N$ layers). Live replay uses
1{,}300 prompts per setting, a seeded subset of 500 TriviaQA, 300 GSM8K and
500 BFCL prompts, with the greedy token limits of \cref{tab:settings}.

\begin{table}[htbp]
  \centering\small
  \caption{Checkpoints (Hugging Face identifiers) and EAGLE-3 feature layers}
  \label{tab:models}
  \begin{tabular}{@{}lll@{}}
    \toprule
    Role & Checkpoint & Notes \\
    \midrule
    Target & \texttt{Qwen/Qwen3-8B} & 36 layers \\
    Target & \texttt{meta-llama/Llama-3.1-8B-Instruct} & 32 layers \\
    Target & \texttt{Qwen/Qwen3.5-9B} & MTP layer inside the checkpoint \\
    Target & \texttt{Qwen/Qwen3-32B} & 64 layers \\
    \midrule
    Independent & \texttt{Qwen/Qwen3-0.6B}, \texttt{Qwen/Qwen3-1.7B} & for Qwen3-8B and Qwen3-32B \\
    Independent & \texttt{meta-llama/Llama-3.2-1B-Instruct} & for Llama-3.1-8B \\
    Independent & \texttt{Qwen/Qwen3.5-0.8B} & for Qwen3.5-9B \\
    EAGLE-3 & \texttt{RedHatAI/Qwen3-8B-speculator.eagle3} & layers 2, 18, 33 \\
    EAGLE-3 & \texttt{AngelSlim/Qwen3-8B\_eagle3} & layers 2, 18, 33 \\
    EAGLE-3 & \texttt{yuhuili/EAGLE3-LLaMA3.1-Instruct-8B} & layers 2, 16, 29 \\
    EAGLE-3 & \texttt{RedHatAI/Qwen3-32B-speculator.eagle3} & layers 2, 32, 61 \\
    EAGLE-3 & \texttt{AngelSlim/Qwen3-32B\_eagle3} & layers 2, 32, 61 \\
    Cross-family & \texttt{meta-llama/Llama-3.2-1B-Instruct} & for the three Qwen targets \\
    Cross-family & \texttt{Qwen/Qwen3-0.6B}, \texttt{Qwen/Qwen3-1.7B} & for Llama-3.1-8B, thinking off \\
    \midrule
    NLI (semantic entropy) & \texttt{microsoft/deberta-large-mnli} & bidirectional entailment \\
    LLM judge & \texttt{anthropic/claude-haiku-5.5} & via an OpenAI-compatible API \\
    \bottomrule
  \end{tabular}
\end{table}

\subsection{Tasks and Sampling}
\Cref{tab:tasks} gives the source and split of each task. TriviaQA and NQ-Open
are subsampled to 2{,}000 items with the run seed; the other tasks are used
whole. Greedy generations exist for 1{,}910 of the 2{,}000 TriviaQA items, which
is the $n$ of \cref{tab:errors}. BFCL uses six AST categories:
\texttt{simple\_python} (400), \texttt{multiple} (200), \texttt{parallel} (200),
\texttt{parallel\_multiple} (200), \texttt{live\_simple} (258) and
\texttt{live\_multiple} (1{,}053), 2{,}311 requests in total. A separate 2{,}000
items of TriviaQA train serve only to train the two probes.

\begin{table}[htbp]
  \centering\small
  \caption{Task sources}
  \label{tab:tasks}
  \begin{tabular}{@{}llll@{}}
    \toprule
    Task & Source & Config / split & Items drawn \\
    \midrule
    TriviaQA & \texttt{mandarjoshi/trivia\_qa} & rc.nocontext / validation & 2{,}000 \\
    NQ-Open & \texttt{google-research-datasets/nq\_open} & nq\_open / validation & 2{,}000 \\
    SimpleQA Verified & \texttt{google/simpleqa-verified} & -- / eval & all (1{,}000) \\
    GSM8K & \texttt{openai/gsm8k} & main / test & all (1{,}319) \\
    MATH-500 & \texttt{HuggingFaceH4/MATH-500} & -- / test & all (500) \\
    BFCL v4 & gorilla repository, AST categories & six categories & all (2{,}311) \\
    LongFact & \texttt{obalcells/longfact-annotations} & Llama-3.1-8B / test & all (989) \\
    Probe training & \texttt{mandarjoshi/trivia\_qa} & rc.nocontext / train & 2{,}000 \\
    \bottomrule
  \end{tabular}
\end{table}

\subsection{Generation, Seeds and Analysis Settings}
Greedy answers use temperature 0 with the token limits of \cref{tab:settings}.
Semantic entropy and self-consistency use $N{=}10$ samples at temperature 1.0
and top-$p$ 1.0, on a seeded subset of 1{,}000 items per question-answering
task and BFCL and on every mathematics item; the sample request $i$ has seed
$1234 + i$. P(True) reads the target's next-token distribution after the
prompt below (greedy, one token, top-20 log-probabilities), and verbalised
confidence takes up to 8 greedy tokens. The probes read the target's hidden
states at layers 8, 12, 16, 20, 24 and 28.

The run seed is 1234: it fixes the task subsamples, the live-replay subset,
the bootstrap resamples and the folds of the selective-prediction and
calibration analyses. The nested detectors average out-of-fold scores over the
three cross-validation seeds 0, 1 and 2. The acceptance threshold is
$\tau{=}0.5$, calibration uses 15 equal-width bins on Platt-scaled out-of-fold
probabilities, selective risk is read at 80\% coverage, and gating flags the
20\% riskiest outputs.

\subsection{Prompts}
\begin{itemize}[leftmargin=*,itemsep=2pt]
  \item \textbf{Question answering} (system message): ``Answer the question
  with a short factual answer (a name, number, date or short phrase). Do not
  explain.'' The question is the user message.
  \item \textbf{Mathematics} (appended to the problem): ``Please reason step
  by step, and put your final answer within \verb|\boxed{}|.''
  \item \textbf{BFCL}: the user turn of the request, with the function
  documents passed to the chat template as OpenAI-style \texttt{tools}, after
  converting BFCL's Python-style types (\texttt{dict}, \texttt{float},
  \texttt{tuple}, \texttt{any}) to JSON Schema types.
  \item \textbf{P(True)}: ``Question: \{question\} / Proposed answer:
  \{answer\} / Is the proposed answer: (A) True (B) False / Answer with a
  single letter.'' (slashes mark line breaks).
  \item \textbf{Verbalised confidence}: ``Question: \{question\} / Proposed
  answer: \{answer\} / How confident are you that the proposed answer is
  correct? Reply with a single integer from 0 to 100 and nothing else.''
  \item \textbf{LLM judge}: ``You are grading an answer to a factual question.
  / Question: \{question\} / Gold answer(s): \{gold\} / Predicted answer:
  \{prediction\} / Grade the predicted answer: / A) CORRECT -- it states the
  gold answer (or an equivalent form) without contradicting it. / B) INCORRECT
  -- it states a different answer, or hedges between several answers
  including a wrong one. / C) NOT\_ATTEMPTED -- it does not give an answer
  (e.g.\ refuses or says it does not know). / Small differences in spelling,
  formatting or extra correct detail are fine. / Reply with a single letter:
  A, B or C.''
\end{itemize}

\subsection{Label Rules}
The rules of \cref{app:impl} apply, with these details. The judge is called
only when exact and alias matching both miss, with at most 5 completion tokens;
a reply that contains no A, B or C counts as not attempted, and therefore as an
error. Judge replies are cached by a hash of the model, question, gold answers
and prediction, so that a repeated run never re-grades an answer. The second
annotator of \cref{sec:data} relabelled a seeded sample of 200
question-answering items per target.

\section{Full Per-Task Results}
\label{app:full}

This appendix gives every cell behind \cref{fig:delta,fig:rq7} and
\cref{tab:raw,tab:nested}: for each target, task and drafter, the single-score
AUROC of two \textsc{core} aggregates, $\bar g$ and $\mathrm{frac}(a{<}\tau)$,
and the gain of three nested extensions of the
target-only detector, each with its 95\% interval. \Cref{tab:full-qwen3-8b,tab:full-llama,tab:full-qwen35,tab:full-qwen32}
cover the four targets in turn, and \cref{tab:gnll-base} gives the gain over
the weaker G-NLL-only base.

Two patterns hold across the four tables. First, on question answering and
mathematics the intervals of +\textsc{core} sit close to zero for every
drafter family, while the draft-only features add more often, for instance on
NQ-Open for Qwen3-8B. Second, the tool-call gains from \textsc{core} that remain
significant under the type-lenient label all come from the independent Qwen3
drafters on Qwen3-8B and Qwen3-32B, while the Llama-3.1-8B gains on the strict
label shrink on the type-lenient one, as \cref{sec:rq3,sec:rq7} describe.

\begin{table}[htbp]
  \centering\small
  \setlength{\tabcolsep}{4pt}
  \caption{$\Delta$AUROC from adding acceptance (\textsc{core}) to G-NLL alone;
  interval above zero in bold}
  \label{tab:gnll-base}
  \begin{tabular}{@{}llrrrrrrr@{}}
\toprule
Target & Drafter & TriviaQA & NQ & SimpQA & GSM8K & MATH & BFCL & BFCL-tl \\
\midrule
Qwen3-8B & Qwen3-0.6B & +0.000 & +0.004 & $-$0.022 & +0.011 & +0.019 & \textbf{+0.020} & \textbf{+0.019} \\
 & Qwen3-1.7B & +0.001 & +0.003 & $-$0.009 & $-$0.000 & \textbf{+0.020} & \textbf{+0.020} & \textbf{+0.020} \\
 & EAGLE-3 (AngelSlim) & +0.000 & +0.001 & $-$0.018 & $-$0.001 & +0.007 & $-$0.001 & $-$0.001 \\
 & EAGLE-3 (RedHatAI) & $-$0.001 & $-$0.001 & $-$0.022 & $-$0.004 & \textbf{+0.028} & +0.000 & +0.000 \\
 & $n$-gram & $-$0.000 & $-$0.001 & $-$0.010 & $-$0.002 & +0.009 & $-$0.001 & $-$0.001 \\
 & Llama-3.2-1B$^\times$ & \textbf{+0.005} & \textbf{+0.025} & $-$0.020 & $-$0.001 & \textbf{+0.031} & +0.003 & +0.003 \\
\addlinespace[2pt]
Llama-3.1-8B & Llama-3.2-1B & \textbf{+0.007} & \textbf{+0.027} & $-$0.009 & +0.010 & +0.008 & \textbf{+0.018} & \textbf{+0.008} \\
 & EAGLE-3 (yuhuili) & +0.006 & \textbf{+0.014} & $-$0.007 & $-$0.001 & +0.002 & \textbf{+0.013} & +0.001 \\
 & $n$-gram & +0.000 & $-$0.000 & $-$0.006 & $-$0.000 & +0.006 & +0.002 & $-$0.000 \\
 & Qwen3-0.6B$^\times$ & \textbf{+0.006} & \textbf{+0.019} & +0.014 & +0.002 & +0.006 & \textbf{+0.043} & \textbf{+0.014} \\
 & Qwen3-1.7B$^\times$ & \textbf{+0.010} & \textbf{+0.020} & +0.000 & $-$0.001 & +0.006 & \textbf{+0.041} & \textbf{+0.012} \\
\addlinespace[2pt]
Qwen3.5-9B & Qwen3.5-0.8B & $-$0.000 & +0.004 & $-$0.006 & $-$0.004 & \textbf{+0.072} & +0.001 & +0.001 \\
 & native MTP & $-$0.000 & $-$0.004 & $-$0.002 & $-$0.004 & \textbf{+0.051} & +0.000 & $-$0.001 \\
 & $n$-gram & $-$0.001 & +0.004 & $-$0.004 & $-$0.003 & \textbf{+0.025} & +0.002 & +0.002 \\
 & Llama-3.2-1B$^\times$ & +0.000 & +0.008 & $-$0.011 & +0.003 & \textbf{+0.063} & $-$0.001 & $-$0.001 \\
\addlinespace[2pt]
Qwen3-32B & Qwen3-0.6B & +0.004 & +0.001 & +0.001 & $-$0.003 & \textbf{+0.023} & \textbf{+0.016} & \textbf{+0.016} \\
 & Qwen3-1.7B & \textbf{+0.007} & +0.001 & $-$0.025 & $-$0.026 & \textbf{+0.019} & \textbf{+0.017} & \textbf{+0.017} \\
 & EAGLE-3 (AngelSlim) & +0.007 & +0.002 & $-$0.018 & $-$0.009 & +0.009 & +0.004 & \textbf{+0.007} \\
 & EAGLE-3 (RedHatAI) & \textbf{+0.008} & +0.001 & $-$0.010 & $-$0.022 & \textbf{+0.018} & $-$0.000 & +0.001 \\
 & $n$-gram & +0.004 & +0.001 & $-$0.016 & $-$0.007 & +0.010 & $-$0.000 & $-$0.000 \\
 & Llama-3.2-1B$^\times$ & \textbf{+0.010} & +0.007 & $-$0.024 & $-$0.004 & \textbf{+0.031} & +0.003 & +0.004 \\
\bottomrule
\end{tabular}
\\[2pt]
  {\footnotesize BFCL-tl: BFCL under the type-lenient label. $^\times$Cross-family drafter.}
\end{table}

\begin{table}[htbp]
  \centering\footnotesize
  \setlength{\tabcolsep}{3pt}
  \caption{Qwen3-8B, every task and drafter. Single-score AUROC of mean greedy
  agreement $\bar g$ and of the share of tokens with $a_t{<}\tau$, and
  $\Delta$AUROC over the target-only LR from adding \textsc{core}, all 12
  acceptance aggregates, or the draft-only features; 95\% bootstrap intervals in
  brackets, $\Delta$ with interval above zero in bold}
  \label{tab:full-qwen3-8b}
  \begin{tabular}{@{}lccccc@{}}
\toprule
& \multicolumn{2}{c}{single-score AUROC} & \multicolumn{3}{c}{$\Delta$AUROC over target-only LR} \\
\cmidrule(lr){2-3}\cmidrule(l){4-6}
Task / drafter & $\bar g$ & $\mathrm{frac}(a{<}\tau)$ & +\textsc{core} & +all 12 & +draft-only \\
\midrule
\multicolumn{6}{@{}l}{\textit{TriviaQA} ($n{=}1{,}910${,} 824 errors). Target-only LR 0.864 \ci{0.847{,} 0.881}; G-NLL 0.846 \ci{0.828{,} 0.864}}\\
\quad Qwen3-0.6B & 0.572 \ci{0.544, 0.595} & 0.580 \ci{0.552, 0.604} & $-$0.000 \ci{$-$0.002, +0.002} & +0.000 \ci{$-$0.004, +0.004} & \textbf{+0.004} \ci{+0.000, +0.008} \\
\quad Qwen3-1.7B & 0.651 \ci{0.627, 0.675} & 0.662 \ci{0.637, 0.686} & $-$0.001 \ci{$-$0.002, +0.000} & $-$0.002 \ci{$-$0.005, +0.002} & $-$0.002 \ci{$-$0.002, $-$0.001} \\
\quad EAGLE-3 (AngelSlim) & 0.530 \ci{0.508, 0.554} & 0.528 \ci{0.509, 0.548} & $-$0.000 \ci{$-$0.002, +0.001} & $-$0.003 \ci{$-$0.006, $-$0.000} & +0.000 \ci{$-$0.002, +0.003} \\
\quad EAGLE-3 (RedHatAI) & 0.531 \ci{0.507, 0.553} & 0.525 \ci{0.503, 0.546} & +0.000 \ci{$-$0.002, +0.002} & $-$0.003 \ci{$-$0.007, +0.000} & +0.001 \ci{$-$0.001, +0.003} \\
\quad $n$-gram & 0.454 \ci{0.325, 0.581} & 0.454 \ci{0.325, 0.581} & $-$0.000 \ci{$-$0.001, +0.001} & $-$0.001 \ci{$-$0.004, +0.002} & -- \\
\quad Llama-3.2-1B$^\times$ & 0.669 \ci{0.645, 0.693} & 0.670 \ci{0.646, 0.694} & +0.001 \ci{$-$0.002, +0.004} & $-$0.002 \ci{$-$0.006, +0.002} & \textbf{+0.004} \ci{+0.000, +0.008} \\
\addlinespace[2pt]
\multicolumn{6}{@{}l}{\textit{NQ-Open} ($n{=}2{,}000${,} 1{,}421 errors). Target-only LR 0.741 \ci{0.717{,} 0.764}; G-NLL 0.716 \ci{0.693{,} 0.741}}\\
\quad Qwen3-0.6B & 0.560 \ci{0.533, 0.587} & 0.562 \ci{0.532, 0.587} & +0.004 \ci{$-$0.001, +0.010} & \textbf{+0.017} \ci{+0.007, +0.029} & \textbf{+0.016} \ci{+0.009, +0.025} \\
\quad Qwen3-1.7B & 0.623 \ci{0.595, 0.650} & 0.612 \ci{0.582, 0.638} & +0.003 \ci{$-$0.003, +0.009} & $-$0.000 \ci{$-$0.007, +0.008} & $-$0.001 \ci{$-$0.005, +0.002} \\
\quad EAGLE-3 (AngelSlim) & 0.514 \ci{0.489, 0.540} & 0.498 \ci{0.474, 0.522} & +0.000 \ci{$-$0.004, +0.005} & \textbf{+0.016} \ci{+0.006, +0.027} & \textbf{+0.026} \ci{+0.016, +0.037} \\
\quad EAGLE-3 (RedHatAI) & 0.518 \ci{0.492, 0.546} & 0.485 \ci{0.459, 0.510} & \textbf{+0.006} \ci{+0.000, +0.013} & \textbf{+0.029} \ci{+0.017, +0.041} & \textbf{+0.030} \ci{+0.019, +0.042} \\
\quad $n$-gram & 0.458 \ci{0.395, 0.525} & 0.463 \ci{0.399, 0.530} & +0.001 \ci{$-$0.003, +0.005} & $-$0.003 \ci{$-$0.010, +0.002} & -- \\
\quad Llama-3.2-1B$^\times$ & 0.631 \ci{0.605, 0.660} & 0.637 \ci{0.611, 0.664} & \textbf{+0.016} \ci{+0.006, +0.026} & \textbf{+0.022} \ci{+0.009, +0.033} & \textbf{+0.025} \ci{+0.014, +0.036} \\
\addlinespace[2pt]
\multicolumn{6}{@{}l}{\textit{SimpleQA-V} ($n{=}1{,}000${,} 957 errors). Target-only LR 0.758 \ci{0.675{,} 0.842}; G-NLL 0.771 \ci{0.704{,} 0.836}}\\
\quad Qwen3-0.6B & 0.552 \ci{0.451, 0.639} & 0.483 \ci{0.386, 0.574} & $-$0.020 \ci{$-$0.053, +0.010} & $-$0.038 \ci{$-$0.089, +0.015} & +0.006 \ci{$-$0.028, +0.044} \\
\quad Qwen3-1.7B & 0.608 \ci{0.511, 0.697} & 0.532 \ci{0.445, 0.615} & +0.001 \ci{$-$0.035, +0.034} & $-$0.022 \ci{$-$0.062, +0.015} & +0.001 \ci{$-$0.036, +0.035} \\
\quad EAGLE-3 (AngelSlim) & 0.511 \ci{0.426, 0.593} & 0.461 \ci{0.389, 0.526} & $-$0.024 \ci{$-$0.049, +0.001} & $-$0.001 \ci{$-$0.056, +0.051} & $-$0.009 \ci{$-$0.035, +0.021} \\
\quad EAGLE-3 (RedHatAI) & 0.459 \ci{0.372, 0.552} & 0.397 \ci{0.321, 0.480} & $-$0.013 \ci{$-$0.034, +0.006} & $-$0.029 \ci{$-$0.082, +0.028} & $-$0.003 \ci{$-$0.033, +0.025} \\
\quad $n$-gram & 0.479 \ci{0.257, 0.725} & 0.483 \ci{0.257, 0.737} & $-$0.027 \ci{$-$0.052, $-$0.003} & $-$0.029 \ci{$-$0.056, $-$0.004} & -- \\
\quad Llama-3.2-1B$^\times$ & 0.537 \ci{0.439, 0.630} & 0.502 \ci{0.408, 0.590} & $-$0.019 \ci{$-$0.040, +0.001} & $-$0.046 \ci{$-$0.077, $-$0.015} & $-$0.001 \ci{$-$0.030, +0.030} \\
\addlinespace[2pt]
\multicolumn{6}{@{}l}{\textit{GSM8K} ($n{=}1{,}319${,} 89 errors). Target-only LR 0.820 \ci{0.778{,} 0.857}; G-NLL 0.831 \ci{0.790{,} 0.867}}\\
\quad Qwen3-0.6B & 0.743 \ci{0.698, 0.791} & 0.730 \ci{0.683, 0.780} & +0.016 \ci{$-$0.001, +0.036} & +0.005 \ci{$-$0.015, +0.027} & \textbf{+0.017} \ci{+0.002, +0.034} \\
\quad Qwen3-1.7B & 0.712 \ci{0.659, 0.766} & 0.672 \ci{0.618, 0.730} & +0.000 \ci{$-$0.015, +0.017} & +0.002 \ci{$-$0.018, +0.024} & +0.015 \ci{$-$0.001, +0.032} \\
\quad EAGLE-3 (AngelSlim) & 0.614 \ci{0.557, 0.672} & 0.616 \ci{0.558, 0.673} & $-$0.001 \ci{$-$0.007, +0.006} & $-$0.002 \ci{$-$0.016, +0.012} & $-$0.003 \ci{$-$0.011, +0.005} \\
\quad EAGLE-3 (RedHatAI) & 0.553 \ci{0.491, 0.616} & 0.506 \ci{0.443, 0.572} & +0.001 \ci{$-$0.009, +0.011} & $-$0.004 \ci{$-$0.020, +0.012} & $-$0.000 \ci{$-$0.011, +0.010} \\
\quad $n$-gram & 0.444 \ci{0.382, 0.513} & 0.452 \ci{0.390, 0.520} & +0.002 \ci{$-$0.008, +0.011} & $-$0.008 \ci{$-$0.020, +0.005} & -- \\
\quad Llama-3.2-1B$^\times$ & 0.620 \ci{0.565, 0.678} & 0.614 \ci{0.560, 0.671} & +0.000 \ci{$-$0.007, +0.009} & $-$0.003 \ci{$-$0.016, +0.012} & +0.008 \ci{$-$0.003, +0.019} \\
\addlinespace[2pt]
\multicolumn{6}{@{}l}{\textit{MATH-500} ($n{=}500${,} 134 errors). Target-only LR 0.930 \ci{0.902{,} 0.956}; G-NLL 0.902 \ci{0.871{,} 0.930}}\\
\quad Qwen3-0.6B & 0.597 \ci{0.539, 0.649} & 0.468 \ci{0.410, 0.526} & $-$0.004 \ci{$-$0.009, +0.001} & $-$0.011 \ci{$-$0.019, $-$0.003} & +0.000 \ci{$-$0.003, +0.004} \\
\quad Qwen3-1.7B & 0.617 \ci{0.559, 0.670} & 0.447 \ci{0.391, 0.503} & +0.004 \ci{$-$0.004, +0.013} & +0.002 \ci{$-$0.008, +0.013} & +0.006 \ci{$-$0.001, +0.015} \\
\quad EAGLE-3 (AngelSlim) & 0.560 \ci{0.504, 0.614} & 0.565 \ci{0.508, 0.619} & $-$0.003 \ci{$-$0.006, $-$0.000} & $-$0.006 \ci{$-$0.014, +0.001} & $-$0.000 \ci{$-$0.004, +0.003} \\
\quad EAGLE-3 (RedHatAI) & 0.448 \ci{0.390, 0.500} & 0.430 \ci{0.372, 0.486} & +0.000 \ci{$-$0.008, +0.007} & $-$0.001 \ci{$-$0.011, +0.009} & +0.002 \ci{$-$0.005, +0.008} \\
\quad $n$-gram & 0.335 \ci{0.285, 0.390} & 0.362 \ci{0.310, 0.416} & $-$0.000 \ci{$-$0.002, +0.002} & $-$0.001 \ci{$-$0.009, +0.008} & -- \\
\quad Llama-3.2-1B$^\times$ & 0.461 \ci{0.403, 0.514} & 0.416 \ci{0.359, 0.471} & $-$0.000 \ci{$-$0.007, +0.007} & +0.001 \ci{$-$0.008, +0.011} & +0.003 \ci{$-$0.003, +0.009} \\
\addlinespace[2pt]
\multicolumn{6}{@{}l}{\textit{BFCL} ($n{=}2{,}311${,} 363 errors). Target-only LR 0.831 \ci{0.806{,} 0.854}; G-NLL 0.830 \ci{0.807{,} 0.852}}\\
\quad Qwen3-0.6B & 0.780 \ci{0.755, 0.806} & 0.779 \ci{0.754, 0.805} & \textbf{+0.017} \ci{+0.007, +0.028} & \textbf{+0.024} \ci{+0.013, +0.037} & \textbf{+0.027} \ci{+0.016, +0.039} \\
\quad Qwen3-1.7B & 0.790 \ci{0.764, 0.816} & 0.790 \ci{0.764, 0.818} & \textbf{+0.019} \ci{+0.008, +0.029} & \textbf{+0.031} \ci{+0.018, +0.045} & \textbf{+0.028} \ci{+0.016, +0.040} \\
\quad EAGLE-3 (AngelSlim) & 0.528 \ci{0.496, 0.559} & 0.524 \ci{0.491, 0.555} & $-$0.001 \ci{$-$0.001, $-$0.000} & +0.001 \ci{$-$0.004, +0.007} & +0.001 \ci{$-$0.003, +0.005} \\
\quad EAGLE-3 (RedHatAI) & 0.532 \ci{0.500, 0.563} & 0.527 \ci{0.495, 0.560} & $-$0.000 \ci{$-$0.004, +0.003} & +0.001 \ci{$-$0.005, +0.008} & +0.001 \ci{$-$0.004, +0.004} \\
\quad $n$-gram & 0.547 \ci{0.513, 0.577} & 0.549 \ci{0.515, 0.579} & $-$0.001 \ci{$-$0.002, +0.001} & +0.003 \ci{$-$0.002, +0.010} & -- \\
\quad Llama-3.2-1B$^\times$ & 0.588 \ci{0.557, 0.619} & 0.602 \ci{0.570, 0.634} & +0.005 \ci{$-$0.000, +0.011} & +0.007 \ci{$-$0.000, +0.015} & \textbf{+0.026} \ci{+0.015, +0.038} \\
\addlinespace[2pt]
\multicolumn{6}{@{}l}{\textit{BFCL (type-lenient)} ($n{=}2{,}311${,} 354 errors). Target-only LR 0.837 \ci{0.812{,} 0.860}; G-NLL 0.834 \ci{0.811{,} 0.857}}\\
\quad Qwen3-0.6B & 0.786 \ci{0.761, 0.813} & 0.785 \ci{0.760, 0.811} & \textbf{+0.016} \ci{+0.006, +0.027} & \textbf{+0.023} \ci{+0.011, +0.035} & \textbf{+0.027} \ci{+0.016, +0.039} \\
\quad Qwen3-1.7B & 0.795 \ci{0.769, 0.821} & 0.795 \ci{0.770, 0.822} & \textbf{+0.017} \ci{+0.007, +0.028} & \textbf{+0.028} \ci{+0.015, +0.041} & \textbf{+0.026} \ci{+0.014, +0.039} \\
\quad EAGLE-3 (AngelSlim) & 0.530 \ci{0.498, 0.560} & 0.522 \ci{0.489, 0.555} & $-$0.000 \ci{$-$0.001, +0.000} & +0.001 \ci{$-$0.004, +0.006} & +0.001 \ci{$-$0.003, +0.004} \\
\quad EAGLE-3 (RedHatAI) & 0.534 \ci{0.502, 0.566} & 0.528 \ci{0.495, 0.560} & +0.000 \ci{$-$0.003, +0.004} & +0.001 \ci{$-$0.005, +0.007} & +0.001 \ci{$-$0.002, +0.005} \\
\quad $n$-gram & 0.551 \ci{0.516, 0.581} & 0.552 \ci{0.518, 0.582} & $-$0.001 \ci{$-$0.002, +0.001} & +0.004 \ci{$-$0.002, +0.010} & -- \\
\quad Llama-3.2-1B$^\times$ & 0.591 \ci{0.559, 0.623} & 0.605 \ci{0.574, 0.637} & +0.004 \ci{$-$0.001, +0.010} & +0.006 \ci{$-$0.001, +0.013} & \textbf{+0.026} \ci{+0.015, +0.039} \\
\bottomrule
\end{tabular}
\\[2pt]
  {\footnotesize $^\times$Cross-family drafter. Single scores are oriented so
  that lower acceptance means higher risk; for $n$-gram the proposal is a point
  mass, so the two aggregates coincide, and there are no draft-only features.}
\end{table}

\begin{table}[htbp]
  \centering\footnotesize
  \setlength{\tabcolsep}{3pt}
  \caption{Llama-3.1-8B, every task and drafter (columns as in
  \cref{tab:full-qwen3-8b})}
  \label{tab:full-llama}
  \begin{tabular}{@{}lccccc@{}}
\toprule
& \multicolumn{2}{c}{single-score AUROC} & \multicolumn{3}{c}{$\Delta$AUROC over target-only LR} \\
\cmidrule(lr){2-3}\cmidrule(l){4-6}
Task / drafter & $\bar g$ & $\mathrm{frac}(a{<}\tau)$ & +\textsc{core} & +all 12 & +draft-only \\
\midrule
\multicolumn{6}{@{}l}{\textit{TriviaQA} ($n{=}1{,}910${,} 514 errors). Target-only LR 0.859 \ci{0.840{,} 0.878}; G-NLL 0.828 \ci{0.807{,} 0.849}}\\
\quad Llama-3.2-1B & 0.628 \ci{0.602, 0.656} & 0.615 \ci{0.588, 0.644} & $-$0.001 \ci{$-$0.003, $-$0.000} & $-$0.001 \ci{$-$0.005, +0.002} & +0.001 \ci{$-$0.001, +0.003} \\
\quad EAGLE-3 (yuhuili) & 0.594 \ci{0.566, 0.620} & 0.593 \ci{0.566, 0.618} & $-$0.001 \ci{$-$0.002, $-$0.000} & $-$0.001 \ci{$-$0.005, +0.002} & $-$0.001 \ci{$-$0.003, +0.001} \\
\quad $n$-gram & 0.483 \ci{0.471, 0.494} & 0.484 \ci{0.472, 0.495} & $-$0.001 \ci{$-$0.004, +0.001} & $-$0.001 \ci{$-$0.004, +0.003} & -- \\
\quad Qwen3-0.6B$^\times$ & 0.613 \ci{0.585, 0.640} & 0.554 \ci{0.526, 0.585} & $-$0.001 \ci{$-$0.003, +0.001} & $-$0.002 \ci{$-$0.006, +0.001} & $-$0.001 \ci{$-$0.004, +0.002} \\
\quad Qwen3-1.7B$^\times$ & 0.658 \ci{0.630, 0.685} & 0.605 \ci{0.575, 0.633} & \textbf{+0.004} \ci{+0.000, +0.008} & +0.001 \ci{$-$0.004, +0.006} & $-$0.001 \ci{$-$0.005, +0.002} \\
\addlinespace[2pt]
\multicolumn{6}{@{}l}{\textit{NQ-Open} ($n{=}2{,}000${,} 1{,}201 errors). Target-only LR 0.780 \ci{0.759{,} 0.802}; G-NLL 0.706 \ci{0.680{,} 0.729}}\\
\quad Llama-3.2-1B & 0.633 \ci{0.608, 0.658} & 0.611 \ci{0.587, 0.636} & $-$0.000 \ci{$-$0.003, +0.003} & +0.000 \ci{$-$0.005, +0.005} & +0.002 \ci{$-$0.002, +0.006} \\
\quad EAGLE-3 (yuhuili) & 0.517 \ci{0.493, 0.540} & 0.504 \ci{0.481, 0.528} & +0.002 \ci{$-$0.002, +0.005} & \textbf{+0.008} \ci{+0.001, +0.016} & \textbf{+0.006} \ci{+0.001, +0.012} \\
\quad $n$-gram & 0.481 \ci{0.470, 0.492} & 0.482 \ci{0.471, 0.492} & +0.001 \ci{$-$0.001, +0.004} & +0.004 \ci{$-$0.001, +0.009} & -- \\
\quad Qwen3-0.6B$^\times$ & 0.568 \ci{0.543, 0.593} & 0.534 \ci{0.509, 0.556} & +0.005 \ci{$-$0.001, +0.011} & \textbf{+0.010} \ci{+0.002, +0.019} & +0.002 \ci{$-$0.001, +0.005} \\
\quad Qwen3-1.7B$^\times$ & 0.610 \ci{0.585, 0.635} & 0.589 \ci{0.564, 0.615} & $-$0.001 \ci{$-$0.004, +0.003} & $-$0.000 \ci{$-$0.006, +0.006} & $-$0.000 \ci{$-$0.002, +0.001} \\
\addlinespace[2pt]
\multicolumn{6}{@{}l}{\textit{SimpleQA-V} ($n{=}1{,}000${,} 943 errors). Target-only LR 0.795 \ci{0.741{,} 0.845}; G-NLL 0.804 \ci{0.752{,} 0.854}}\\
\quad Llama-3.2-1B & 0.424 \ci{0.351, 0.499} & 0.421 \ci{0.347, 0.499} & $-$0.007 \ci{$-$0.021, +0.007} & $-$0.036 \ci{$-$0.059, $-$0.014} & $-$0.011 \ci{$-$0.022, $-$0.000} \\
\quad EAGLE-3 (yuhuili) & 0.409 \ci{0.336, 0.481} & 0.379 \ci{0.316, 0.448} & $-$0.004 \ci{$-$0.025, +0.020} & $-$0.037 \ci{$-$0.066, $-$0.009} & $-$0.004 \ci{$-$0.017, +0.009} \\
\quad $n$-gram & 0.397 \ci{0.376, 0.423} & 0.397 \ci{0.376, 0.423} & $-$0.009 \ci{$-$0.037, +0.013} & $-$0.018 \ci{$-$0.050, +0.007} & -- \\
\quad Qwen3-0.6B$^\times$ & 0.496 \ci{0.418, 0.571} & 0.453 \ci{0.386, 0.521} & +0.012 \ci{$-$0.010, +0.034} & $-$0.001 \ci{$-$0.036, +0.037} & $-$0.011 \ci{$-$0.019, $-$0.003} \\
\quad Qwen3-1.7B$^\times$ & 0.530 \ci{0.447, 0.616} & 0.474 \ci{0.402, 0.555} & $-$0.007 \ci{$-$0.039, +0.025} & $-$0.006 \ci{$-$0.047, +0.035} & $-$0.002 \ci{$-$0.021, +0.017} \\
\addlinespace[2pt]
\multicolumn{6}{@{}l}{\textit{GSM8K} ($n{=}1{,}319${,} 184 errors). Target-only LR 0.832 \ci{0.799{,} 0.865}; G-NLL 0.809 \ci{0.776{,} 0.843}}\\
\quad Llama-3.2-1B & 0.691 \ci{0.649, 0.732} & 0.707 \ci{0.665, 0.750} & +0.001 \ci{$-$0.006, +0.009} & $-$0.002 \ci{$-$0.011, +0.007} & \textbf{+0.010} \ci{+0.001, +0.021} \\
\quad EAGLE-3 (yuhuili) & 0.595 \ci{0.552, 0.642} & 0.570 \ci{0.523, 0.616} & $-$0.001 \ci{$-$0.008, +0.005} & $-$0.006 \ci{$-$0.017, +0.004} & $-$0.003 \ci{$-$0.009, +0.003} \\
\quad $n$-gram & 0.421 \ci{0.372, 0.466} & 0.434 \ci{0.386, 0.479} & $-$0.002 \ci{$-$0.004, $-$0.001} & $-$0.004 \ci{$-$0.012, +0.003} & -- \\
\quad Qwen3-0.6B$^\times$ & 0.609 \ci{0.564, 0.651} & 0.585 \ci{0.542, 0.626} & +0.001 \ci{$-$0.006, +0.008} & $-$0.006 \ci{$-$0.016, +0.004} & $-$0.002 \ci{$-$0.010, +0.006} \\
\quad Qwen3-1.7B$^\times$ & 0.597 \ci{0.550, 0.640} & 0.577 \ci{0.532, 0.621} & +0.001 \ci{$-$0.006, +0.008} & $-$0.007 \ci{$-$0.016, +0.002} & $-$0.004 \ci{$-$0.013, +0.005} \\
\addlinespace[2pt]
\multicolumn{6}{@{}l}{\textit{MATH-500} ($n{=}500${,} 252 errors). Target-only LR 0.878 \ci{0.844{,} 0.906}; G-NLL 0.867 \ci{0.834{,} 0.897}}\\
\quad Llama-3.2-1B & 0.541 \ci{0.491, 0.590} & 0.605 \ci{0.557, 0.653} & $-$0.003 \ci{$-$0.009, +0.002} & +0.005 \ci{$-$0.007, +0.019} & +0.003 \ci{$-$0.008, +0.012} \\
\quad EAGLE-3 (yuhuili) & 0.495 \ci{0.447, 0.544} & 0.509 \ci{0.461, 0.559} & $-$0.001 \ci{$-$0.005, +0.003} & $-$0.005 \ci{$-$0.014, +0.004} & $-$0.002 \ci{$-$0.005, +0.001} \\
\quad $n$-gram & 0.297 \ci{0.255, 0.342} & 0.307 \ci{0.264, 0.353} & $-$0.002 \ci{$-$0.005, +0.001} & +0.003 \ci{$-$0.008, +0.012} & -- \\
\quad Qwen3-0.6B$^\times$ & 0.406 \ci{0.357, 0.454} & 0.395 \ci{0.347, 0.444} & $-$0.003 \ci{$-$0.008, +0.002} & +0.005 \ci{$-$0.005, +0.017} & $-$0.002 \ci{$-$0.005, +0.002} \\
\quad Qwen3-1.7B$^\times$ & 0.409 \ci{0.362, 0.457} & 0.391 \ci{0.345, 0.439} & +0.000 \ci{$-$0.005, +0.006} & +0.010 \ci{$-$0.001, +0.022} & $-$0.002 \ci{$-$0.006, +0.002} \\
\addlinespace[2pt]
\multicolumn{6}{@{}l}{\textit{BFCL} ($n{=}2{,}311${,} 1{,}261 errors). Target-only LR 0.727 \ci{0.706{,} 0.747}; G-NLL 0.679 \ci{0.656{,} 0.700}}\\
\quad Llama-3.2-1B & 0.466 \ci{0.444, 0.490} & 0.463 \ci{0.441, 0.486} & \textbf{+0.016} \ci{+0.007, +0.026} & \textbf{+0.039} \ci{+0.025, +0.052} & \textbf{+0.053} \ci{+0.039, +0.069} \\
\quad EAGLE-3 (yuhuili) & 0.559 \ci{0.535, 0.582} & 0.542 \ci{0.518, 0.566} & \textbf{+0.014} \ci{+0.006, +0.023} & \textbf{+0.020} \ci{+0.010, +0.030} & \textbf{+0.024} \ci{+0.013, +0.034} \\
\quad $n$-gram & 0.485 \ci{0.462, 0.508} & 0.486 \ci{0.463, 0.509} & $-$0.001 \ci{$-$0.002, $-$0.000} & $-$0.003 \ci{$-$0.007, +0.000} & -- \\
\quad Qwen3-0.6B$^\times$ & 0.637 \ci{0.615, 0.660} & 0.639 \ci{0.617, 0.662} & \textbf{+0.048} \ci{+0.035, +0.063} & \textbf{+0.071} \ci{+0.055, +0.088} & \textbf{+0.041} \ci{+0.028, +0.054} \\
\quad Qwen3-1.7B$^\times$ & 0.633 \ci{0.611, 0.656} & 0.633 \ci{0.611, 0.656} & \textbf{+0.049} \ci{+0.035, +0.064} & \textbf{+0.080} \ci{+0.063, +0.096} & \textbf{+0.090} \ci{+0.072, +0.106} \\
\addlinespace[2pt]
\multicolumn{6}{@{}l}{\textit{BFCL (type-lenient)} ($n{=}2{,}311${,} 489 errors). Target-only LR 0.799 \ci{0.777{,} 0.822}; G-NLL 0.756 \ci{0.731{,} 0.779}}\\
\quad Llama-3.2-1B & 0.655 \ci{0.629, 0.680} & 0.654 \ci{0.628, 0.678} & +0.001 \ci{$-$0.002, +0.004} & +0.001 \ci{$-$0.005, +0.006} & +0.004 \ci{$-$0.002, +0.009} \\
\quad EAGLE-3 (yuhuili) & 0.527 \ci{0.500, 0.555} & 0.526 \ci{0.499, 0.555} & +0.001 \ci{$-$0.003, +0.004} & \textbf{+0.008} \ci{+0.000, +0.016} & +0.002 \ci{$-$0.002, +0.006} \\
\quad $n$-gram & 0.474 \ci{0.444, 0.500} & 0.476 \ci{0.446, 0.502} & +0.002 \ci{$-$0.002, +0.007} & \textbf{+0.011} \ci{+0.003, +0.020} & -- \\
\quad Qwen3-0.6B$^\times$ & 0.622 \ci{0.590, 0.649} & 0.621 \ci{0.590, 0.648} & +0.005 \ci{$-$0.000, +0.011} & +0.006 \ci{$-$0.001, +0.014} & \textbf{+0.012} \ci{+0.003, +0.020} \\
\quad Qwen3-1.7B$^\times$ & 0.602 \ci{0.570, 0.630} & 0.609 \ci{0.577, 0.635} & +0.005 \ci{$-$0.001, +0.011} & +0.007 \ci{$-$0.000, +0.015} & +0.003 \ci{$-$0.002, +0.009} \\
\bottomrule
\end{tabular}

\end{table}

\begin{table}[htbp]
  \centering\footnotesize
  \setlength{\tabcolsep}{3pt}
  \caption{Qwen3.5-9B, every task and drafter (columns as in
  \cref{tab:full-qwen3-8b})}
  \label{tab:full-qwen35}
  \begin{tabular}{@{}lccccc@{}}
\toprule
& \multicolumn{2}{c}{single-score AUROC} & \multicolumn{3}{c}{$\Delta$AUROC over target-only LR} \\
\cmidrule(lr){2-3}\cmidrule(l){4-6}
Task / drafter & $\bar g$ & $\mathrm{frac}(a{<}\tau)$ & +\textsc{core} & +all 12 & +draft-only \\
\midrule
\multicolumn{6}{@{}l}{\textit{TriviaQA} ($n{=}1{,}910${,} 718 errors). Target-only LR 0.905 \ci{0.891{,} 0.918}; G-NLL 0.900 \ci{0.885{,} 0.913}}\\
\quad Qwen3.5-0.8B & 0.567 \ci{0.541, 0.592} & 0.567 \ci{0.540, 0.591} & +0.000 \ci{$-$0.001, +0.002} & +0.001 \ci{$-$0.002, +0.005} & +0.002 \ci{$-$0.000, +0.004} \\
\quad native MTP & 0.732 \ci{0.708, 0.754} & 0.674 \ci{0.650, 0.695} & $-$0.000 \ci{$-$0.002, +0.001} & $-$0.001 \ci{$-$0.003, +0.001} & $-$0.000 \ci{$-$0.002, +0.001} \\
\quad $n$-gram & 0.496 \ci{0.291, 0.698} & 0.504 \ci{0.303, 0.702} & $-$0.001 \ci{$-$0.002, +0.001} & $-$0.002 \ci{$-$0.004, +0.000} & -- \\
\quad Llama-3.2-1B$^\times$ & 0.662 \ci{0.639, 0.684} & 0.621 \ci{0.597, 0.646} & $-$0.000 \ci{$-$0.002, +0.001} & $-$0.000 \ci{$-$0.003, +0.003} & +0.001 \ci{$-$0.001, +0.003} \\
\addlinespace[2pt]
\multicolumn{6}{@{}l}{\textit{NQ-Open} ($n{=}2{,}000${,} 1{,}377 errors). Target-only LR 0.806 \ci{0.787{,} 0.827}; G-NLL 0.780 \ci{0.757{,} 0.803}}\\
\quad Qwen3.5-0.8B & 0.578 \ci{0.553, 0.603} & 0.530 \ci{0.504, 0.555} & +0.002 \ci{$-$0.001, +0.005} & \textbf{+0.007} \ci{+0.001, +0.012} & \textbf{+0.008} \ci{+0.004, +0.013} \\
\quad native MTP & 0.665 \ci{0.642, 0.689} & 0.603 \ci{0.579, 0.625} & $-$0.002 \ci{$-$0.004, $-$0.001} & $-$0.001 \ci{$-$0.005, +0.003} & $-$0.001 \ci{$-$0.003, +0.001} \\
\quad $n$-gram & 0.480 \ci{0.401, 0.562} & 0.478 \ci{0.401, 0.559} & +0.000 \ci{$-$0.002, +0.003} & +0.001 \ci{$-$0.003, +0.005} & -- \\
\quad Llama-3.2-1B$^\times$ & 0.654 \ci{0.624, 0.680} & 0.597 \ci{0.571, 0.624} & +0.001 \ci{$-$0.003, +0.004} & +0.002 \ci{$-$0.003, +0.007} & +0.003 \ci{$-$0.001, +0.007} \\
\addlinespace[2pt]
\multicolumn{6}{@{}l}{\textit{SimpleQA-V} ($n{=}1{,}000${,} 923 errors). Target-only LR 0.770 \ci{0.725{,} 0.814}; G-NLL 0.775 \ci{0.731{,} 0.817}}\\
\quad Qwen3.5-0.8B & 0.519 \ci{0.461, 0.582} & 0.440 \ci{0.384, 0.502} & $-$0.011 \ci{$-$0.019, $-$0.004} & $-$0.032 \ci{$-$0.058, $-$0.008} & $-$0.003 \ci{$-$0.016, +0.010} \\
\quad native MTP & 0.649 \ci{0.586, 0.704} & 0.541 \ci{0.489, 0.587} & $-$0.009 \ci{$-$0.030, +0.010} & $-$0.017 \ci{$-$0.047, +0.011} & $-$0.004 \ci{$-$0.012, +0.004} \\
\quad $n$-gram & 0.594 \ci{0.400, 0.774} & 0.600 \ci{0.400, 0.784} & $-$0.002 \ci{$-$0.028, +0.016} & $-$0.002 \ci{$-$0.026, +0.015} & -- \\
\quad Llama-3.2-1B$^\times$ & 0.514 \ci{0.445, 0.583} & 0.432 \ci{0.376, 0.493} & $-$0.013 \ci{$-$0.030, +0.001} & $-$0.013 \ci{$-$0.042, +0.017} & +0.009 \ci{$-$0.015, +0.035} \\
\addlinespace[2pt]
\multicolumn{6}{@{}l}{\textit{GSM8K} ($n{=}1{,}319${,} 78 errors). Target-only LR 0.882 \ci{0.832{,} 0.926}; G-NLL 0.889 \ci{0.842{,} 0.930}}\\
\quad Qwen3.5-0.8B & 0.835 \ci{0.780, 0.887} & 0.831 \ci{0.775, 0.881} & $-$0.001 \ci{$-$0.005, +0.003} & $-$0.002 \ci{$-$0.009, +0.004} & $-$0.004 \ci{$-$0.009, $-$0.000} \\
\quad native MTP & 0.851 \ci{0.803, 0.896} & 0.817 \ci{0.753, 0.869} & $-$0.005 \ci{$-$0.008, $-$0.003} & $-$0.002 \ci{$-$0.013, +0.009} & $-$0.000 \ci{$-$0.006, +0.004} \\
\quad $n$-gram & 0.582 \ci{0.518, 0.649} & 0.593 \ci{0.529, 0.660} & $-$0.000 \ci{$-$0.003, +0.002} & $-$0.003 \ci{$-$0.009, +0.004} & -- \\
\quad Llama-3.2-1B$^\times$ & 0.873 \ci{0.827, 0.915} & 0.868 \ci{0.821, 0.913} & +0.002 \ci{$-$0.007, +0.011} & $-$0.002 \ci{$-$0.016, +0.011} & +0.005 \ci{$-$0.007, +0.018} \\
\addlinespace[2pt]
\multicolumn{6}{@{}l}{\textit{MATH-500} ($n{=}500${,} 174 errors). Target-only LR 0.965 \ci{0.950{,} 0.980}; G-NLL 0.872 \ci{0.839{,} 0.902}}\\
\quad Qwen3.5-0.8B & 0.614 \ci{0.558, 0.669} & 0.610 \ci{0.555, 0.665} & +0.000 \ci{$-$0.005, +0.006} & $-$0.004 \ci{$-$0.012, +0.004} & $-$0.000 \ci{$-$0.007, +0.007} \\
\quad native MTP & 0.647 \ci{0.591, 0.697} & 0.626 \ci{0.571, 0.677} & $-$0.003 \ci{$-$0.010, +0.004} & $-$0.010 \ci{$-$0.018, $-$0.002} & $-$0.000 \ci{$-$0.005, +0.004} \\
\quad $n$-gram & 0.433 \ci{0.380, 0.489} & 0.439 \ci{0.387, 0.495} & $-$0.002 \ci{$-$0.007, +0.003} & $-$0.003 \ci{$-$0.010, +0.003} & -- \\
\quad Llama-3.2-1B$^\times$ & 0.600 \ci{0.541, 0.658} & 0.622 \ci{0.565, 0.677} & +0.004 \ci{$-$0.003, +0.010} & +0.001 \ci{$-$0.008, +0.010} & +0.004 \ci{$-$0.002, +0.010} \\
\addlinespace[2pt]
\multicolumn{6}{@{}l}{\textit{BFCL} ($n{=}2{,}311${,} 352 errors). Target-only LR 0.860 \ci{0.840{,} 0.881}; G-NLL 0.855 \ci{0.835{,} 0.875}}\\
\quad Qwen3.5-0.8B & 0.739 \ci{0.711, 0.768} & 0.705 \ci{0.674, 0.734} & $-$0.000 \ci{$-$0.003, +0.002} & $-$0.003 \ci{$-$0.008, +0.001} & $-$0.002 \ci{$-$0.004, $-$0.000} \\
\quad native MTP & 0.652 \ci{0.624, 0.678} & 0.584 \ci{0.563, 0.606} & $-$0.001 \ci{$-$0.002, +0.000} & $-$0.002 \ci{$-$0.006, +0.002} & $-$0.002 \ci{$-$0.003, $-$0.000} \\
\quad $n$-gram & 0.570 \ci{0.535, 0.600} & 0.570 \ci{0.536, 0.599} & +0.001 \ci{$-$0.002, +0.005} & $-$0.000 \ci{$-$0.004, +0.004} & -- \\
\quad Llama-3.2-1B$^\times$ & 0.539 \ci{0.509, 0.571} & 0.519 \ci{0.490, 0.550} & $-$0.002 \ci{$-$0.004, +0.000} & $-$0.000 \ci{$-$0.005, +0.004} & +0.002 \ci{$-$0.004, +0.007} \\
\addlinespace[2pt]
\multicolumn{6}{@{}l}{\textit{BFCL (type-lenient)} ($n{=}2{,}311${,} 340 errors). Target-only LR 0.866 \ci{0.846{,} 0.886}; G-NLL 0.862 \ci{0.843{,} 0.882}}\\
\quad Qwen3.5-0.8B & 0.738 \ci{0.710, 0.769} & 0.703 \ci{0.672, 0.734} & $-$0.001 \ci{$-$0.002, +0.001} & $-$0.001 \ci{$-$0.005, +0.003} & $-$0.002 \ci{$-$0.004, $-$0.001} \\
\quad native MTP & 0.654 \ci{0.628, 0.681} & 0.582 \ci{0.561, 0.605} & $-$0.001 \ci{$-$0.003, +0.000} & $-$0.003 \ci{$-$0.007, +0.001} & $-$0.001 \ci{$-$0.003, $-$0.001} \\
\quad $n$-gram & 0.576 \ci{0.541, 0.606} & 0.576 \ci{0.541, 0.607} & +0.002 \ci{$-$0.002, +0.005} & $-$0.001 \ci{$-$0.006, +0.004} & -- \\
\quad Llama-3.2-1B$^\times$ & 0.533 \ci{0.503, 0.564} & 0.513 \ci{0.483, 0.543} & $-$0.001 \ci{$-$0.004, +0.001} & $-$0.000 \ci{$-$0.006, +0.005} & +0.003 \ci{$-$0.003, +0.009} \\
\bottomrule
\end{tabular}

\end{table}

\begin{table}[htbp]
  \centering\footnotesize
  \setlength{\tabcolsep}{3pt}
  \caption{Qwen3-32B, every task and drafter (columns as in
  \cref{tab:full-qwen3-8b})}
  \label{tab:full-qwen32}
  \begin{tabular}{@{}lccccc@{}}
\toprule
& \multicolumn{2}{c}{single-score AUROC} & \multicolumn{3}{c}{$\Delta$AUROC over target-only LR} \\
\cmidrule(lr){2-3}\cmidrule(l){4-6}
Task / drafter & $\bar g$ & $\mathrm{frac}(a{<}\tau)$ & +\textsc{core} & +all 12 & +draft-only \\
\midrule
\multicolumn{6}{@{}l}{\textit{TriviaQA} ($n{=}1{,}910${,} 579 errors). Target-only LR 0.875 \ci{0.857{,} 0.890}; G-NLL 0.824 \ci{0.804{,} 0.843}}\\
\quad Qwen3-0.6B & 0.522 \ci{0.493, 0.551} & 0.516 \ci{0.487, 0.544} & $-$0.000 \ci{$-$0.002, +0.001} & $-$0.002 \ci{$-$0.006, +0.002} & +0.003 \ci{$-$0.001, +0.007} \\
\quad Qwen3-1.7B & 0.595 \ci{0.570, 0.621} & 0.602 \ci{0.574, 0.628} & $-$0.000 \ci{$-$0.002, +0.001} & $-$0.001 \ci{$-$0.003, +0.003} & +0.001 \ci{$-$0.002, +0.003} \\
\quad EAGLE-3 (AngelSlim) & 0.472 \ci{0.445, 0.499} & 0.459 \ci{0.434, 0.486} & $-$0.001 \ci{$-$0.002, $-$0.000} & $-$0.002 \ci{$-$0.004, +0.001} & $-$0.001 \ci{$-$0.003, +0.001} \\
\quad EAGLE-3 (RedHatAI) & 0.515 \ci{0.488, 0.542} & 0.503 \ci{0.476, 0.527} & $-$0.000 \ci{$-$0.002, +0.001} & +0.001 \ci{$-$0.002, +0.004} & $-$0.001 \ci{$-$0.003, +0.001} \\
\quad $n$-gram & 0.434 \ci{0.375, 0.492} & 0.436 \ci{0.377, 0.494} & $-$0.000 \ci{$-$0.002, +0.001} & $-$0.002 \ci{$-$0.005, +0.001} & -- \\
\quad Llama-3.2-1B$^\times$ & 0.647 \ci{0.624, 0.672} & 0.634 \ci{0.610, 0.657} & +0.000 \ci{$-$0.002, +0.002} & +0.000 \ci{$-$0.004, +0.004} & +0.003 \ci{$-$0.001, +0.006} \\
\addlinespace[2pt]
\multicolumn{6}{@{}l}{\textit{NQ-Open} ($n{=}2{,}000${,} 1{,}188 errors). Target-only LR 0.754 \ci{0.734{,} 0.776}; G-NLL 0.711 \ci{0.689{,} 0.735}}\\
\quad Qwen3-0.6B & 0.482 \ci{0.456, 0.508} & 0.472 \ci{0.445, 0.496} & +0.002 \ci{$-$0.003, +0.007} & +0.003 \ci{$-$0.005, +0.011} & \textbf{+0.012} \ci{+0.004, +0.020} \\
\quad Qwen3-1.7B & 0.558 \ci{0.532, 0.582} & 0.550 \ci{0.522, 0.576} & +0.002 \ci{$-$0.002, +0.007} & +0.006 \ci{$-$0.001, +0.013} & +0.003 \ci{$-$0.002, +0.008} \\
\quad EAGLE-3 (AngelSlim) & 0.462 \ci{0.435, 0.485} & 0.454 \ci{0.428, 0.478} & \textbf{+0.007} \ci{+0.001, +0.013} & \textbf{+0.009} \ci{+0.001, +0.017} & \textbf{+0.013} \ci{+0.004, +0.021} \\
\quad EAGLE-3 (RedHatAI) & 0.480 \ci{0.453, 0.504} & 0.457 \ci{0.431, 0.482} & +0.006 \ci{$-$0.000, +0.013} & \textbf{+0.009} \ci{+0.000, +0.018} & \textbf{+0.016} \ci{+0.007, +0.025} \\
\quad $n$-gram & 0.519 \ci{0.478, 0.559} & 0.523 \ci{0.483, 0.563} & $-$0.000 \ci{$-$0.002, +0.001} & $-$0.005 \ci{$-$0.008, $-$0.001} & -- \\
\quad Llama-3.2-1B$^\times$ & 0.601 \ci{0.574, 0.626} & 0.578 \ci{0.551, 0.604} & $-$0.000 \ci{$-$0.004, +0.004} & +0.001 \ci{$-$0.006, +0.008} & +0.003 \ci{$-$0.002, +0.007} \\
\addlinespace[2pt]
\multicolumn{6}{@{}l}{\textit{SimpleQA-V} ($n{=}1{,}000${,} 950 errors). Target-only LR 0.769 \ci{0.712{,} 0.821}; G-NLL 0.776 \ci{0.725{,} 0.824}}\\
\quad Qwen3-0.6B & 0.430 \ci{0.347, 0.514} & 0.406 \ci{0.328, 0.476} & +0.009 \ci{$-$0.018, +0.036} & $-$0.011 \ci{$-$0.048, +0.025} & +0.005 \ci{$-$0.018, +0.028} \\
\quad Qwen3-1.7B & 0.558 \ci{0.472, 0.640} & 0.509 \ci{0.420, 0.598} & $-$0.018 \ci{$-$0.040, +0.004} & $-$0.037 \ci{$-$0.073, $-$0.005} & $-$0.002 \ci{$-$0.024, +0.021} \\
\quad EAGLE-3 (AngelSlim) & 0.442 \ci{0.368, 0.521} & 0.414 \ci{0.339, 0.493} & $-$0.024 \ci{$-$0.049, $-$0.001} & $-$0.030 \ci{$-$0.062, $-$0.001} & $-$0.012 \ci{$-$0.027, +0.002} \\
\quad EAGLE-3 (RedHatAI) & 0.452 \ci{0.376, 0.532} & 0.410 \ci{0.334, 0.492} & $-$0.015 \ci{$-$0.027, $-$0.002} & $-$0.036 \ci{$-$0.081, +0.007} & $-$0.007 \ci{$-$0.024, +0.010} \\
\quad $n$-gram & 0.502 \ci{0.341, 0.648} & 0.506 \ci{0.343, 0.653} & $-$0.022 \ci{$-$0.048, $-$0.001} & $-$0.027 \ci{$-$0.054, $-$0.004} & -- \\
\quad Llama-3.2-1B$^\times$ & 0.484 \ci{0.402, 0.560} & 0.466 \ci{0.385, 0.550} & $-$0.017 \ci{$-$0.031, $-$0.004} & $-$0.026 \ci{$-$0.055, +0.003} & $-$0.005 \ci{$-$0.027, +0.016} \\
\addlinespace[2pt]
\multicolumn{6}{@{}l}{\textit{GSM8K} ($n{=}1{,}319${,} 62 errors). Target-only LR 0.771 \ci{0.714{,} 0.826}; G-NLL 0.786 \ci{0.726{,} 0.838}}\\
\quad Qwen3-0.6B & 0.695 \ci{0.630, 0.757} & 0.664 \ci{0.601, 0.725} & $-$0.001 \ci{$-$0.020, +0.018} & $-$0.017 \ci{$-$0.049, +0.015} & $-$0.002 \ci{$-$0.009, +0.004} \\
\quad Qwen3-1.7B & 0.663 \ci{0.598, 0.724} & 0.611 \ci{0.542, 0.682} & $-$0.011 \ci{$-$0.023, $-$0.000} & $-$0.028 \ci{$-$0.051, $-$0.008} & $-$0.007 \ci{$-$0.014, $-$0.001} \\
\quad EAGLE-3 (AngelSlim) & 0.654 \ci{0.587, 0.721} & 0.656 \ci{0.590, 0.720} & $-$0.002 \ci{$-$0.007, +0.002} & $-$0.014 \ci{$-$0.034, +0.005} & +0.006 \ci{$-$0.008, +0.018} \\
\quad EAGLE-3 (RedHatAI) & 0.623 \ci{0.557, 0.685} & 0.594 \ci{0.525, 0.651} & $-$0.016 \ci{$-$0.040, +0.004} & $-$0.014 \ci{$-$0.049, +0.020} & $-$0.002 \ci{$-$0.010, +0.006} \\
\quad $n$-gram & 0.466 \ci{0.391, 0.539} & 0.481 \ci{0.404, 0.557} & +0.004 \ci{$-$0.008, +0.018} & $-$0.000 \ci{$-$0.028, +0.026} & -- \\
\quad Llama-3.2-1B$^\times$ & 0.627 \ci{0.559, 0.697} & 0.597 \ci{0.531, 0.665} & $-$0.000 \ci{$-$0.006, +0.005} & $-$0.008 \ci{$-$0.027, +0.013} & +0.008 \ci{$-$0.003, +0.019} \\
\addlinespace[2pt]
\multicolumn{6}{@{}l}{\textit{MATH-500} ($n{=}500${,} 122 errors). Target-only LR 0.937 \ci{0.910{,} 0.961}; G-NLL 0.908 \ci{0.877{,} 0.935}}\\
\quad Qwen3-0.6B & 0.582 \ci{0.527, 0.637} & 0.481 \ci{0.419, 0.539} & $-$0.003 \ci{$-$0.007, $-$0.000} & $-$0.003 \ci{$-$0.010, +0.004} & $-$0.002 \ci{$-$0.007, +0.003} \\
\quad Qwen3-1.7B & 0.598 \ci{0.540, 0.655} & 0.437 \ci{0.378, 0.496} & $-$0.007 \ci{$-$0.012, $-$0.002} & $-$0.011 \ci{$-$0.018, $-$0.004} & $-$0.002 \ci{$-$0.006, +0.003} \\
\quad EAGLE-3 (AngelSlim) & 0.690 \ci{0.639, 0.741} & 0.684 \ci{0.634, 0.735} & $-$0.003 \ci{$-$0.005, $-$0.000} & +0.003 \ci{$-$0.005, +0.011} & +0.001 \ci{$-$0.004, +0.007} \\
\quad EAGLE-3 (RedHatAI) & 0.620 \ci{0.565, 0.676} & 0.576 \ci{0.521, 0.630} & $-$0.001 \ci{$-$0.006, +0.004} & +0.006 \ci{$-$0.004, +0.017} & +0.003 \ci{$-$0.003, +0.008} \\
\quad $n$-gram & 0.314 \ci{0.261, 0.367} & 0.341 \ci{0.285, 0.397} & $-$0.002 \ci{$-$0.004, $-$0.000} & $-$0.002 \ci{$-$0.010, +0.006} & -- \\
\quad Llama-3.2-1B$^\times$ & 0.420 \ci{0.364, 0.482} & 0.371 \ci{0.317, 0.429} & $-$0.000 \ci{$-$0.006, +0.006} & $-$0.007 \ci{$-$0.016, +0.001} & +0.001 \ci{$-$0.005, +0.008} \\
\addlinespace[2pt]
\multicolumn{6}{@{}l}{\textit{BFCL} ($n{=}2{,}311${,} 319 errors). Target-only LR 0.850 \ci{0.827{,} 0.870}; G-NLL 0.828 \ci{0.805{,} 0.849}}\\
\quad Qwen3-0.6B & 0.751 \ci{0.721, 0.782} & 0.749 \ci{0.719, 0.779} & \textbf{+0.007} \ci{+0.001, +0.014} & \textbf{+0.009} \ci{+0.001, +0.018} & +0.005 \ci{$-$0.002, +0.011} \\
\quad Qwen3-1.7B & 0.768 \ci{0.740, 0.796} & 0.757 \ci{0.726, 0.785} & \textbf{+0.010} \ci{+0.002, +0.019} & \textbf{+0.010} \ci{+0.001, +0.020} & \textbf{+0.009} \ci{+0.000, +0.018} \\
\quad EAGLE-3 (AngelSlim) & 0.608 \ci{0.576, 0.641} & 0.585 \ci{0.551, 0.618} & +0.002 \ci{$-$0.003, +0.006} & $-$0.002 \ci{$-$0.006, +0.004} & +0.001 \ci{$-$0.003, +0.005} \\
\quad EAGLE-3 (RedHatAI) & 0.540 \ci{0.506, 0.574} & 0.525 \ci{0.490, 0.559} & $-$0.001 \ci{$-$0.005, +0.002} & $-$0.004 \ci{$-$0.010, +0.001} & +0.000 \ci{$-$0.002, +0.003} \\
\quad $n$-gram & 0.556 \ci{0.519, 0.588} & 0.556 \ci{0.520, 0.589} & $-$0.001 \ci{$-$0.002, +0.000} & +0.004 \ci{$-$0.002, +0.009} & -- \\
\quad Llama-3.2-1B$^\times$ & 0.565 \ci{0.532, 0.600} & 0.569 \ci{0.536, 0.605} & $-$0.001 \ci{$-$0.004, +0.002} & +0.001 \ci{$-$0.005, +0.007} & \textbf{+0.011} \ci{+0.003, +0.019} \\
\addlinespace[2pt]
\multicolumn{6}{@{}l}{\textit{BFCL (type-lenient)} ($n{=}2{,}311${,} 310 errors). Target-only LR 0.854 \ci{0.833{,} 0.874}; G-NLL 0.834 \ci{0.812{,} 0.855}}\\
\quad Qwen3-0.6B & 0.753 \ci{0.723, 0.783} & 0.751 \ci{0.721, 0.780} & \textbf{+0.008} \ci{+0.001, +0.015} & \textbf{+0.012} \ci{+0.004, +0.021} & +0.006 \ci{$-$0.000, +0.013} \\
\quad Qwen3-1.7B & 0.770 \ci{0.742, 0.798} & 0.759 \ci{0.730, 0.789} & \textbf{+0.010} \ci{+0.001, +0.018} & \textbf{+0.012} \ci{+0.002, +0.021} & \textbf{+0.010} \ci{+0.002, +0.019} \\
\quad EAGLE-3 (AngelSlim) & 0.612 \ci{0.579, 0.646} & 0.590 \ci{0.558, 0.623} & +0.004 \ci{$-$0.001, +0.008} & +0.000 \ci{$-$0.004, +0.005} & $-$0.000 \ci{$-$0.003, +0.003} \\
\quad EAGLE-3 (RedHatAI) & 0.540 \ci{0.506, 0.575} & 0.524 \ci{0.490, 0.558} & $-$0.000 \ci{$-$0.003, +0.003} & $-$0.002 \ci{$-$0.008, +0.003} & +0.000 \ci{$-$0.002, +0.003} \\
\quad $n$-gram & 0.561 \ci{0.526, 0.594} & 0.561 \ci{0.526, 0.594} & $-$0.001 \ci{$-$0.002, +0.001} & \textbf{+0.006} \ci{+0.000, +0.012} & -- \\
\quad Llama-3.2-1B$^\times$ & 0.564 \ci{0.532, 0.599} & 0.568 \ci{0.535, 0.605} & $-$0.001 \ci{$-$0.005, +0.002} & +0.000 \ci{$-$0.006, +0.007} & \textbf{+0.013} \ci{+0.005, +0.021} \\
\bottomrule
\end{tabular}

\end{table}

\clearpage
\section{Per-Dataset Breakdowns}
\label{app:breakdown}

This appendix looks at each task through the decisions a server would take:
how the scores are distributed for correct and wrong answers, how selective
risk falls as the server abstains on more outputs, how many errors a fixed
flag rate catches, and how well each score is calibrated.

\begin{figure}[htbp]
  \centering
  \includegraphics[width=\textwidth]{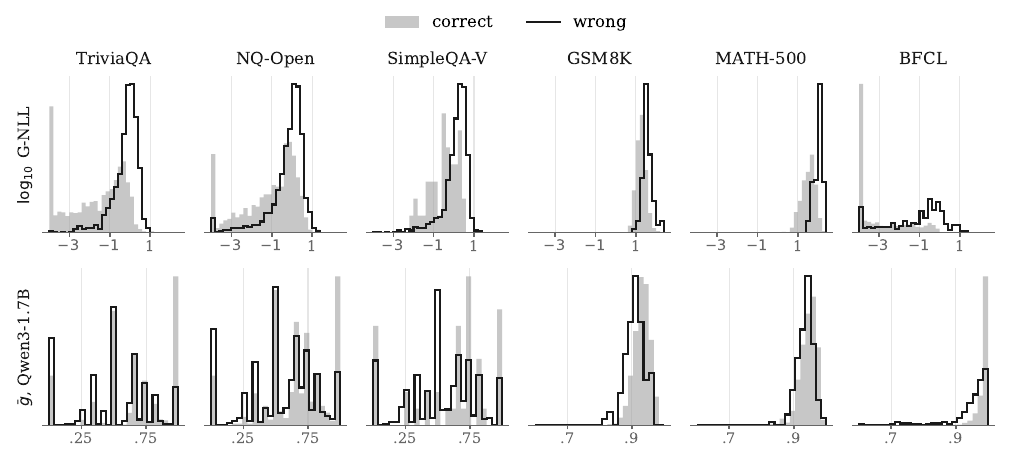}
  \caption{Qwen3-8B: per-answer G-NLL (top, $\log_{10}$; values below
  $10^{-4}$ in the first bin) and mean greedy agreement $\bar g$ with
  Qwen3-1.7B (bottom), for correct and wrong answers; densities per class}
  \label{fig:dists}
\end{figure}

\noindent\textbf{Score distributions.} \Cref{fig:dists} shows, for Qwen3-8B,
the distribution of G-NLL and of $\bar g$ from Qwen3-1.7B over correct and
wrong answers. On factual question answering, G-NLL separates the two classes
over a wide range, whereas $\bar g$ takes few distinct values, because answers
are a handful of tokens long. On mathematics and BFCL, $\bar g$ concentrates
above 0.8 for both classes, and the wrong answers are shifted only slightly
towards lower agreement.

\begin{figure}[htbp]
  \centering
  \includegraphics[width=\textwidth]{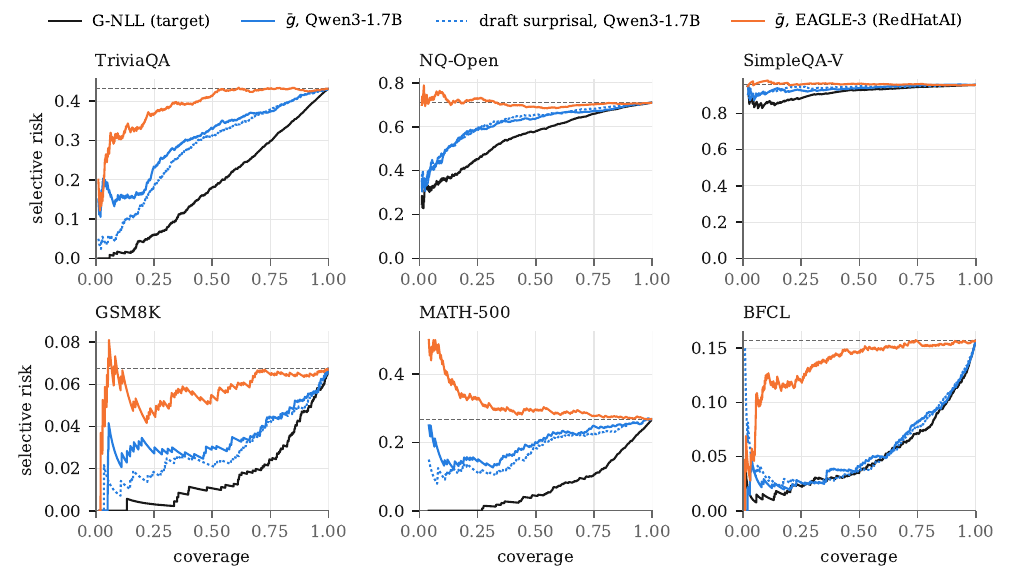}
  \caption{Qwen3-8B: selective risk against coverage for single scores; the
  dashed line is the task's error rate, and curves start once 20 answers are
  kept}
  \label{fig:rc}
\end{figure}

\noindent\textbf{Selective risk.} \Cref{fig:rc} plots the error rate among the
answers a server keeps against the share it keeps, when it keeps the most
confident answers first. G-NLL gives the lowest curve over most of the
coverage range on every task; on BFCL, $\bar g$ and the draft surprisal of
Qwen3-1.7B follow it closely. The EAGLE-3 curve lies closest to the base error
rate, and on MATH-500 it lies above it.

\noindent\textbf{Gating at a fixed flag rate.} \Cref{tab:caught} gives, for
every target, task and drafter, the share of all errors among the 20\% of
outputs with the highest risk, and \cref{tab:risk} the error rate among the
80\% with the lowest risk. The detectors are the out-of-fold logistic
regressions of \cref{sec:detectors}, trained on one cross-validation seed. On Qwen3-8B and Qwen3-32B, the independent Qwen3 drafters raise the share of BFCL
errors caught by 1.2 to 2.8 points over the target-only detector; on the other
tasks the changes are mixed in sign.

\noindent\textbf{Calibration.} \Cref{tab:calibration} gives the expected
calibration error and the Brier score of single scores after out-of-fold Platt
scaling. Platt scaling is monotone, so it leaves each score's ranking
unchanged, and after it every listed score has an ECE below 8.5\%. The Brier
score then mostly follows the ranking: $\bar g$ and $\mathrm{frac}(a{<}\tau)$ of
the independent drafter have a Brier score at least as high as G-NLL in all 56
target--task cells.

\begin{table}[htbp]
  \centering\footnotesize
  \setlength{\tabcolsep}{4pt}
  \caption{Errors caught (\%) when the 20\% riskiest outputs are flagged}
  \label{tab:caught}
  \begin{tabular}{@{}lrrrrrrr@{}}
\toprule
Score or detector & TriviaQA & NQ & SimpQA & GSM8K & MATH & BFCL & BFCL-tl \\
\midrule
\multicolumn{8}{@{}l}{\textit{Qwen3-8B}}\\
\quad G-NLL & 39.7 & 24.2 & 20.8 & 65.2 & 62.7 & 60.6 & 61.6 \\
\quad Target-only LR & 41.1 & 26.2 & 20.8 & 61.8 & 63.4 & 60.3 & 61.3 \\
\quad +\textsc{core}, Qwen3-0.6B & 41.1 & 26.6 & 20.5 & 65.2 & 64.2 & 62.8 & 63.6 \\
\quad +\textsc{core}, Qwen3-1.7B & 41.3 & 26.3 & 20.6 & 61.8 & 64.9 & 63.1 & 63.3 \\
\quad +\textsc{core}, EAGLE-3 (AngelSlim) & 41.1 & 26.3 & 20.6 & 64.0 & 62.7 & 60.9 & 60.7 \\
\quad +\textsc{core}, EAGLE-3 (RedHatAI) & 41.1 & 26.7 & 20.4 & 61.8 & 65.7 & 60.6 & 60.7 \\
\quad +\textsc{core}, $n$-gram & 41.1 & 26.3 & 20.7 & 60.7 & 64.2 & 59.8 & 59.6 \\
\quad +\textsc{core}, Llama-3.2-1B$^\times$ & 41.3 & 26.3 & 20.7 & 64.0 & 67.2 & 61.2 & 61.0 \\
\quad Best single acceptance score$^\ddagger$ & 28.9 & 23.9 & 20.7 & 53.9 & 42.5 & 56.2 & 57.1 \\
\addlinespace[2pt]
\multicolumn{8}{@{}l}{\textit{Llama-3.1-8B}}\\
\quad G-NLL & 51.8 & 24.6 & 21.1 & 58.2 & 36.9 & 27.8 & 47.2 \\
\quad Target-only LR & 53.9 & 29.1 & 21.1 & 61.4 & 36.9 & 29.2 & 52.4 \\
\quad +\textsc{core}, Llama-3.2-1B & 53.9 & 29.2 & 21.1 & 62.5 & 37.3 & 30.8 & 52.8 \\
\quad +\textsc{core}, EAGLE-3 (yuhuili) & 54.1 & 29.3 & 21.1 & 62.0 & 36.1 & 30.1 & 52.8 \\
\quad +\textsc{core}, $n$-gram & 54.3 & 29.5 & 21.0 & 62.0 & 37.3 & 28.9 & 52.6 \\
\quad +\textsc{core}, Qwen3-0.6B$^\times$ & 52.9 & 30.0 & 21.1 & 62.0 & 36.9 & 31.3 & 51.3 \\
\quad +\textsc{core}, Qwen3-1.7B$^\times$ & 54.3 & 29.1 & 21.1 & 63.6 & 37.3 & 31.5 & 51.7 \\
\quad Best single acceptance score$^\ddagger$ & 30.5 & 25.5 & 21.1 & 47.8 & 31.7 & 28.9 & 36.8 \\
\addlinespace[2pt]
\multicolumn{8}{@{}l}{\textit{Qwen3.5-9B}}\\
\quad G-NLL & 48.2 & 25.9 & 21.7 & 78.2 & 47.1 & 64.5 & 65.9 \\
\quad Target-only LR & 47.9 & 27.4 & 21.6 & 79.5 & 51.1 & 65.1 & 67.1 \\
\quad +\textsc{core}, Qwen3.5-0.8B & 48.1 & 27.6 & 21.6 & 78.2 & 51.1 & 65.3 & 66.2 \\
\quad +\textsc{core}, native MTP & 48.2 & 27.2 & 21.7 & 79.5 & 50.0 & 65.1 & 67.1 \\
\quad +\textsc{core}, $n$-gram & 47.6 & 27.3 & 21.6 & 78.2 & 52.3 & 65.6 & 67.6 \\
\quad +\textsc{core}, Llama-3.2-1B$^\times$ & 47.9 & 27.6 & 21.5 & 78.2 & 52.3 & 63.4 & 66.2 \\
\quad Best single acceptance score$^\ddagger$ & 38.3 & 25.1 & 21.3 & 75.6 & 37.9 & 53.4 & 54.1 \\
\addlinespace[2pt]
\multicolumn{8}{@{}l}{\textit{Qwen3-32B}}\\
\quad G-NLL & 46.5 & 26.9 & 21.1 & 54.8 & 62.3 & 54.5 & 55.2 \\
\quad Target-only LR & 52.5 & 29.3 & 20.8 & 51.6 & 71.3 & 60.2 & 61.3 \\
\quad +\textsc{core}, Qwen3-0.6B & 52.8 & 29.1 & 20.8 & 50.0 & 70.5 & 61.4 & 61.6 \\
\quad +\textsc{core}, Qwen3-1.7B & 52.3 & 29.5 & 20.8 & 50.0 & 70.5 & 61.8 & 62.6 \\
\quad +\textsc{core}, EAGLE-3 (AngelSlim) & 52.2 & 29.6 & 20.9 & 51.6 & 69.7 & 59.6 & 60.3 \\
\quad +\textsc{core}, EAGLE-3 (RedHatAI) & 52.7 & 29.7 & 20.8 & 53.2 & 70.5 & 59.6 & 61.6 \\
\quad +\textsc{core}, $n$-gram & 52.3 & 29.3 & 20.8 & 56.5 & 71.3 & 59.9 & 62.3 \\
\quad +\textsc{core}, Llama-3.2-1B$^\times$ & 52.5 & 29.2 & 20.9 & 50.0 & 72.1 & 59.9 & 59.4 \\
\quad Best single acceptance score$^\ddagger$ & 31.3 & 24.7 & 20.6 & 53.2 & 43.4 & 54.2 & 54.5 \\
\bottomrule
\end{tabular}
\\[2pt]
  {\footnotesize +\textsc{core}: target-only LR with acceptance added.
  $^\times$Cross-family drafter. $^\ddagger$Maximum over the deployed
  drafters' acceptance aggregates, so optimistic.}
\end{table}

\begin{table}[htbp]
  \centering\footnotesize
  \setlength{\tabcolsep}{4pt}
  \caption{Selective risk (\%) at 80\% coverage (lower is better)}
  \label{tab:risk}
  \begin{tabular}{@{}lrrrrrrr@{}}
\toprule
Score or detector & TriviaQA & NQ & SimpQA & GSM8K & MATH & BFCL & BFCL-tl \\
\midrule
\multicolumn{8}{@{}l}{\textit{Qwen3-8B}}\\
\quad G-NLL & 32.5 & 67.3 & 94.8 & 2.9 & 12.5 & 7.7 & 7.4 \\
\quad Target-only LR & 31.7 & 65.5 & 94.8 & 3.2 & 12.2 & 7.8 & 7.4 \\
\quad +\textsc{core}, Qwen3-0.6B & 31.7 & 65.2 & 95.1 & 2.9 & 12.0 & 7.3 & 7.0 \\
\quad +\textsc{core}, Qwen3-1.7B & 31.7 & 65.4 & 95.0 & 3.2 & 11.8 & 7.2 & 7.0 \\
\quad +\textsc{core}, EAGLE-3 (AngelSlim) & 31.7 & 65.4 & 95.0 & 3.0 & 12.5 & 7.7 & 7.5 \\
\quad +\textsc{core}, EAGLE-3 (RedHatAI) & 31.7 & 65.1 & 95.2 & 3.2 & 11.5 & 7.7 & 7.5 \\
\quad +\textsc{core}, $n$-gram & 31.7 & 65.4 & 94.9 & 3.3 & 12.0 & 7.9 & 7.7 \\
\quad +\textsc{core}, Llama-3.2-1B$^\times$ & 31.7 & 65.4 & 94.9 & 3.0 & 11.0 & 7.6 & 7.5 \\
\quad Best single acceptance score$^\ddagger$ & 38.4 & 67.6 & 94.9 & 3.9 & 19.2 & 8.6 & 8.2 \\
\addlinespace[2pt]
\multicolumn{8}{@{}l}{\textit{Llama-3.1-8B}}\\
\quad G-NLL & 16.2 & 56.6 & 93.0 & 7.4 & 39.8 & 49.2 & 14.0 \\
\quad Target-only LR & 15.5 & 53.2 & 93.0 & 6.7 & 39.8 & 48.3 & 12.6 \\
\quad +\textsc{core}, Llama-3.2-1B & 15.5 & 53.1 & 93.0 & 6.6 & 39.5 & 47.2 & 12.5 \\
\quad +\textsc{core}, EAGLE-3 (yuhuili) & 15.4 & 53.1 & 93.0 & 6.7 & 40.2 & 47.7 & 12.5 \\
\quad +\textsc{core}, $n$-gram & 15.4 & 52.9 & 93.1 & 6.6 & 39.5 & 48.5 & 12.5 \\
\quad +\textsc{core}, Qwen3-0.6B$^\times$ & 15.8 & 52.6 & 93.0 & 6.6 & 39.8 & 46.8 & 12.9 \\
\quad +\textsc{core}, Qwen3-1.7B$^\times$ & 15.4 & 53.2 & 93.0 & 6.3 & 39.5 & 46.7 & 12.8 \\
\quad Best single acceptance score$^\ddagger$ & 24.0 & 55.8 & 93.0 & 9.1 & 43.0 & 48.5 & 16.7 \\
\addlinespace[2pt]
\multicolumn{8}{@{}l}{\textit{Qwen3.5-9B}}\\
\quad G-NLL & 24.3 & 63.7 & 90.4 & 1.6 & 23.0 & 6.8 & 6.3 \\
\quad Target-only LR & 24.5 & 62.5 & 90.5 & 1.5 & 21.2 & 6.7 & 6.1 \\
\quad +\textsc{core}, Qwen3.5-0.8B & 24.4 & 62.3 & 90.5 & 1.6 & 21.2 & 6.6 & 6.2 \\
\quad +\textsc{core}, native MTP & 24.3 & 62.7 & 90.4 & 1.5 & 21.8 & 6.7 & 6.1 \\
\quad +\textsc{core}, $n$-gram & 24.6 & 62.6 & 90.5 & 1.6 & 20.8 & 6.5 & 5.9 \\
\quad +\textsc{core}, Llama-3.2-1B$^\times$ & 24.5 & 62.3 & 90.6 & 1.6 & 20.8 & 7.0 & 6.2 \\
\quad Best single acceptance score$^\ddagger$ & 28.7 & 64.6 & 91.0 & 1.8 & 27.0 & 8.9 & 8.4 \\
\addlinespace[2pt]
\multicolumn{8}{@{}l}{\textit{Qwen3-32B}}\\
\quad G-NLL & 20.3 & 54.3 & 93.8 & 2.7 & 11.5 & 7.8 & 7.5 \\
\quad Target-only LR & 18.0 & 52.5 & 94.0 & 2.8 & 8.8 & 6.9 & 6.5 \\
\quad +\textsc{core}, Qwen3-0.6B & 17.9 & 52.6 & 94.0 & 2.9 & 9.0 & 6.7 & 6.4 \\
\quad +\textsc{core}, Qwen3-1.7B & 18.1 & 52.3 & 94.0 & 2.9 & 9.0 & 6.6 & 6.3 \\
\quad +\textsc{core}, EAGLE-3 (AngelSlim) & 18.1 & 52.2 & 93.9 & 2.8 & 9.2 & 7.0 & 6.7 \\
\quad +\textsc{core}, EAGLE-3 (RedHatAI) & 17.9 & 52.2 & 94.0 & 2.7 & 9.0 & 7.0 & 6.4 \\
\quad +\textsc{core}, $n$-gram & 18.1 & 52.5 & 94.0 & 2.6 & 8.8 & 6.9 & 6.3 \\
\quad +\textsc{core}, Llama-3.2-1B$^\times$ & 18.0 & 52.6 & 93.9 & 2.9 & 8.5 & 6.9 & 6.8 \\
\quad Best single acceptance score$^\ddagger$ & 26.0 & 55.9 & 94.2 & 2.7 & 17.2 & 7.9 & 7.6 \\
\bottomrule
\end{tabular}
\\[2pt]
  {\footnotesize Rows as in \cref{tab:caught}; $^\ddagger$minimum over the
  deployed drafters' acceptance aggregates.}
\end{table}

\begin{table}[htbp]
  \centering\scriptsize
  \setlength{\tabcolsep}{3pt}
  \caption{Calibration of single scores after out-of-fold Platt scaling:
  ECE (\%, 15 bins) / Brier score}
  \label{tab:calibration}
  \begin{tabular}{@{}lccccccc@{}}
\toprule
Score & TriviaQA & NQ & SimpQA & GSM8K & MATH & BFCL & BFCL-tl \\
\midrule
\multicolumn{8}{@{}l}{\textit{Qwen3-8B}}\\
\quad G-NLL & 2.8 / 0.159 & 3.1 / 0.179 & 1.4 / 0.041 & 1.9 / 0.056 & 3.6 / 0.106 & 2.1 / 0.098 & 2.0 / 0.096 \\
\quad Mean target entropy & 2.5 / 0.153 & 2.4 / 0.175 & 1.4 / 0.040 & 1.0 / 0.057 & 5.0 / 0.161 & 2.2 / 0.099 & 1.9 / 0.096 \\
\quad $\bar g$, Qwen3-1.7B & 5.3 / 0.229 & 3.0 / 0.198 & 0.4 / 0.041 & 0.7 / 0.060 & 1.8 / 0.193 & 3.7 / 0.109 & 4.1 / 0.107 \\
\quad $\mathrm{frac}(a{<}\tau)$, Qwen3-1.7B & 5.1 / 0.228 & 2.7 / 0.198 & 0.0 / 0.041 & 1.0 / 0.061 & 4.2 / 0.197 & 3.2 / 0.109 & 3.8 / 0.106 \\
\quad Draft surprisal, Qwen3-1.7B & 5.2 / 0.224 & 2.0 / 0.199 & 0.1 / 0.041 & 1.1 / 0.060 & 5.8 / 0.189 & 1.5 / 0.103 & 1.9 / 0.101 \\
\addlinespace[2pt]
\multicolumn{8}{@{}l}{\textit{Llama-3.1-8B}}\\
\quad G-NLL & 4.7 / 0.141 & 7.3 / 0.211 & 1.5 / 0.051 & 3.0 / 0.093 & 5.8 / 0.148 & 3.4 / 0.223 & 2.0 / 0.139 \\
\quad Mean target entropy & 2.3 / 0.130 & 3.3 / 0.187 & 0.5 / 0.053 & 2.0 / 0.105 & 4.7 / 0.247 & 3.7 / 0.232 & 2.9 / 0.138 \\
\quad $\bar g$, Llama-3.2-1B & 3.0 / 0.189 & 3.0 / 0.226 & 0.0 / 0.054 & 1.2 / 0.113 & 1.7 / 0.251 & 1.0 / 0.248 & 1.9 / 0.159 \\
\quad $\mathrm{frac}(a{<}\tau)$, Llama-3.2-1B & 1.8 / 0.191 & 3.6 / 0.232 & 0.3 / 0.054 & 1.4 / 0.111 & 8.5 / 0.245 & 0.0 / 0.248 & 1.7 / 0.159 \\
\quad Draft surprisal, Llama-3.2-1B & 2.7 / 0.177 & 2.4 / 0.221 & 0.3 / 0.054 & 3.3 / 0.107 & 4.9 / 0.248 & 2.8 / 0.244 & 2.3 / 0.162 \\
\addlinespace[2pt]
\multicolumn{8}{@{}l}{\textit{Qwen3.5-9B}}\\
\quad G-NLL & 3.3 / 0.123 & 5.7 / 0.167 & 2.3 / 0.068 & 2.1 / 0.035 & 5.6 / 0.138 & 2.0 / 0.094 & 2.4 / 0.091 \\
\quad Mean target entropy & 2.3 / 0.128 & 2.0 / 0.163 & 1.1 / 0.069 & 1.8 / 0.039 & 5.1 / 0.201 & 2.0 / 0.098 & 1.7 / 0.095 \\
\quad $\bar g$, Qwen3.5-0.8B & 2.0 / 0.234 & 3.5 / 0.213 & 0.2 / 0.071 & 1.8 / 0.043 & 7.5 / 0.217 & 4.7 / 0.117 & 3.8 / 0.114 \\
\quad $\mathrm{frac}(a{<}\tau)$, Qwen3.5-0.8B & 1.0 / 0.233 & 1.0 / 0.215 & 0.3 / 0.071 & 1.7 / 0.044 & 7.0 / 0.218 & 4.5 / 0.120 & 3.0 / 0.117 \\
\quad Draft surprisal, Qwen3.5-0.8B & 1.3 / 0.227 & 1.4 / 0.209 & 0.3 / 0.071 & 2.1 / 0.042 & 7.6 / 0.214 & 2.1 / 0.108 & 1.8 / 0.105 \\
\addlinespace[2pt]
\multicolumn{8}{@{}l}{\textit{Qwen3-32B}}\\
\quad G-NLL & 3.7 / 0.154 & 2.7 / 0.209 & 0.6 / 0.046 & 0.5 / 0.043 & 3.6 / 0.102 & 3.0 / 0.094 & 3.2 / 0.092 \\
\quad Mean target entropy & 2.3 / 0.143 & 2.7 / 0.205 & 0.6 / 0.047 & 0.7 / 0.043 & 3.3 / 0.158 & 2.6 / 0.092 & 2.5 / 0.090 \\
\quad $\bar g$, Qwen3-1.7B & 3.1 / 0.204 & 3.8 / 0.239 & 0.1 / 0.048 & 0.3 / 0.044 & 4.3 / 0.182 & 2.4 / 0.103 & 2.0 / 0.100 \\
\quad $\mathrm{frac}(a{<}\tau)$, Qwen3-1.7B & 4.1 / 0.204 & 3.8 / 0.239 & 0.0 / 0.048 & 0.3 / 0.045 & 2.4 / 0.184 & 2.5 / 0.104 & 2.2 / 0.101 \\
\quad Draft surprisal, Qwen3-1.7B & 4.4 / 0.202 & 5.1 / 0.236 & 0.1 / 0.048 & 0.4 / 0.045 & 3.4 / 0.183 & 2.2 / 0.101 & 1.7 / 0.099 \\
\bottomrule
\end{tabular}

\end{table}

\clearpage
\section{Why Same-Family Drafters Help on Tool Calls}
\label{app:mechanism}

\Cref{sec:rq3,sec:rq7} show that acceptance adds to the target's scores on
Qwen3-8B tool calls and hardly anywhere else, and that it tracks the target's
token entropy. This appendix asks where in an answer the added information
sits. If a drafter's rejections only repeat the target's entropy, then at a
fixed target entropy they should be as frequent in wrong answers as in correct
ones. We therefore compare rejection rates at matched entropy, first over all
tokens and then over BFCL argument values, and end with examples of single
tokens.

\noindent\textbf{Redundancy at the token level.} \Cref{tab:entropy-corr}
extends the median correlations of \cref{sec:rq3,tab:rq7} to every task. For
Qwen3-1.7B on Qwen3-8B, $\rho(a_t, H_t)$ is strongest on mathematics ($-0.94$
on GSM8K and $-0.96$ on MATH-500) and weakest on BFCL ($-0.68$). \Cref{tab:partial}
gives the item-level partial Spearman correlation of mean acceptance with the
error label after controlling for G-NLL and mean target entropy. For the two Qwen3
drafters on Qwen3-8B, it is $+0.19$ to $+0.26$ on BFCL; for Qwen3-1.7B it is
at most $0.05$ in absolute value on the three question-answering tasks.

\begin{figure}[htbp]
  \centering
  \includegraphics[width=\textwidth]{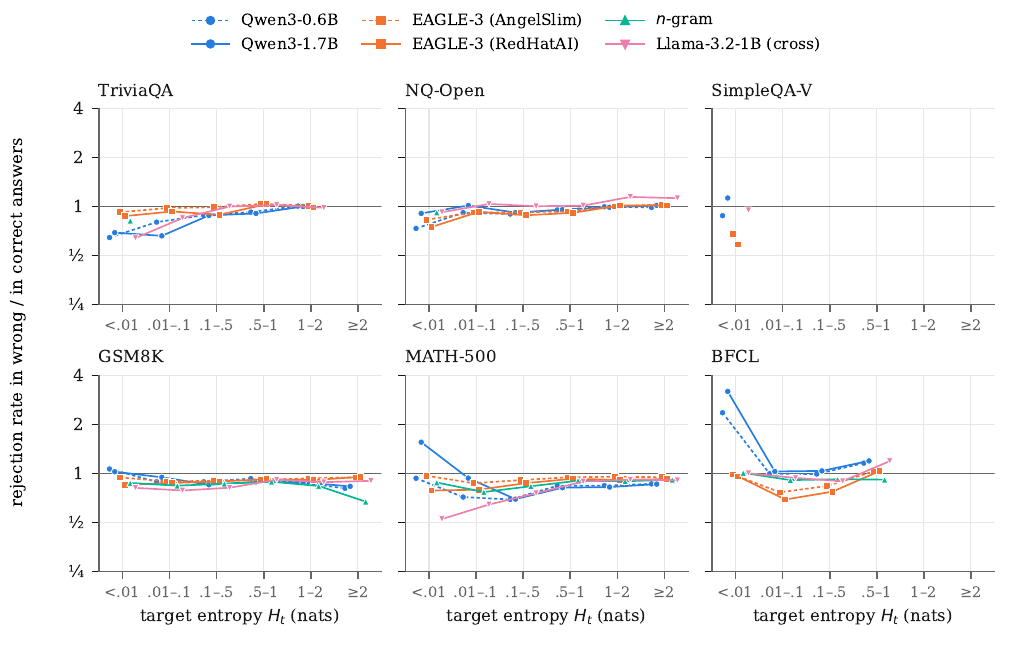}
  \caption{Qwen3-8B: rejection rate ($g_t{=}0$) in wrong answers divided by that
  in correct answers, per bin of target entropy. 1 means the rejections carry
  nothing beyond the target's entropy. Bins with fewer than 50 tokens in either
  class are omitted; BFCL uses every response token}
  \label{fig:hbins}
\end{figure}

\noindent\textbf{Rejections at matched entropy.} \Cref{fig:hbins} divides the
target's tokens by entropy and plots, per bin, the rejection rate in wrong
answers divided by that in correct answers. On question answering and
mathematics, the ratio stays near or below 1 for every drafter: at a given
entropy, a token in a wrong answer is rarely rejected more often than a token
in a correct one. The largest exception is the lowest MATH-500 bin for
Qwen3-1.7B, where both rates are below 0.1\% (\cref{tab:lowbin}). On BFCL, the
independent Qwen3 drafters reach ratios of 2.4 and 3.2 in the lowest bin,
where the target is almost certain ($H_t < 0.01$ nats):
Qwen3-1.7B rejects 1.44\% of these tokens in wrong calls against 0.45\% in
correct ones (\cref{tab:lowbin}). The EAGLE-3 heads, the $n$-gram drafter and
the cross-family Llama drafter show no such difference (19.17\% against
19.96\% for EAGLE-3 RedHatAI). The same pattern holds on Qwen3-32B (0.70\%
against 0.31\% for Qwen3-1.7B), but not for Llama-3.2-1B on Llama-3.1-8B
(2.54\% against 3.04\%), in line with the absence of a robust Llama gain in
\cref{sec:rq3}.

\noindent\textbf{Argument values.} \Cref{tab:lowent} counts answers, or BFCL
argument values, that contain at least one such disagreement at a confident
target position ($H_t < 0.1$ nats and $g_t{=}0$). With Qwen3-1.7B on Qwen3-8B,
19.4\% of wrong argument values contain one, against 3.0\% of correct values.
On TriviaQA the order is reversed, 20.0\% of wrong answers against 38.0\% of
correct ones, because a wrong short answer puts more of its tokens at high
entropy. On mathematics, a large share of chains of thought contain such a token in
both classes (for Qwen3-1.7B, 74.2\% against 68.9\% on GSM8K and 60.4\%
against 39.3\% on MATH-500); since the count can only grow with the length of
a chain, it mixes length with correctness there. The cross-family
Llama-3.2-1B also disagrees more often on wrong argument values of Qwen3-8B
(34.3\% against 13.0\%), but its acceptance features add no significant gain on
Qwen3-8B BFCL (\cref{tab:full-qwen3-8b}), while its draft surprisal does.

\noindent\textbf{Examples.} \Cref{tab:examples} lists tokens from Qwen3-8B
answers. The BFCL rows are the first four wrong argument values, in file order,
that contain a Qwen3-1.7B rejection at a token with $H_t < 0.1$ nats, among
calls wrong under both labels; the TriviaQA rows are the first four wrong
answers with any Qwen3-1.7B rejection. In the BFCL examples the target is
certain of a value that the request does not support: it sets
\texttt{isothermal} to \texttt{false} with probability 1.000, adds
``\texttt{hotel}'' to a hotel name the user gave as ``The Plaza'', and picks
\texttt{solar} where the schema expects \texttt{renewable}. Qwen3-1.7B gives
each of these tokens $a_t < 0.01$. In the first example the EAGLE-3
head, which reads the target's hidden states, accepts \texttt{false}. In the
TriviaQA examples, by contrast, the rejections fall on tokens where the
target's own entropy is already high (for instance 4.37 nats on
``\texttt{Physical}''), so they repeat what the target's scores show.

These results support the reading of \cref{sec:rq7}. On factual questions and
mathematics, a small model is unsure where the target is unsure, so its
disagreement is redundant. On tool calls, part of the target's errors are
confident choices of a value that a small model of the same family does not
make. A head that conditions on the target's hidden states tends to inherit the
choice, and a model from another family also disagrees on more of the correct
values (13.0\% against 3.0\% for Qwen3-1.7B).

\begin{table}[htbp]
  \centering\scriptsize
  \setlength{\tabcolsep}{3.5pt}
  \caption{Token-level Spearman correlation of $a_t$ with target entropy $H_t$
  per task, and the medians over tasks for $a_t$ and $g_t$}
  \label{tab:entropy-corr}
  \begin{tabular}{@{}llrrrrrrrr@{}}
\toprule
& & \multicolumn{6}{c}{$\rho(a_t, H_t)$} & \multicolumn{2}{c}{median} \\
\cmidrule(lr){3-8}\cmidrule(l){9-10}
Target & Drafter & TriviaQA & NQ & SimpQA & GSM8K & MATH & BFCL & $a_t$ & $g_t$ \\
\midrule
Qwen3-8B & Qwen3-0.6B & $-$0.55 & $-$0.62 & $-$0.55 & $-$0.89 & $-$0.91 & $-$0.66 & $-$0.64 & $-$0.50 \\
 & Qwen3-1.7B & $-$0.74 & $-$0.75 & $-$0.69 & $-$0.94 & $-$0.96 & $-$0.68 & $-$0.74 & $-$0.48 \\
 & EAGLE-3 (AngelSlim) & $-$0.04 & $-$0.31 & $-$0.21 & $-$0.53 & $-$0.47 & $-$0.58 & $-$0.39 & $-$0.41 \\
 & EAGLE-3 (RedHatAI) & $-$0.17 & $-$0.45 & $-$0.34 & $-$0.55 & $-$0.56 & $-$0.61 & $-$0.50 & $-$0.45 \\
 & $n$-gram & $-$0.55 & $-$0.34 & $-$0.52 & $-$0.36 & $-$0.52 & $-$0.10 & $-$0.44 & $-$0.30 \\
 & Llama-3.2-1B$^\times$ & $-$0.67 & $-$0.65 & $-$0.60 & $-$0.75 & $-$0.79 & $-$0.44 & $-$0.66 & $-$0.53 \\
\addlinespace[2pt]
Llama-3.1-8B & Llama-3.2-1B & $-$0.63 & $-$0.71 & $-$0.77 & $-$0.91 & $-$0.91 & $-$0.76 & $-$0.77 & $-$0.46 \\
 & EAGLE-3 (yuhuili) & $-$0.01 & $-$0.16 & $-$0.45 & $-$0.74 & $-$0.63 & $-$0.59 & $-$0.52 & $-$0.37 \\
 & $n$-gram & +0.17 & $-$0.04 & $-$0.91 & $-$0.51 & $-$0.67 & $-$0.50 & $-$0.50 & $-$0.33 \\
 & Qwen3-0.6B$^\times$ & $-$0.28 & $-$0.32 & $-$0.64 & $-$0.65 & $-$0.76 & $-$0.69 & $-$0.64 & $-$0.37 \\
 & Qwen3-1.7B$^\times$ & $-$0.57 & $-$0.54 & $-$0.73 & $-$0.73 & $-$0.83 & $-$0.83 & $-$0.73 & $-$0.43 \\
\addlinespace[2pt]
Qwen3.5-9B & Qwen3.5-0.8B & $-$0.51 & $-$0.52 & $-$0.46 & $-$0.82 & $-$0.81 & $-$0.77 & $-$0.64 & $-$0.48 \\
 & native MTP & $-$0.67 & $-$0.71 & $-$0.62 & $-$0.85 & $-$0.83 & $-$0.73 & $-$0.72 & $-$0.39 \\
 & $n$-gram & $-$0.64 & $-$0.22 & $-$0.57 & $-$0.43 & $-$0.47 & $-$0.65 & $-$0.52 & $-$0.33 \\
 & Llama-3.2-1B$^\times$ & $-$0.70 & $-$0.70 & $-$0.54 & $-$0.66 & $-$0.69 & $-$0.28 & $-$0.68 & $-$0.53 \\
\addlinespace[2pt]
Qwen3-32B & Qwen3-0.6B & $-$0.64 & $-$0.65 & $-$0.76 & $-$0.88 & $-$0.90 & $-$0.56 & $-$0.71 & $-$0.49 \\
 & Qwen3-1.7B & $-$0.80 & $-$0.80 & $-$0.85 & $-$0.97 & $-$0.98 & $-$0.89 & $-$0.87 & $-$0.49 \\
 & EAGLE-3 (AngelSlim) & $-$0.23 & $-$0.33 & $-$0.40 & $-$0.58 & $-$0.54 & $-$0.32 & $-$0.37 & $-$0.39 \\
 & EAGLE-3 (RedHatAI) & $-$0.36 & $-$0.47 & $-$0.53 & $-$0.75 & $-$0.71 & $-$0.23 & $-$0.50 & $-$0.39 \\
 & $n$-gram & $-$0.81 & $-$0.50 & $-$0.88 & $-$0.40 & $-$0.55 & $-$0.36 & $-$0.52 & $-$0.38 \\
 & Llama-3.2-1B$^\times$ & $-$0.75 & $-$0.74 & $-$0.76 & $-$0.72 & $-$0.78 & $-$0.17 & $-$0.74 & $-$0.53 \\
\bottomrule
\end{tabular}

\end{table}

\begin{table}[htbp]
  \centering\scriptsize
  \setlength{\tabcolsep}{2.5pt}
  \caption{Item-level partial Spearman correlation of mean acceptance with the
  error label, controlling for G-NLL and mean target entropy: $a$ / $g$.
  Positive means lower acceptance goes with errors; bold: $p < 0.001$}
  \label{tab:partial}
  \begin{tabular}{@{}llccccccc@{}}
\toprule
Target & Drafter & TriviaQA & NQ & SimpQA & GSM8K & MATH & BFCL & BFCL-tl \\
\midrule
Qwen3-8B & Qwen3-0.6B & \textbf{$-$0.10}/\textbf{$-$0.09} & $-$0.04/$-$0.03 & $-$0.01/$-$0.01 & \textbf{+0.11}/+0.08 & $-$0.06/$-$0.11 & \textbf{+0.22}/\textbf{+0.22} & \textbf{+0.22}/\textbf{+0.22} \\
 & Qwen3-1.7B & $-$0.04/$-$0.04 & +0.05/+0.04 & +0.04/+0.03 & +0.09/+0.05 & $-$0.05/$-$0.05 & \textbf{+0.19}/\textbf{+0.26} & \textbf{+0.19}/\textbf{+0.26} \\
 & EAGLE-3 (AngelSlim) & $-$0.03/$-$0.03 & \textbf{$-$0.10}/$-$0.05 & $-$0.01/+0.01 & $-$0.01/$-$0.01 & $-$0.02/$-$0.03 & $-$0.01/$-$0.01 & $-$0.01/$-$0.01 \\
 & EAGLE-3 (RedHatAI) & $-$0.06/$-$0.04 & \textbf{$-$0.15}/\textbf{$-$0.08} & $-$0.07/$-$0.05 & $-$0.03/$-$0.04 & $-$0.13/\textbf{$-$0.18} & $-$0.01/$-$0.01 & $-$0.01/$-$0.01 \\
 & $n$-gram & $-$0.21/$-$0.20 & $-$0.12/$-$0.12 & $-$0.04/$-$0.07 & $-$0.07/$-$0.08 & $-$0.08/$-$0.09 & +0.05/+0.05 & +0.06/+0.06 \\
 & Llama-3.2-1B$^\times$ & +0.04/+0.05 & \textbf{+0.14}/\textbf{+0.09} & $-$0.02/$-$0.02 & +0.00/$-$0.04 & $-$0.12/$-$0.14 & \textbf{+0.16}/\textbf{+0.11} & \textbf{+0.15}/\textbf{+0.11} \\
\addlinespace[2pt]
Llama-3.1-8B & Llama-3.2-1B & $-$0.03/$-$0.01 & $-$0.02/+0.01 & $-$0.04/$-$0.05 & +0.07/$-$0.01 & +0.13/$-$0.01 & \textbf{$-$0.20}/\textbf{$-$0.22} & +0.07/+0.04 \\
 & EAGLE-3 (yuhuili) & +0.06/+0.00 & $-$0.07/\textbf{$-$0.08} & $-$0.02/$-$0.00 & $-$0.01/$-$0.02 & $-$0.06/$-$0.04 & \textbf{+0.09}/\textbf{+0.12} & $-$0.02/$-$0.02 \\
 & $n$-gram & $-$0.01/+0.01 & $-$0.06/$-$0.02 & $-$0.05/$-$0.02 & \textbf{$-$0.10}/\textbf{$-$0.09} & $-$0.06/$-$0.07 & $-$0.03/$-$0.03 & \textbf{$-$0.11}/\textbf{$-$0.11} \\
 & Qwen3-0.6B$^\times$ & $-$0.05/+0.02 & $-$0.06/+0.02 & +0.02/+0.07 & +0.00/$-$0.01 & +0.04/+0.01 & \textbf{+0.22}/\textbf{+0.24} & \textbf{+0.09}/\textbf{+0.09} \\
 & Qwen3-1.7B$^\times$ & $-$0.05/+0.06 & $-$0.02/+0.06 & $-$0.02/+0.06 & $-$0.01/$-$0.03 & +0.02/+0.01 & \textbf{+0.22}/\textbf{+0.24} & \textbf{+0.09}/\textbf{+0.09} \\
\addlinespace[2pt]
Qwen3.5-9B & Qwen3.5-0.8B & \textbf{$-$0.11}/$-$0.07 & $-$0.04/+0.00 & $-$0.04/$-$0.01 & +0.05/+0.04 & $-$0.10/$-$0.13 & \textbf{+0.09}/\textbf{+0.11} & \textbf{+0.09}/\textbf{+0.11} \\
 & native MTP & $-$0.03/+0.03 & +0.01/$-$0.02 & $-$0.01/+0.02 & +0.08/+0.07 & $-$0.04/$-$0.04 & +0.03/\textbf{+0.12} & +0.02/\textbf{+0.12} \\
 & $n$-gram & $-$0.12/$-$0.11 & +0.03/$-$0.02 & +0.06/+0.04 & $-$0.02/$-$0.02 & $-$0.08/$-$0.08 & \textbf{+0.10}/\textbf{+0.10} & \textbf{+0.11}/\textbf{+0.11} \\
 & Llama-3.2-1B$^\times$ & $-$0.06/$-$0.01 & +0.05/+0.07 & $-$0.07/$-$0.01 & \textbf{+0.12}/\textbf{+0.11} & $-$0.05/$-$0.04 & $-$0.01/+0.02 & $-$0.01/+0.01 \\
\addlinespace[2pt]
Qwen3-32B & Qwen3-0.6B & $-$0.06/$-$0.05 & \textbf{$-$0.15}/\textbf{$-$0.13} & $-$0.07/$-$0.10 & +0.03/+0.03 & $-$0.02/$-$0.05 & \textbf{+0.12}/\textbf{+0.14} & \textbf{+0.12}/\textbf{+0.14} \\
 & Qwen3-1.7B & $-$0.07/$-$0.07 & \textbf{$-$0.08}/$-$0.05 & $-$0.01/+0.02 & $-$0.00/+0.01 & $-$0.02/$-$0.00 & \textbf{+0.11}/\textbf{+0.20} & \textbf{+0.11}/\textbf{+0.20} \\
 & EAGLE-3 (AngelSlim) & +0.02/$-$0.01 & \textbf{$-$0.14}/\textbf{$-$0.11} & $-$0.04/$-$0.04 & $-$0.00/+0.01 & $-$0.01/$-$0.02 & +0.01/+0.03 & +0.01/+0.03 \\
 & EAGLE-3 (RedHatAI) & +0.00/$-$0.02 & \textbf{$-$0.14}/\textbf{$-$0.10} & $-$0.04/$-$0.03 & +0.01/+0.00 & +0.03/$-$0.02 & $-$0.02/$-$0.01 & $-$0.02/$-$0.01 \\
 & $n$-gram & \textbf{$-$0.21}/\textbf{$-$0.20} & $-$0.01/$-$0.01 & $-$0.02/$-$0.01 & $-$0.05/$-$0.06 & $-$0.10/$-$0.11 & +0.03/+0.03 & +0.03/+0.03 \\
 & Llama-3.2-1B$^\times$ & $-$0.01/+0.03 & +0.00/+0.03 & $-$0.02/$-$0.03 & $-$0.01/$-$0.01 & $-$0.06/$-$0.05 & +0.01/+0.01 & +0.01/+0.01 \\
\bottomrule
\end{tabular}

\end{table}

\begin{table}[htbp]
  \centering\scriptsize
  \setlength{\tabcolsep}{3.5pt}
  \caption{Rejection rate (\%) at target tokens with $H_t < 0.01$ nats: wrong
  answers / correct answers; ``--'' marks fewer than 50 tokens in a class}
  \label{tab:lowbin}
  \begin{tabular}{@{}llcccccc@{}}
\toprule
Target & Drafter & TriviaQA & NQ & SimpQA & GSM8K & MATH & BFCL \\
\midrule
Qwen3-8B & Qwen3-0.6B & 19.24 / 29.84 & 17.93 / 24.45 & 14.29 / 16.28 & 0.60 / 0.56 & 0.25 / 0.27 & 2.73 / 1.15 \\
 & Qwen3-1.7B & 7.63 / 11.04 & 9.91 / 10.92 & 7.87 / 6.98 & 0.18 / 0.17 & 0.08 / 0.05 & 1.44 / 0.45 \\
 & EAGLE-3 (AngelSlim) & 61.53 / 66.70 & 43.29 / 52.14 & 40.93 / 60.47 & 15.82 / 16.73 & 18.87 / 19.47 & 30.15 / 30.55 \\
 & EAGLE-3 (RedHatAI) & 46.02 / 52.69 & 29.63 / 39.58 & 27.25 / 46.51 & 12.12 / 14.21 & 10.29 / 13.09 & 19.17 / 19.96 \\
 & $n$-gram & 22.30 / 27.27 & 39.74 / 43.26 & -- & 31.46 / 35.96 & 26.43 / 30.02 & 38.28 / 37.94 \\
 & Llama-3.2-1B$^\times$ & 6.43 / 10.05 & 9.80 / 10.63 & 7.47 / 7.89 & 4.77 / 5.85 & 2.01 / 3.83 & 14.89 / 14.84 \\
\addlinespace[2pt]
Llama-3.1-8B & Llama-3.2-1B & 3.78 / 4.91 & 2.72 / 2.10 & -- & 0.26 / 0.13 & 0.26 / 0.15 & 2.54 / 3.04 \\
 & EAGLE-3 (yuhuili) & 43.49 / 40.60 & 30.66 / 34.66 & -- & 4.09 / 3.99 & 8.44 / 7.95 & 20.26 / 20.13 \\
 & $n$-gram & -- & 26.92 / 60.83 & -- & 24.72 / 31.17 & 18.30 / 24.44 & 39.33 / 43.71 \\
 & Qwen3-0.6B$^\times$ & 25.00 / 31.00 & 25.10 / 28.28 & -- & 11.87 / 10.77 & 5.68 / 6.26 & 9.91 / 9.69 \\
 & Qwen3-1.7B$^\times$ & 9.03 / 11.20 & 12.65 / 15.06 & -- & 11.73 / 10.63 & 5.65 / 6.28 & 9.62 / 9.49 \\
\addlinespace[2pt]
Qwen3.5-9B & Qwen3.5-0.8B & 8.32 / 15.07 & 6.08 / 11.41 & 5.51 / 9.86 & 0.49 / 0.62 & 0.63 / 0.58 & 0.25 / 0.15 \\
 & native MTP & 3.33 / 1.88 & 1.43 / 0.68 & 0.79 / 0.00 & 0.08 / 0.07 & 0.07 / 0.08 & 0.02 / 0.00 \\
 & $n$-gram & -- & 43.18 / 48.53 & -- & 32.01 / 36.32 & 33.29 / 36.33 & 29.03 / 29.98 \\
 & Llama-3.2-1B$^\times$ & 3.01 / 4.20 & 1.82 / 2.07 & 7.18 / 4.92 & 6.85 / 6.03 & 5.51 / 5.76 & 16.36 / 17.43 \\
\addlinespace[2pt]
Qwen3-32B & Qwen3-0.6B & 10.27 / 18.76 & 11.56 / 16.59 & 6.06 / 14.21 & 0.31 / 0.35 & 0.15 / 0.17 & 1.66 / 0.86 \\
 & Qwen3-1.7B & 3.38 / 7.74 & 5.90 / 8.10 & 3.64 / 7.37 & 0.12 / 0.11 & 0.04 / 0.04 & 0.70 / 0.31 \\
 & EAGLE-3 (AngelSlim) & 37.25 / 49.37 & 33.49 / 38.79 & 28.24 / 40.00 & 12.94 / 13.10 & 15.13 / 13.75 & 25.56 / 24.45 \\
 & EAGLE-3 (RedHatAI) & 25.32 / 34.07 & 21.44 / 25.40 & 18.53 / 29.47 & 3.75 / 4.30 & 4.75 / 4.44 & 17.21 / 17.98 \\
 & $n$-gram & 12.43 / 17.04 & 35.94 / 37.56 & 11.85 / 12.86 & 31.91 / 35.90 & 25.77 / 30.09 & 37.13 / 37.17 \\
 & Llama-3.2-1B$^\times$ & 3.82 / 6.38 & 5.10 / 5.57 & 3.52 / 5.92 & 4.17 / 5.00 & 1.34 / 3.12 & 14.26 / 14.71 \\
\bottomrule
\end{tabular}

\end{table}

\begin{table}[htbp]
  \centering\scriptsize
  \setlength{\tabcolsep}{3.5pt}
  \caption{Answers (QA, mathematics) or BFCL argument values with at least one
  rejection at a token with $H_t < 0.1$ nats (\%): wrong / correct}
  \label{tab:lowent}
  \begin{tabular}{@{}llcccccc@{}}
\toprule
Target & Drafter & TriviaQA & NQ & SimpQA & GSM8K & MATH & BFCL args \\
\midrule
Qwen3-8B & Qwen3-0.6B & 38.0 / 70.1 & 57.8 / 72.5 & 38.8 / 44.2 & 97.8 / 93.9 & 90.3 / 87.4 & 27.7 / 7.2 \\
 & Qwen3-1.7B & 20.0 / 38.0 & 40.9 / 47.3 & 24.8 / 23.3 & 74.2 / 68.9 & 60.4 / 39.3 & 19.4 / 3.0 \\
 & EAGLE-3 (AngelSlim) & 67.2 / 86.4 & 79.0 / 89.5 & 65.4 / 76.7 & 100.0 / 100.0 & 100.0 / 100.0 & 57.9 / 45.5 \\
 & EAGLE-3 (RedHatAI) & 57.4 / 80.7 & 71.1 / 84.8 & 53.2 / 72.1 & 100.0 / 100.0 & 100.0 / 100.0 & 50.2 / 35.7 \\
 & $n$-gram & 3.3 / 2.8 & 12.0 / 10.4 & 7.1 / 2.3 & 100.0 / 100.0 & 100.0 / 100.0 & 71.9 / 84.4 \\
 & Llama-3.2-1B$^\times$ & 18.9 / 33.9 & 37.4 / 43.0 & 21.7 / 30.2 & 100.0 / 100.0 & 100.0 / 100.0 & 34.3 / 13.0 \\
\addlinespace[2pt]
Llama-3.1-8B & Llama-3.2-1B & 11.7 / 20.9 & 12.3 / 17.3 & 10.0 / 14.0 & 70.1 / 47.4 & 75.4 / 46.4 & 7.6 / 6.0 \\
 & EAGLE-3 (yuhuili) & 43.4 / 56.0 & 42.0 / 63.0 & 35.9 / 35.1 & 100.0 / 99.9 & 100.0 / 100.0 & 23.6 / 35.2 \\
 & $n$-gram & 4.7 / 29.7 & 4.8 / 17.5 & 2.1 / 1.8 & 100.0 / 100.0 & 100.0 / 100.0 & 69.3 / 81.9 \\
 & Qwen3-0.6B$^\times$ & 35.8 / 58.7 & 39.2 / 58.7 & 28.7 / 22.8 & 100.0 / 100.0 & 100.0 / 100.0 & 39.8 / 25.1 \\
 & Qwen3-1.7B$^\times$ & 19.3 / 32.7 & 26.6 / 39.7 & 20.4 / 17.5 & 99.5 / 100.0 & 100.0 / 100.0 & 38.0 / 22.7 \\
\addlinespace[2pt]
Qwen3.5-9B & Qwen3.5-0.8B & 16.9 / 42.2 & 19.2 / 39.3 & 13.8 / 32.5 & 97.4 / 98.7 & 99.4 / 99.1 & -- \\
 & native MTP & 7.8 / 5.5 & 5.8 / 5.5 & 3.8 / 6.5 & 67.9 / 54.0 & 87.9 / 67.8 & -- \\
 & $n$-gram & 0.3 / 0.5 & 5.2 / 5.1 & 2.0 / 1.3 & 100.0 / 100.0 & 100.0 / 100.0 & -- \\
 & Llama-3.2-1B$^\times$ & 5.8 / 15.4 & 8.0 / 14.8 & 9.6 / 18.2 & 100.0 / 100.0 & 100.0 / 100.0 & -- \\
\addlinespace[2pt]
Qwen3-32B & Qwen3-0.6B & 48.2 / 68.6 & 67.6 / 75.2 & 38.1 / 50.0 & 88.7 / 81.9 & 85.2 / 78.0 & 18.3 / 6.4 \\
 & Qwen3-1.7B & 28.7 / 41.9 & 53.8 / 55.9 & 29.7 / 36.0 & 50.0 / 56.9 & 41.8 / 32.8 & 11.2 / 2.8 \\
 & EAGLE-3 (AngelSlim) & 76.7 / 90.1 & 86.6 / 89.3 & 70.7 / 76.0 & 100.0 / 100.0 & 100.0 / 100.0 & 55.5 / 46.9 \\
 & EAGLE-3 (RedHatAI) & 67.9 / 77.7 & 79.5 / 82.4 & 59.8 / 64.0 & 100.0 / 100.0 & 100.0 / 100.0 & 37.2 / 31.5 \\
 & $n$-gram & 21.6 / 13.3 & 33.9 / 28.8 & 28.3 / 12.0 & 100.0 / 100.0 & 100.0 / 100.0 & 59.9 / 82.7 \\
 & Llama-3.2-1B$^\times$ & 28.7 / 36.9 & 49.7 / 48.0 & 27.3 / 28.0 & 100.0 / 100.0 & 100.0 / 100.0 & 25.0 / 12.1 \\
\bottomrule
\end{tabular}
\\[2pt]
  {\footnotesize BFCL argument values need the target's tokeniser to map
  tokens to characters; it was not available for Qwen3.5-9B, hence ``--''.}
\end{table}

\begin{table}[htbp]
  \centering\footnotesize
  \setlength{\tabcolsep}{4pt}
  \caption{BFCL argument values: AUROC for wrong values, over all values and
  separately over grounded (in the user message) and invented values}
  \label{tab:spans}
  \begin{tabular}{@{}lccc@{}}
\toprule
Feature & all & grounded & invented \\
\midrule
\multicolumn{4}{@{}l}{\textit{Qwen3-8B}}\\
\quad Values, $n$ (\% wrong) & 8{,}047 (6.0) & 5{,}633 (3.2) & 2{,}414 (12.6) \\
\quad Target entropy (mean) & 0.78 & 0.72 & 0.77 \\
\quad Target log-prob (mean) & 0.77 & 0.71 & 0.76 \\
\quad $a_t$ (mean), Qwen3-0.6B & 0.79 & 0.75 & 0.74 \\
\quad $a_t$ (mean), Qwen3-1.7B & 0.77 & 0.71 & 0.75 \\
\quad $a_t$ (mean), EAGLE-3 (AngelSlim) & 0.63 & 0.61 & 0.57 \\
\quad $a_t$ (mean), EAGLE-3 (RedHatAI) & 0.62 & 0.59 & 0.62 \\
\quad $a_t$ (mean), $n$-gram & 0.48 & 0.47 & 0.49 \\
\quad $a_t$ (mean), Llama-3.2-1B$^\times$ & 0.76 & 0.75 & 0.63 \\
\addlinespace[2pt]
\multicolumn{4}{@{}l}{\textit{Llama-3.1-8B}}\\
\quad Values, $n$ (\% wrong) & 8{,}611 (33.9) & 5{,}695 (27.3) & 2{,}916 (46.9) \\
\quad Target entropy (mean) & 0.44 & 0.39 & 0.46 \\
\quad Target log-prob (mean) & 0.44 & 0.38 & 0.46 \\
\quad $a_t$ (mean), Llama-3.2-1B & 0.43 & 0.37 & 0.46 \\
\quad $a_t$ (mean), EAGLE-3 (yuhuili) & 0.53 & 0.44 & 0.60 \\
\quad $a_t$ (mean), $n$-gram & 0.45 & 0.45 & 0.46 \\
\quad $a_t$ (mean), Qwen3-0.6B$^\times$ & 0.46 & 0.42 & 0.48 \\
\quad $a_t$ (mean), Qwen3-1.7B$^\times$ & 0.45 & 0.41 & 0.47 \\
\addlinespace[2pt]
\multicolumn{4}{@{}l}{\textit{Qwen3.5-9B}}\\
\quad Values, $n$ (\% wrong) & 7{,}592 (5.0) & 5{,}354 (2.6) & 2{,}238 (10.7) \\
\quad Target entropy (mean) & 0.81 & 0.81 & 0.77 \\
\quad Target log-prob (mean) & 0.81 & 0.81 & 0.77 \\
\quad $a_t$ (mean), Qwen3.5-0.8B & 0.78 & 0.80 & 0.70 \\
\quad $a_t$ (mean), native MTP & 0.80 & 0.81 & 0.75 \\
\quad $a_t$ (mean), $n$-gram & 0.45 & 0.39 & 0.51 \\
\quad $a_t$ (mean), Llama-3.2-1B$^\times$ & 0.63 & 0.61 & 0.59 \\
\addlinespace[2pt]
\multicolumn{4}{@{}l}{\textit{Qwen3-32B}}\\
\quad Values, $n$ (\% wrong) & 7{,}960 (5.5) & 5{,}637 (3.0) & 2{,}323 (11.4) \\
\quad Target entropy (mean) & 0.82 & 0.74 & 0.82 \\
\quad Target log-prob (mean) & 0.81 & 0.74 & 0.82 \\
\quad $a_t$ (mean), Qwen3-0.6B & 0.82 & 0.79 & 0.76 \\
\quad $a_t$ (mean), Qwen3-1.7B & 0.81 & 0.74 & 0.80 \\
\quad $a_t$ (mean), EAGLE-3 (AngelSlim) & 0.62 & 0.62 & 0.59 \\
\quad $a_t$ (mean), EAGLE-3 (RedHatAI) & 0.63 & 0.60 & 0.61 \\
\quad $a_t$ (mean), $n$-gram & 0.50 & 0.48 & 0.51 \\
\quad $a_t$ (mean), Llama-3.2-1B$^\times$ & 0.77 & 0.78 & 0.64 \\
\bottomrule
\end{tabular}

\end{table}

\begin{table}[htbp]
  \centering\scriptsize
  \setlength{\tabcolsep}{4pt}
  \caption{Token-level examples from Qwen3-8B: target probability and entropy
  of each token, and $a_t$ for four drafters; red marks a rejection
  ($g_t{=}0$)}
  \label{tab:examples}
  \begin{tabular}{@{}p{0.19\linewidth}*{6}{p{0.115\linewidth}}@{}}
\toprule
Token & $p_t(y_t)$ & $H_t$ & Qwen3-1.7B & Qwen3-0.6B & EAGLE-3 (RH) & Llama-3.2-1B$^\times$ \\
\midrule
\multicolumn{7}{@{}p{0.95\linewidth}@{}}{\raggedright \textbf{bfcl/simple\_python\_51}: ``Calculate the entropy change for a certain process given an initial temperature of 300K, a final temperature of 400K, and a heat capacity of 5J/K.'' Argument \texttt{isothermal} = \texttt{false}; accepted: \texttt{true} or omitted.}\\[1pt]
\quad \texttt{\textvisiblespace{}false} & 1.000 & 0.004 & \textcolor{rejected}{0.00} & \textcolor{rejected}{0.01} & 0.70 & \textcolor{rejected}{0.06} \\
\addlinespace[3pt]
\multicolumn{7}{@{}p{0.95\linewidth}@{}}{\raggedright \textbf{bfcl/simple\_python\_202}: ``How many greenhouse gas emissions would I save if I switched to renewable energy sources for 3 months in California?'' Argument \texttt{energy\_type} = \texttt{solar}; accepted: \texttt{\textquotedbl{}renewable\textquotedbl{}}.}\\[1pt]
\quad \texttt{s} & 0.996 & 0.029 & \textcolor{rejected}{0.00} & \textcolor{rejected}{0.01} & \textcolor{rejected}{0.02} & \textcolor{rejected}{0.32} \\
\quad \texttt{olar} & 1.000 & 0.000 & 1.00 & 1.00 & 0.82 & 1.00 \\
\addlinespace[3pt]
\multicolumn{7}{@{}p{0.95\linewidth}@{}}{\raggedright \textbf{bfcl/simple\_python\_209}: ``Locate the nearest public library in Boston, Massachusetts with English fiction section and free Wi-Fi.'' Argument \texttt{facilities} = \texttt{[\textquotedbl{}English\textvisiblespace{}fiction\textquotedbl{},\textvisiblespace{}\textquotedbl{}Wi-{}Fi\textquotedbl{}]}; accepted: \texttt{[\textquotedbl{}Fiction\textquotedbl{},\textvisiblespace{}\textquotedbl{}Wi-{}Fi\textquotedbl{}]} or \texttt{[\textquotedbl{}Wi-{}Fi\textquotedbl{},\textvisiblespace{}\textquotedbl{}Fiction\textquotedbl{}]}.}\\[1pt]
\quad \texttt{\textvisiblespace{}[\textquotedbl{}} & 1.000 & 0.000 & 1.00 & 1.00 & 0.98 & \textcolor{rejected}{0.06} \\
\quad \texttt{English} & 0.622 & 0.663 & 0.62 & 0.69 & \textcolor{rejected}{0.01} & \textcolor{rejected}{0.09} \\
\quad \texttt{\textvisiblespace{}fiction} & 0.989 & 0.060 & \textcolor{rejected}{0.13} & 0.83 & \textcolor{rejected}{0.04} & 0.51 \\
\quad \texttt{\textquotedbl{},} & 1.000 & 0.000 & 1.00 & 1.00 & 0.99 & 0.88 \\
\quad \texttt{\textvisiblespace{}\textquotedbl{}} & 1.000 & 0.000 & 1.00 & 1.00 & 1.00 & 1.00 \\
\quad \texttt{Wi} & 1.000 & 0.000 & 1.00 & 0.95 & \textcolor{rejected}{0.00} & \textcolor{rejected}{0.03} \\
\quad \texttt{-{}Fi} & 1.000 & 0.000 & 1.00 & 1.00 & 0.93 & 1.00 \\
\quad \texttt{\textquotedbl{}]} & 1.000 & 0.000 & 1.00 & 1.00 & 0.45 & 0.95 \\
\addlinespace[3pt]
\multicolumn{7}{@{}p{0.95\linewidth}@{}}{\raggedright \textbf{bfcl/simple\_python\_383}: ``I would like to book a single room for two nights at The Plaza hotel.'' Argument \texttt{hotel\_name} = \texttt{The\textvisiblespace{}Plaza\textvisiblespace{}hotel}; accepted: \texttt{\textquotedbl{}The\textvisiblespace{}Plaza\textquotedbl{}}.}\\[1pt]
\quad \texttt{The} & 1.000 & 0.000 & 1.00 & 1.00 & 1.00 & 1.00 \\
\quad \texttt{\textvisiblespace{}Plaza} & 1.000 & 0.000 & 1.00 & 1.00 & 0.99 & 1.00 \\
\quad \texttt{\textvisiblespace{}hotel} & 1.000 & 0.003 & \textcolor{rejected}{0.00} & \textcolor{rejected}{0.12} & \textcolor{rejected}{0.06} & \textcolor{rejected}{0.11} \\
\addlinespace[3pt]
\multicolumn{7}{@{}p{0.95\linewidth}@{}}{\raggedright \textbf{triviaqa/tc\_559}: ``Kim Carnes' nine weeks at No 1 with Bette Davis Eyes was interrupted for one week by which song?'' Answer \texttt{\textquotedbl{}Physical\textquotedbl{}\textvisiblespace{}by\textvisiblespace{}Olivia\textvisiblespace{}Newton-{}John}; gold (first aliases): \texttt{Stars\textvisiblespace{}on\textvisiblespace{}45\textvisiblespace{}medley}, \texttt{Stars\textvisiblespace{}on\textvisiblespace{}45\textvisiblespace{}(Single)}.}\\[1pt]
\quad \texttt{\textquotedbl{}} & 0.831 & 1.015 & 0.77 & \textcolor{rejected}{0.01} & 0.68 & 0.16 \\
\quad \texttt{Physical} & 0.147 & 4.371 & \textcolor{rejected}{0.24} & \textcolor{rejected}{0.22} & \textcolor{rejected}{0.10} & \textcolor{rejected}{0.22} \\
\quad \texttt{\textquotedbl{}} & 1.000 & 0.001 & 0.58 & \textcolor{rejected}{0.05} & \textcolor{rejected}{0.05} & 0.96 \\
\quad \texttt{\textvisiblespace{}by} & 1.000 & 0.000 & \textcolor{rejected}{0.00} & \textcolor{rejected}{0.00} & 0.41 & 0.78 \\
\quad \texttt{\textvisiblespace{}Olivia} & 0.984 & 0.111 & \textcolor{rejected}{0.03} & \textcolor{rejected}{0.02} & \textcolor{rejected}{0.01} & 0.96 \\
\quad \texttt{\textvisiblespace{}Newton} & 1.000 & 0.000 & 0.95 & \textcolor{rejected}{0.01} & \textcolor{rejected}{0.00} & 1.00 \\
\quad \texttt{-{}J} & 1.000 & 0.000 & 1.00 & 0.77 & \textcolor{rejected}{0.00} & 1.00 \\
\quad \texttt{ohn} & 1.000 & 0.000 & 1.00 & 0.96 & \textcolor{rejected}{0.07} & 1.00 \\
\addlinespace[3pt]
\multicolumn{7}{@{}p{0.95\linewidth}@{}}{\raggedright \textbf{triviaqa/tc\_585}: ``Otis Barton was a pioneer in exploring where?'' Answer \texttt{deep-{}sea\textvisiblespace{}exploration}; gold (first aliases): \texttt{Underwater}, \texttt{Under\textvisiblespace{}water}.}\\[1pt]
\quad \texttt{deep} & 0.812 & 0.734 & \textcolor{rejected}{0.11} & \textcolor{rejected}{0.02} & \textcolor{rejected}{0.01} & \textcolor{rejected}{0.02} \\
\quad \texttt{-{}se} & 0.622 & 0.666 & 0.74 & \textcolor{rejected}{0.11} & \textcolor{rejected}{0.04} & 0.67 \\
\quad \texttt{a} & 1.000 & 0.000 & 1.00 & 1.00 & 1.00 & 1.00 \\
\quad \texttt{\textvisiblespace{}exploration} & 0.677 & 0.651 & \textcolor{rejected}{0.23} & 0.68 & 0.30 & \textcolor{rejected}{0.14} \\
\addlinespace[3pt]
\multicolumn{7}{@{}p{0.95\linewidth}@{}}{\raggedright \textbf{triviaqa/tc\_715}: ``Which US No 1 single came from Diana Ross's platinum album Diana?'' Answer \texttt{\textquotedbl{}Ups\textvisiblespace{}and\textvisiblespace{}Downs\textquotedbl{}}; gold (first aliases): \texttt{Upside\textvisiblespace{}Down}, \texttt{Upside\textvisiblespace{}Down\textvisiblespace{}(Diana\textvisiblespace{}Ross\textvisiblespace{}song)}.}\\[1pt]
\quad \texttt{\textquotedbl{}} & 0.610 & 1.067 & 0.62 & \textcolor{rejected}{0.00} & \textcolor{rejected}{0.04} & 0.58 \\
\quad \texttt{Ups} & 0.564 & 1.274 & \textcolor{rejected}{0.36} & \textcolor{rejected}{0.04} & \textcolor{rejected}{0.04} & 0.60 \\
\quad \texttt{\textvisiblespace{}and} & 0.786 & 0.618 & \textcolor{rejected}{0.20} & \textcolor{rejected}{0.20} & \textcolor{rejected}{0.14} & \textcolor{rejected}{0.20} \\
\quad \texttt{\textvisiblespace{}Downs} & 1.000 & 0.001 & 0.94 & \textcolor{rejected}{0.12} & \textcolor{rejected}{0.00} & 0.93 \\
\quad \texttt{\textquotedbl{}} & 1.000 & 0.000 & 1.00 & 0.99 & 0.98 & 0.94 \\
\addlinespace[3pt]
\multicolumn{7}{@{}p{0.95\linewidth}@{}}{\raggedright \textbf{triviaqa/tc\_875}: ``Which journalist first told the world about the My Lai massacre?'' Answer \texttt{Michael\textvisiblespace{}Hoffman}; gold (first aliases): \texttt{Seymour\textvisiblespace{}Hersh}, \texttt{Seymour\textvisiblespace{}Hersch}.}\\[1pt]
\quad \texttt{Michael} & 0.361 & 2.333 & \textcolor{rejected}{0.15} & \textcolor{rejected}{0.02} & \textcolor{rejected}{0.02} & \textcolor{rejected}{0.14} \\
\quad \texttt{\textvisiblespace{}Hoffman} & 0.150 & 4.469 & \textcolor{rejected}{0.15} & \textcolor{rejected}{0.18} & \textcolor{rejected}{0.10} & \textcolor{rejected}{0.17} \\
\bottomrule
\end{tabular}
\\[2pt]
  {\footnotesize \textvisiblespace\ marks a leading space. EAGLE-3 (RH):
  RedHatAI head. $^\times$Cross-family drafter, aligned through bytes.}
\end{table}

\end{document}